\documentclass[letterpaper]{article} % DO NOT CHANGE THIS
\PassOptionsToPackage{table}{xcolor} % aaai2027.sty already loads xcolor, so pass the table option first
\usepackage[preprint]{aaai2027}  % DO NOT CHANGE THIS
\usepackage[hyphens]{url}  % DO NOT CHANGE THIS
\usepackage{graphicx} % DO NOT CHANGE THIS
\usepackage{natbib}  % DO NOT CHANGE THIS AND DO NOT ADD ANY OPTIONS TO IT
\usepackage{caption} % DO NOT CHANGE THIS AND DO NOT ADD ANY OPTIONS TO IT
\usepackage{microtype}
\usepackage{graphicx}
\usepackage{subcaption}
\usepackage{booktabs} % for professional tables
\usepackage{enumitem}

\usepackage{mathtools} % underbrackets
\usepackage{multirow} % table multirow
\usepackage{booktabs} % professional-quality tables
\usepackage{soul}

\usepackage{amsmath}
\usepackage{amssymb}
\usepackage{mathtools}
\usepackage{amsthm}
\usepackage[capitalize,noabbrev]{cleveref}

\theoremstyle{plain}
\theoremstyle{plain}
\newtheorem{theorem}{Theorem}

\newtheorem{lemma}[theorem]{Lemma}

\theoremstyle{definition}

\newtheorem{assumption}{Assumption}

\theoremstyle{remark}

\usepackage{xcolor}         % colors
\usepackage[ruled, lined, linesnumbered, commentsnumbered, longend]{algorithm2e}
\usepackage{graphicx}
\usepackage{soul}
\usepackage{multirow}
\usepackage{colortbl}
\usepackage{dsfont} % replaces bbm, which aaai2027.sty forbids (Type 3 fonts)
\newcommand{\mathbbm}[1]{\mathds{#1}}
\usepackage{caption}
\usepackage{siunitx}
\definecolor{amodegray}{gray}{0.92}

\definecolor{discriminator}{HTML}{fae0c7} % Light Green
\definecolor{motion}{HTML}{deb5d7}  % Light Blue
\definecolor{action}{HTML}{b5ddda} % Light Orange

\title{AMODE: Action-Grounded Motion Decomposition for \\ Efficient Visual World Models}
\author{
    Le-Tuan Nguyen\textsuperscript{1,2},
    Minh-Duong Nguyen\textsuperscript{1,2},
    Dung D. Le\textsuperscript{1,2}
}
\affiliations{
    \textsuperscript{1}Center for AI Research, VinUniversity, Hanoi, Vietnam\\
    \textsuperscript{2}College of Engineering and Computer Science, VinUniversity, Hanoi, Vietnam\\
    \{tuan.nl, duong.nm2, dung.ld\}@vinuni.edu.vn
}

\begin{document}

\maketitle

\begin{abstract}
Transformer-based visual world models often process observations holistically, leading to inefficient modeling of temporally redundant visual content. This wastes model capacity, slows imagined rollouts, and can bias models to static scene reconstruction. In results, different actions produce averaged futures, weakens causal reasoning and makes imagined rollouts unreliable for control. We introduce AMODE, an efficient extension for TSSM-based visual world model that anchors transitions on the previous latent state and predicts action-driven residual motion updates. This design preserves full state information through the content anchor while allowing TSSM to operate on sparse, low-entropy motion representations. These motion representations captures rich decision-relevant temporal information and allows aggressive compression with significantly smaller hidden size. As a consequence, the dynamics can be modeled in a lower-dimensional motion subspace, enabling more efficient sequence modeling without sacrificing predictive performance. We further study mechanisms for improving action sensitivity and rollout stability within this framework, including an action-grounded diversity regularization and lightweight action-conditioned temporal discriminators. Experiments on Atari100K and the DeepMind Visual Control Suite show that, under strict compute and memory budgets, applying AMODE to state-of-the-art TSSM-based world models achieves performance comparable to or better than their unconstrained default configurations.
\end{abstract}

% Uncomment the following to link to your code, datasets, an extended version or similar.
% You must keep this block between (not within) the abstract and the main body of the paper.
% Make sure that you do not de-anonymize yourself with these links.
% \begin{links}
%     \link{Code}{https://aaai.org/example/code}
%     \link{Datasets}{https://aaai.org/example/datasets}
%     \link{Extended version}{https://aaai.org/example/extended-version}
% \end{links}

\begin{figure}[t]
\centering
    \includegraphics[width=0.9\linewidth]{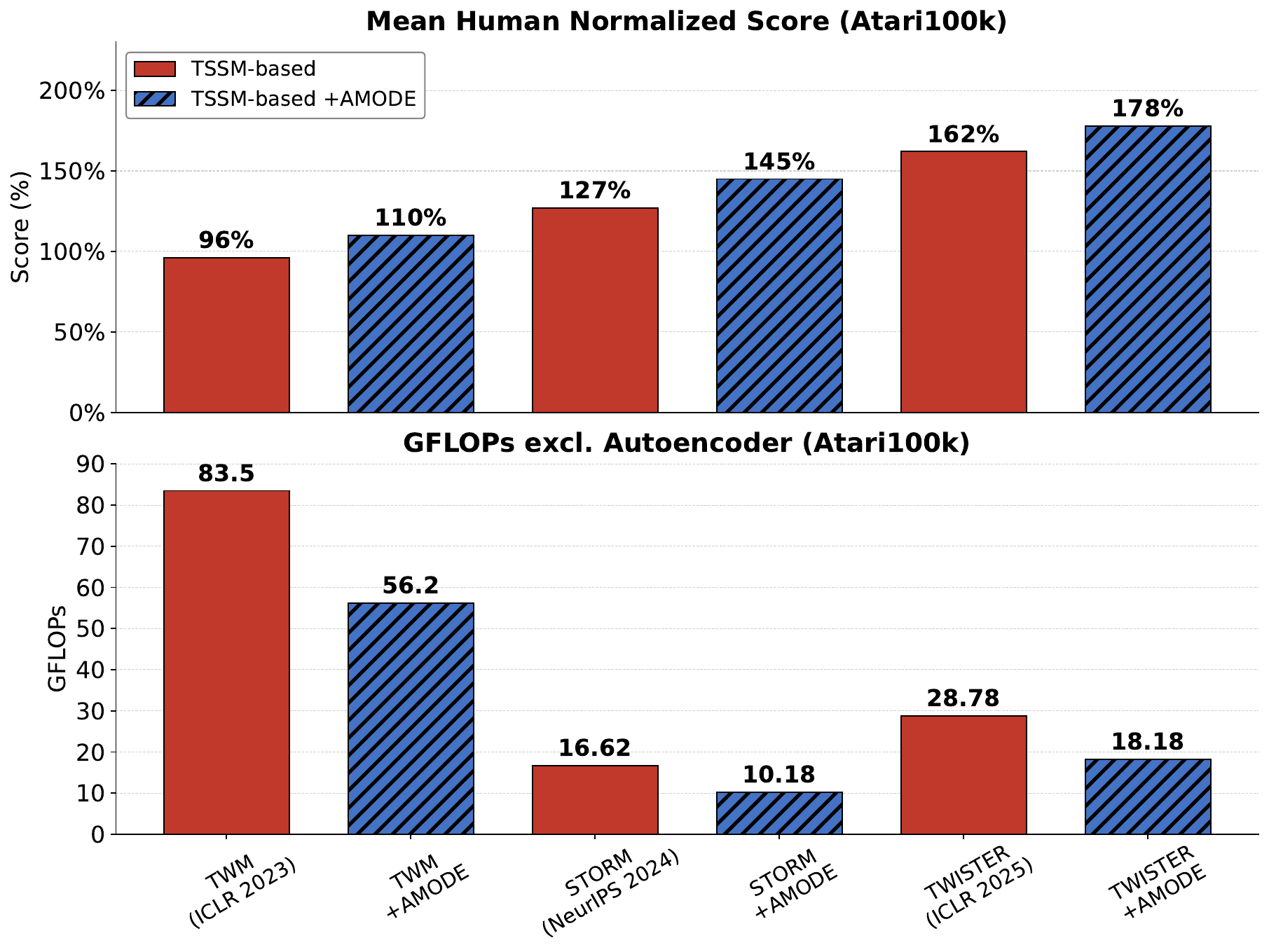}
    \caption{Applying AMODE on current state-of-the-art TSSM-based world models consistently outperforms their non-AMODE counterparts at comparable or reduced resource budgets.}
    \label{fig:memory_gflops}
    % \vspace{-18pt}
\end{figure}

\section{Introduction}
World models provide a foundation for data-efficient reinforcement learning by learning predictive environment dynamics from experience \cite{zhang2024storm, wang2024efficientzero, zhou2024robodreamer, nhu2025timeaware}. A natural design choice for world models is Recurrent Neural Networks (RNNs), as they can capture temporal dependencies from compact state representations \cite{hafner2019dream, pan2022isodream, hafner2023mastering}. However, more recent approaches replace recurrent dynamics with Transformer State-Space Model-based (TSSM-based) world models, leveraging masked self-attention to condition predictions on longer histories and improve sequence modeling efficiency \cite{chen2022transdreamer,robine2023transformer,zhang2024storm, burchilearning}. TWM autoregressively models state, action, and reward tokens \cite{robine2023transformer}, and STORM improves training efficiency by fusing state-action information within a stochastic Transformer dynamics model \cite{zhang2024storm}. TWISTER uses action-conditioned contrastive predictive coding to learn longer-horizon temporal representations \cite{burchilearning}. 

Despite recent progress, TSSM-based visual world models still face several critical limitations. 
First, scaling these architectures to more complex environments remains computationally prohibitive, as visually challenging observations require large token budgets and expensive sequence processing \cite{micheli2024efficient, choudhury2024don, koner2024lookupvit}. 
Second, consecutive frames exhibit substantial temporal redundancy: standard world models repeatedly re-encode nearly identical static content, resulting in unnecessary computation, inefficient memory usage, and slow imagination \cite{xu2021long, choudhury2024don, micheli2024efficient}. 
Third, small one-step prediction errors compound over long horizons, causing imagined trajectories to drift toward implausible states and reducing their utility for planning and policy learning \cite{xu2021error, frauenknecht2025on, lin2025anystep}. 
Finally, high-capacity sequence models often suffer from action insensitivity, as the strong temporal redundancy in visual observations can encourage the model to prioritize frame-to-frame consistency and static scene reconstruction over action-dependent transition dynamics. This bias causes distinct actions to yield overly similar or averaged futures, leading to transition collapse that weakens causal reasoning and makes imagined rollouts unreliable for control \cite{pan2022isodream, saanum2024simplifying}.

% Despite recent progress, TSSM-based visual world models remain computationally expensive and difficult to scale \cite{micheli2024efficient, choudhury2024don, koner2024lookupvit}. A key limitation is that consecutive visual observations contain substantial temporal redundancy: most latent content changes slowly across time, yet existing TSSM architectures repeatedly propagate and process nearly identical latent states at every rollout step \cite{xu2021long, choudhury2024don, micheli2024efficient}. As a result, substantial model capacity is allocated to reconstructing persistent scene content rather than modeling action-conditioned dynamics \cite{xu2021error, frauenknecht2025on, lin2025anystep}. This inefficiency increases sequence modeling cost, slows imagination-based policy learning, and can weaken action sensitivity during long-horizon rollouts \cite{pan2022isodream, saanum2024simplifying}.

\begin{figure}[t]
    \begin{subfigure}[t]{0.49\linewidth}
        \centering
        \includegraphics[width=\linewidth]{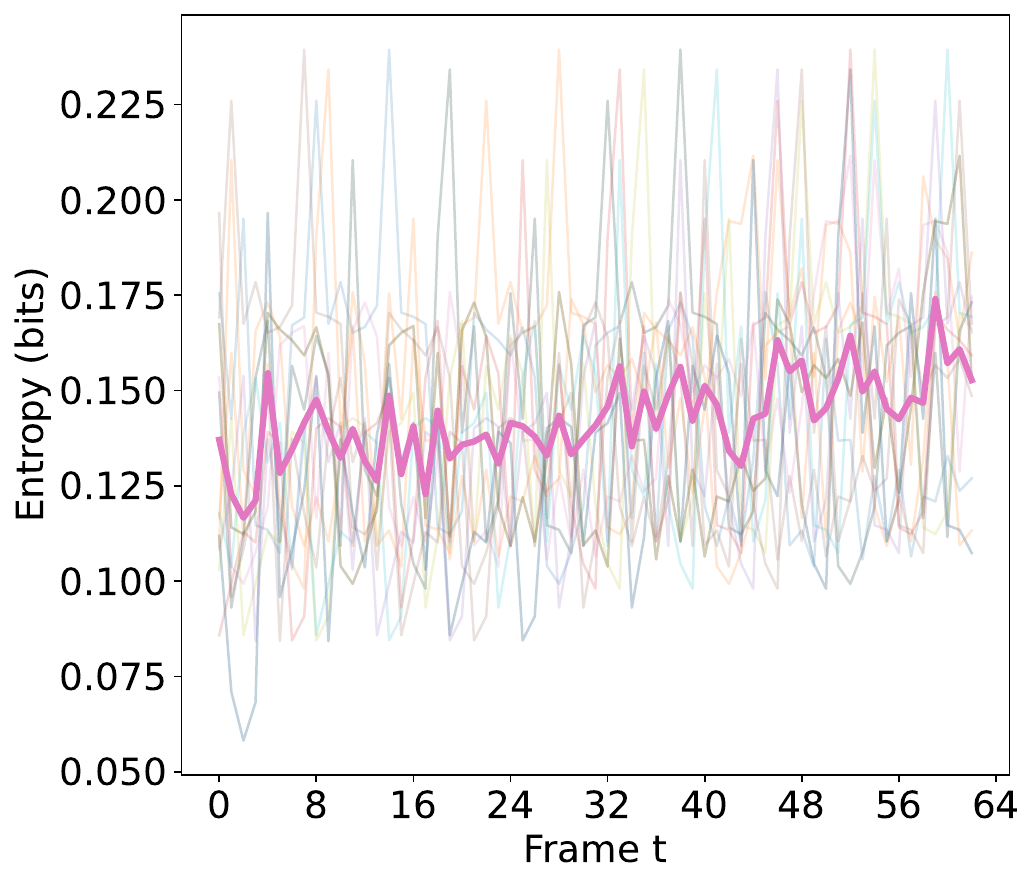}
        \caption{Latent entropy}
        \label{fig:content_entropy}
    \end{subfigure}\hfill
    \begin{subfigure}[t]{0.49\linewidth}
        \centering
        \includegraphics[width=\linewidth]{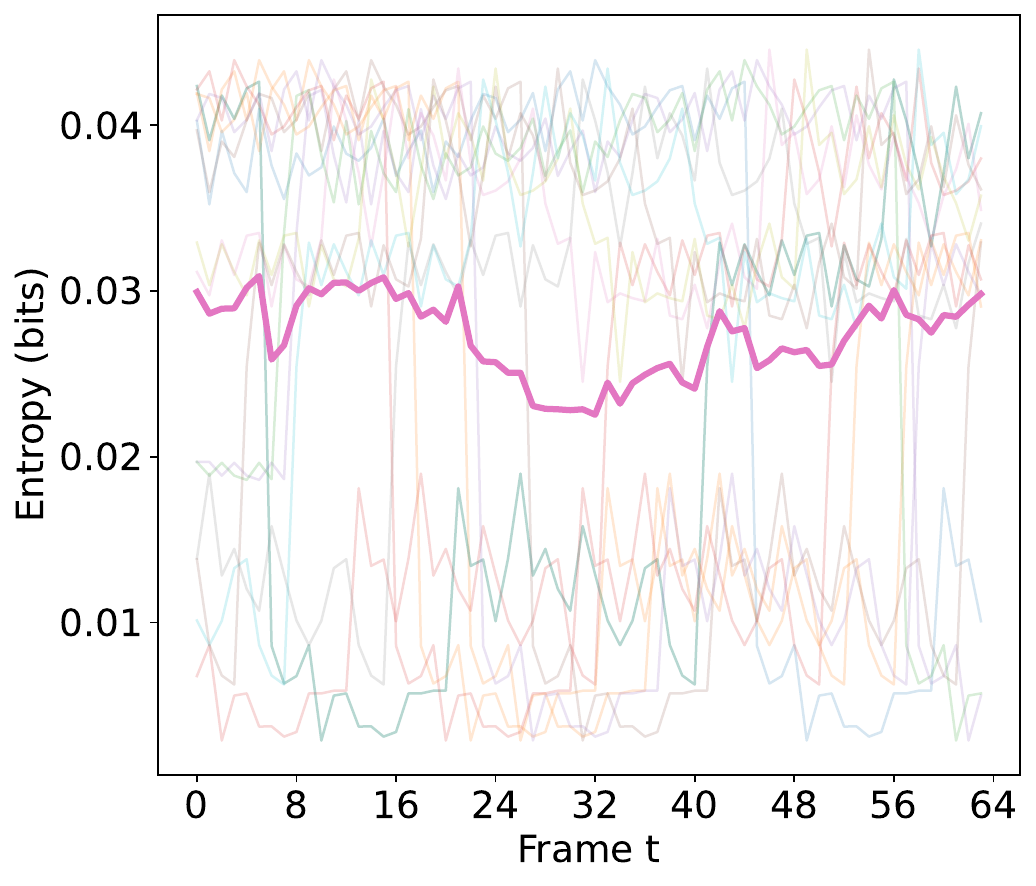}
        \caption{Latent delta entropy}
        \label{fig:motion_entropy}
    \end{subfigure}

    \caption{
    Subtracting adjacent latents removes static content shared across time, leaving a motion signal that is sparse and low-entropy.
    }
    \label{fig:entropy_comparison}
    % \vspace{-16pt}
\end{figure}

In this work, we introduce \textbf{A}ction-grounded \textbf{MO}tion \textbf{DE}composition (\textbf{AMODE}), an efficient motion-centric learning extension for TSSM-based world modeling.
Our motivation for improving both the predictive performance and computational efficiency of world models stems from a key property of visual dynamics: although environments evolve over time, consecutive observations exhibit substantial temporal redundancy. To quantitatively support this, we use Shannon entropy \cite{farina2024frustratingly, nikitin2024tsgm} to measure the average information content of a representation, with lower entropy indicating a more compact signal. Figure~\ref{fig:entropy_comparison} shows that temporal differences of TWISTER latents ($t \rightarrow t+1$) have substantially lower entropy than the latents themselves across 26 Atari100K games, suggesting that differencing removes shared static content and isolates sparse motion information. 
AMODE hence decomposes latent representations into a slowly varying component that encodes persistent scene structure (\emph{content}) and a rapidly varying component that captures action-driven changes (\emph{motion}). This motion-content disentanglement enables a more efficient modeling strategy: instead of repeatedly processing redundant static information, the agent can focus computation on the compact motion residual. As motion excludes content factors, it can be compressed more aggressively and modeled in real time, yielding a lower-dimensional and more temporally informative representation. This not only reduces computational complexity through a tighter bottleneck, but also improves robustness under evolving dynamics by concentrating predictive capacity on what actually changes, as supported by recent works on modulated ordinary differential equations (ODEs) \cite{auzina2023modulated} and latent flow approach in model-free reinforcement learning \cite{shang2021reinforcement}.
Our main contributions are:

\begin{itemize}
    \item We identify temporal redundancy in transformer world models as a key source of inefficient latent sequence modeling and rollout instability.
    \item We propose AMODE, a lightweight motion-centric latent dynamics formulation that separates persistent content propagation from compressed action-conditioned residual prediction.
    \item We show that restricting transformer dynamics to compact motion representations improves the compute-performance tradeoff across multiple TSSM world model backbones.
    \item We introduce auxiliary action-sensitive regularization objectives that improve controllability and long-horizon rollout consistency.
    \item Extensive experiments on Atari100k, Deepmind Visual Control Suite and state-of-the-art TSSM-based world models demonstrate that AMODE consistently improves performance at comparable or reduced computational and memory budgets.
\end{itemize}

\section{Method}
This section introduces \textbf{AMODE}, an extension designed to improve efficiency and performance of TSSM-based world models. We formulate the visual control problem as a partially observable Markov decision process (POMDP), defined by the tuple $(\mathcal{O}, \mathcal{A}, \mathcal{T}, \mathcal{R}, \gamma)$. At each time step $t$, the agent receives a high-dimensional image observation $o_t \in \mathcal{O}$ and selects a discrete action $a_t \in \mathcal{A}$ according to a policy $\pi(a_t \mid o_{1:t}, a_{1:t-1})$. The transition function $\mathcal{T}$ characterizes the environment dynamics, $\mathcal{R}$ denotes the task-specific reward function, and $\gamma$ is the discount factor. The goal is to learn a policy $\pi$ that maximizes the expected discounted return, $\mathbb{E}_{\pi}\left[\sum_{t=1}^{\infty} \gamma^{t-1} r_t \right]$, where $r_t = \mathcal{R}(o_{t-1}, a_{t-1})$.

We describe three core components of AMODE below. Architectural and training details are given in Appendix A.
Note that whenever we refer to the motion extractor, $z$ denotes the continuous logit representation rather than the sampled categorical latents. AMODE performs differencing after visual encoding instead of directly in the pixel space. This choice follows the representation structure of recent TSSM-based world models, which first encode observations into compact stochastic \cite{robine2023transformer,zhang2024storm}, or contrastive latent spaces \cite{burchilearning} before temporal sequence modeling. Since these encoders are optimized to retain information useful for reconstruction, prediction, or control, latent residuals can suppress dense nuisance variation in raw pixels while preserving action-relevant temporal changes. This is particularly important in egocentric environments, where camera motion may produce large pixel-level differences across the entire background even when the underlying scene remains semantically stable. By operating on latent residuals, AMODE focuses the dynamics model on meaningful motion rather than redundant appearance changes.

\begin{figure*}[t]
\centering
\includegraphics[width=0.85\textwidth]{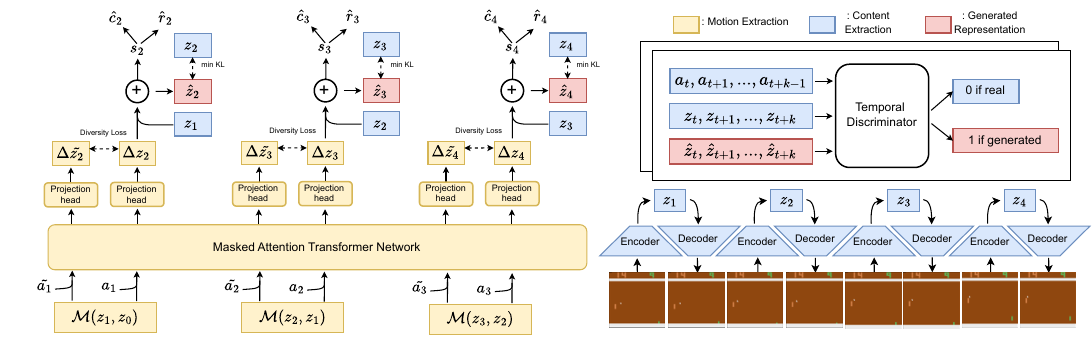}
\caption{Overview of the proposed method. The world model explicitly decomposes latent representations into content and motion, where motion is predicted as an action-conditioned delta and regularized by action-grounded diversity and adversarial objectives.}
% \vspace{-13pt}
\label{fig:idea}
\end{figure*}

\subsection{World Model Learning}
\label{subsection:world_model_learning}

\paragraph{Motion-Centric Dynamics Learning.}

We first extract motion information from temporally separated latent states using a thresholded backward differencing operator. Specifically, for a differencing interval $k$, we define
\begin{equation}
    \mathcal{M}_{k}(z_t, z_{t-k})
    =
    g^{\mathtt{MoC}}_{\phi}
    \left(
    \mathbbm{1}\left(\lVert z_t - z_{t-k} \rVert_2 > \epsilon \right)
    \odot
    (z_t - z_{t-k})
    \right),
\end{equation}
where $g^{\mathtt{MoC}}_{\phi}$ is a lightweight motion compressor that projects high-dimensional latent residuals into a compact motion representation. The threshold $\epsilon$ filters out small residual variations caused by numerical noise or weak encoder fluctuations. The integer hyperparameter $k$ controls the temporal interval between differenced latent states and is empirically set to $1$ by default. Increasing $k$ provides a longer temporal baseline, which can suppress spurious activations caused by static background flicker, but may also make the extracted motion less local in time.
The subtraction removes static scene content shared across adjacent frames. The remaining motion signal is sparse and low-entropy, making it well-suited for aggressive compression without loss of essential dynamical information and significantly cheaper to process. A Transformer State-Space Model (TSSM)~\citep{chen2022transdreamer} with masked self-attention then predicts future motion in this compact space, conditioned on past motion and actions:
\begin{equation}
    \Delta m_{t+1}
    =
    f_{\phi}\left(
    \left\{
    \mathcal{M}_{k}
    \left(
    \mathtt{sg}(z_{\tau}),\,
    \mathtt{sg}(z_{\tau-k})
    \right)
    \right\}_{\tau=k+1}^{t},
    \; a_{1:t}
    \right),
\end{equation}
where $\mathtt{sg}(\cdot)$ denotes the stop-gradient operator. This prevents the dynamics loss from reshaping the encoder toward easy-to-predict static appearance, encouraging the model to explain future changes through action-conditioned motion rather than memorizing visual content.
The predicted compact motion is lifted back to the original latent dimensionality and used to obtain the next stochastic latent state through an additive transition:
\begin{equation}
    \Delta z_{t+1} = g^{\mathtt{MoL}}_{\phi}(\Delta m_{t+1}),
    \qquad
    \hat{z}_{t+1} = g^D_{\phi}(z_t + \Delta z_{t+1}).
\end{equation}
Here, $g^{\mathtt{MoL}}_{\phi}$ maps compressed motion features to the full latent space, $z_t$ serves as a content anchor, and $\Delta z_{t+1}$ captures action-grounded motion.

AMODE addresses three key challenges in visual world modeling. First, visual rollouts contain substantial temporal redundancy, as consecutive frames often share nearly identical content. AMODE explicitly differences and compresses latent states, removing redundant static information and directing model capacity toward meaningful motion dynamics. Second, modeling long sequences with Transformers is computationally and memory intensive due to the quadratic cost of self-attention in sequence length and the high dimensionality of visual tokens. By operating on low-dimensional motion representations instead of full latent states, AMODE enables significantly smaller TSSM models, reducing computation and memory usage while accelerating imagination. Third, separating motion from content improves generalization. By isolating action-conditioned motion and carrying forward persistent content through an additive anchor, the learned dynamics become less tied to visual appearance and more robust to error accumulation during extended imagined rollouts.

\begin{figure*}[t]
\centering
\includegraphics[width=0.85\textwidth]{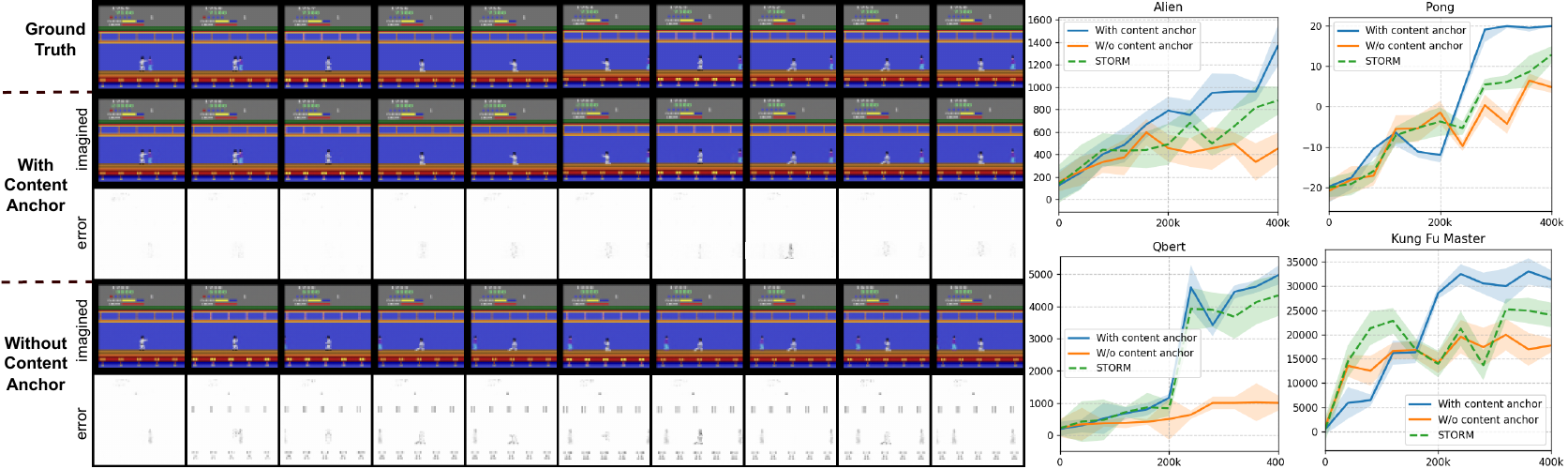}
\caption{Evidence of motion-content decomposition. 
\textbf{Left: } quanlitative results on Kung Fu Master. 
With the content anchor, backgrounds remain stable, agent motion is coherent, low and slowly growing error over imagination. 
Without the content anchor, predictions degrade rapidly, exhibiting content drift and visual artifacts. However, we observe that small details such as the action of the character remain sharp. This provides evidence that AMODE enforces explicit motion modeling, preventing reconstruction losses from ignoring small but critical details.
\textbf{Right}: quantitative results on Alien, Pong, Qbert, and Kung Fu Master align with the qualitative observations: models with content anchor consistently achieve higher performance, while removing the anchor significantly degrades learning. We added STORM as a reference baseline.}

\label{fig:content-motion}
% \vspace{-15pt}
\end{figure*}

\paragraph{Action-grounded Diversity Regularization.}
For model-based control, the world model must capture how actions causally influence future states. However, high-capacity models may minimize one-step prediction error by learning weakly action-dependent, averaged transitions, causing imagined rollouts to become insensitive to action choices. This failure compounds over long horizons and makes the learned model unreliable for planning and policy learning. We provide visual evidence in Figure~\ref{fig:rollout-error}.
To encourage action sensitivity in the motion space, we introduce an action-grounded diversity regularizer. The term is used as a weak anti-collapse regularizer with a small weight, set to $\beta_{\mathtt{div}}=0.05$. It is not intended to make all latent motion components action-dependent. Action-independent dynamics remain constrained by the dynamics, reconstruction, reward, continuation, and temporal adversarial objectives.

For each transition with ground-truth action \(a_t\), we sample an alternative action \(\tilde{a}_t \neq a_t\) from the action space \(\mathcal{A}\). Given the same motion history, we predict the motion residual \(\Delta z_{t+1}\) under \(a_t\) and the alternative residual \(\Delta \tilde{z}_{t+1}\) under \(\tilde{a}_t\). We define separate diversity losses for discrete and continuous action spaces.
For discrete actions, we use
\begin{equation}
\mathcal{L}_{\mathtt{div}}^{\mathtt{disc}}(\phi)
=
\mathbb{E}
\left[
\max\left(
0,\;
\mathtt{sim}(\Delta z_{t+1},\Delta \tilde{z}_{t+1})
\right)
\right],
\label{equa:diversity-loss-discrete}
\end{equation}
which penalizes positive cosine similarity between motion residuals induced by different actions.
For continuous actions, we instead use
\begin{equation}
\begin{aligned}
\mathcal{L}_{\mathtt{div}}^{\mathtt{cont}}(\phi)
=
\mathbb{E}\Big[
\max\Big(0,\;&
m\big(d_a(a_t,\tilde{a}_t)\big) \\
&-
d_z\big(\Delta z_{t+1},\Delta \tilde{z}_{t+1}\big)
\Big)
\Big],
\end{aligned}
\label{equa:diversity-loss-continuous}
\end{equation}
where the normalized action and motion distances are
\begin{equation}
\begin{aligned}
d_a(a_t,\tilde a_t)
&=
\frac{1}{\sqrt{D_a}}
\left\|
\frac{a_t-\tilde a_t}{\sigma_a+\epsilon}
\right\|_2, \\
d_z(\Delta z,\Delta \tilde z)
&=
\frac{1}{\sqrt{D_z}}
\left\|
\Delta z-\Delta \tilde z
\right\|_2.
\end{aligned}
\end{equation}
The margin \(m(d_a)=m_{\max}\tanh(d_a/\tau)\) is bounded and increases with the normalized action distance. Thus, nearby continuous actions are allowed to induce similar motion, while substantially different actions are encouraged to produce distinct predicted transitions, preventing action-conditioned motion from collapsing. Detailed definitions and implementation choices are provided in Appendix C.3.

\paragraph{Temporal Discriminators.}
\label{para:temporal_dis}
We observe two limitations in the components above. First, action-grounded diversity regularization may induce large but unstructured deviations, where different actions yield numerically distinct yet semantically meaningless and temporally incoherent trajectories. Second, imagination realism is not explicitly enforced: small residual prediction errors can accumulate over extended rollouts, causing imagined latents to drift toward implausible states.
To address these issues, we introduce a set of sparse, multi-scale, action-conditioned temporal discriminators
$\mathcal{D} = \{ D_{\omega_i} \mid i = 1,\dots,|\mathcal{K}| \}$,
where each discriminator \(D_{\omega_i}\) operates on latent subsequences of length \(k_i \in \mathcal{K}\) together with the corresponding action subsequences. Given a latent window \(z_{t:t+k_i}\), we provide the action window \(a_{t:t+k_i-1}\), i.e., the \(k_i\) actions that generate the \(k_i\) state transitions within the subsequence. Conditioning on actions encourages the discriminator to judge not only trajectory realism but also action-trajectory consistency, discouraging plausible yet action-mismatched rollouts.
For efficiency, each discriminator is trained on only \(m_i\) subsequences per optimization step, sampled uniformly from the set of valid starting indices \(\mathcal{T}_{k_i}\). Let \(\mathcal{T}_{k_i}^{(m_i)} \subset \mathcal{T}_{k_i}\) denote the sampled subset with \(|\mathcal{T}_{k_i}^{(m_i)}| = m_i\) (or \(\mathcal{T}_{k_i}^{(m_i)}=\mathcal{T}_{k_i}\) when \(m_i \ge |\mathcal{T}_{k_i}|\)).

Each discriminator \(D_{\omega_i}\) distinguishes real latent-action trajectory pairs
\((z_{t:t+k_i}, a_{t:t+k_i-1})\)
from imagined ones
\((\hat{z}_{t:t+k_i}, a_{t:t+k_i-1})\),
where \(\hat{z}_{t:t+k_i}\) is produced by rolling out the learned dynamics for \(k_i\) steps starting from \(z_t\) under actions \(a_{t:t+k_i-1}\).
We train \(D_{\omega_i}\) using a hinge loss:
\begin{equation}
\begin{aligned}
\mathcal{L}_{D}(\omega_i)
=
&\mathbb{E}_{t \sim \mathcal{T}_{k_i}^{(m_i)}}
\Big[
\max
\left(
0,\,
1 +
D_{\omega_i}
\left(
\hat{z}_{t:t+k_i},
a_{t:t+k_i-1}
\right)
\right)
\\
&+
\max
\left(
0,\,
1 -
D_{\omega_i}
\left(
z_{t:t+k_i},
a_{t:t+k_i-1}
\right)
\right)
\Big].
\end{aligned}
\end{equation}
For clarity, we omit standard stabilizers (e.g., gradient penalty~\cite{gulrajani2017improved,sauer2024adversarial}) and provide full details in the Appendix C.4.
The world model is trained adversarially to generate imagined trajectories that are judged realistic and action-consistent across all temporal scales:
\begin{equation}
\mathcal{L}_{\mathrm{adv}}(\phi)
=
-\sum_{i=1}^{|\mathcal{K}|}
\mathbb{E}_{t \sim \mathcal{T}_{k_i}^{(m_i)}}
\big[
D_{\omega_i}((\hat{z}_{t:t+k_i}, a_{t:t+k_i-1}))
\big].
\end{equation}
This adversarial objective encourages temporally coherent and semantically meaningful motion over extended rollouts, while discouraging the diversity regularizer from exploiting degenerate, high-variance patterns that are plausible under the discriminator yet not causally linked to the executed actions. 

\begin{table*}[t]
    \centering

    {\small
    \setlength{\tabcolsep}{1mm}

    % ---------------- Atari 100k ----------------
    \begin{tabular}{l|cccccccccc}
        \toprule[1.5pt]
        \multicolumn{11}{c}{\textbf{Atari100k}} \\
        \midrule
        &
        SimPLe &
        IRIS &
        DreamerV3 &
        $\Delta$-IRIS &
        TWM &
        \cellcolor{amodegray}\shortstack{TWM\\+AMODE} &
        STORM &
        \cellcolor{amodegray}\shortstack{STORM\\+AMODE} &
        TWISTER &
        \cellcolor{amodegray}\shortstack{TWISTER\\+AMODE} \\
        \midrule
        Human-level Count
            & 1
            & 10
            & 9
            & 11
            & 8
            & \cellcolor{amodegray}10
            & 10
            & \cellcolor{amodegray}11
            & 12
            & \cellcolor{amodegray}\textbf{13} \\
        HNS Mean
            & 33\%
            & 105\%
            & 112\%
            & 139\%
            & 96\%
            & \cellcolor{amodegray}110\%
            & 127\%
            & \cellcolor{amodegray}145\%
            & 162\%
            & \cellcolor{amodegray}\textbf{178\%} \\
        HNS Median
            & 13\%
            & 29\%
            & 49\%
            & 53\%
            & 51\%
            & \cellcolor{amodegray}56\%
            & 58\%
            & \cellcolor{amodegray}70\%
            & 77\%
            & \cellcolor{amodegray}\textbf{89\%} \\
        \bottomrule
    \end{tabular}

    % \vspace{0.55em}

    % -------- DeepMind Visual Control Suite --------
    \begin{tabular}{l|ccccccc}
        \toprule[1.5pt]
        \multicolumn{8}{c}{\textbf{DeepMind Visual Control Suite}} \\
        \midrule
        &
        DreamerPro &
        DreamerV3 &
        TD-MPC2 &
        STORM &
        \cellcolor{amodegray}\shortstack{STORM\\+AMODE} &
        TWISTER &
        \cellcolor{amodegray}\shortstack{TWISTER\\+AMODE} \\
        \midrule
        Task Mean
            & 770.9
            & 739.6
            & 720.9
            & 728.7
            & \cellcolor{amodegray}753.7
            & 801.8
            & \cellcolor{amodegray}\textbf{832.9} \\
        Task Median
            & 858.1
            & 808.5
            & 795.9
            & 802.4
            & \cellcolor{amodegray}829.4
            & 907.6
            & \cellcolor{amodegray}\textbf{913.4} \\
        \bottomrule
    \end{tabular}
    }

    \caption{Aggregate scores of AMODE-enhanced agents and baselines.}
    \label{tab:aggregate_scores_all_methods}
    % \vspace{-13pt}
\end{table*}

\section{Theoretical Analysis}\label{sec:theoretical}
We provide a theoretical justification for AMODE from a compression-efficiency perspective.
Our key observation is that visual latent dynamics exhibit strong temporal redundancy: the slowly varying content component remains approximately invariant across short horizons, while the action-sensitive motion component dominates the one-step variation. Consequently, compressing only motion increments yields substantially lower distortion than
compressing full latent states under the same compression budget.
We formalize this intuition via a content-motion decomposition and an optimal rank-$r$
compression analysis. To facilitate the theoretical development, we introduce the following assumptions:
\begin{assumption}
\label{ass:sd-decomp}
Suppose a latent representation $z_t\in\mathbb{R}^d$ that admits an additive decomposition $z_t = m_t + u_t$, where $m_t$ encodes content and $u_t$ encodes the motion.
\end{assumption}
\begin{assumption}[Bounded content drift]
\label{ass:sd-drift}
For all $t$, $\|m_{t+1}-m_t\| \le \rho$, for some small constant $\rho\ge 0$.
\end{assumption}
% \begin{assumption}[Low-rank motion increments]
% \label{ass:lowrank}
% Let $\Delta u_{t+1}=u_{t+1}-u_t$ and let $z_t$ be zero-mean with covariance spectra
% $\{\lambda_i^{\Delta u}\}_{i=1}^d$ and $\{\lambda_i^{z}\}_{i=1}^d$ (sorted decreasingly).
% For a given compression dimension $r\ll d$, motion increments have smaller tail energy, i.e, $\sum_{i=r+1}^d \lambda_i^{\Delta u} \le \sum_{i=r+1}^d \lambda_i^{z}$.
% \end{assumption}
\begin{assumption}[Motion residual is low-rank]
\label{ass:lowrank}
Let $\Delta u_{t+1}=u_{t+1}-u_t$ and $z_t$ be zero-mean with covariance eigenvalues
$\{\lambda_i^{\Delta u}\}_{i=1}^d$ and $\{\lambda_i^{z}\}_{i=1}^d$ sorted in non-increasing order.
We assume motion increments exhibit faster spectral decay than full latents, for the target bottleneck dimension $r\ll d$, i.e., $\sum_{i=r+1}^d \lambda_i^{\Delta u} \le \sum_{i=r+1}^d \lambda_i^{z}$.
\end{assumption}
From the proposed assumptions, we have the following theorems:
% \begin{theorem}
% \label{thm:motion-less-lossy}
% Let $C_r(\cdot)$ denote the optimal rank-$r$ linear compression operator.
% Then the minimum achievable distortions of motion and full representations satisfy 
% $\mathbb{E}\|\Delta u_{t+1}-C_r(\Delta u_{t+1})\|^2 = \sum_{i=r+1}^d \lambda^{\Delta u}_i$, and $\mathbb{E}\|z_t-C_r(z_t)\|^2 = \sum_{i=r+1}^d \lambda^{z}_i$, respectively.
% Then under Assumption~\ref{ass:lowrank}, we have the followings:
% \begin{align}
% \mathbb{E}\|\Delta u_{t+1}-C_r(\Delta u_{t+1})\|^2
% \;\le\;
% \mathbb{E}\|z_t-C_r(z_t)\|^2.
% \end{align}
% Therefore, for the same compression dimension $r$, compressing motion increments
% incurs strictly smaller reconstruction error than compressing full latent states.
% \end{theorem}
\begin{theorem}[Motion increments are less lossy to compress under a rank constraint]
\label{thm:motion-less-lossy}
Let $\Delta u_{t+1}=u_{t+1}-u_t$ and assume $z_t$ and $\Delta u_{t+1}$ are zero-mean
random vectors with covariance eigenvalues
$\{\lambda_i^{z}\}_{i=1}^d$ and $\{\lambda_i^{\Delta u}\}_{i=1}^d$
(sorted in non-increasing order).
Let $C_r(\cdot)$ denote an optimal rank-$r$ linear compressor minimizing MSE.
Then, by Lemma E.2 in the Appendix and Assumption~\ref{ass:lowrank}, we have the followings:
\[
\mathbb{E}\|\Delta u_{t+1}-C_r(\Delta u_{t+1})\|^2
\le
\mathbb{E}\|z_t-C_r(z_t)\|^2.
\]
Moreover, the inequality is strict whenever
$\sum_{i=r+1}^d \lambda_i^{\Delta u} < \sum_{i=r+1}^d \lambda_i^{z}$.
\end{theorem}
Since content varies slowly, latent residual $\Delta z_{t+1}=z_{t+1}-z_t$ differs from the motion increment $\Delta u_{t+1}$ only by the bounded
content drift term, i.e., $\|\Delta z_{t+1}-\Delta u_{t+1}\|\le \rho$.
Assumption~\ref{ass:lowrank} captures temporal redundancy by positing that motion increments exhibit faster
spectral decay than full latents at the target bottleneck dimension $r$.
By Lemma E.2, the minimum MSE distortion of any rank-$r$ linear compressor equals
the discarded covariance tail energy. Combining Lemma E.2 with Assumption~\ref{ass:lowrank} yields
Theorem~\ref{thm:motion-less-lossy}, implying that for the same compression dimension $r$,
compressing motion increments is no more lossy than compressing full latent states.
This supports applying compression to motion residuals while carrying content forward via additive transitions.

\section{Experiments}

\begin{figure*}[t]
\centering
\includegraphics[width=0.85\linewidth]{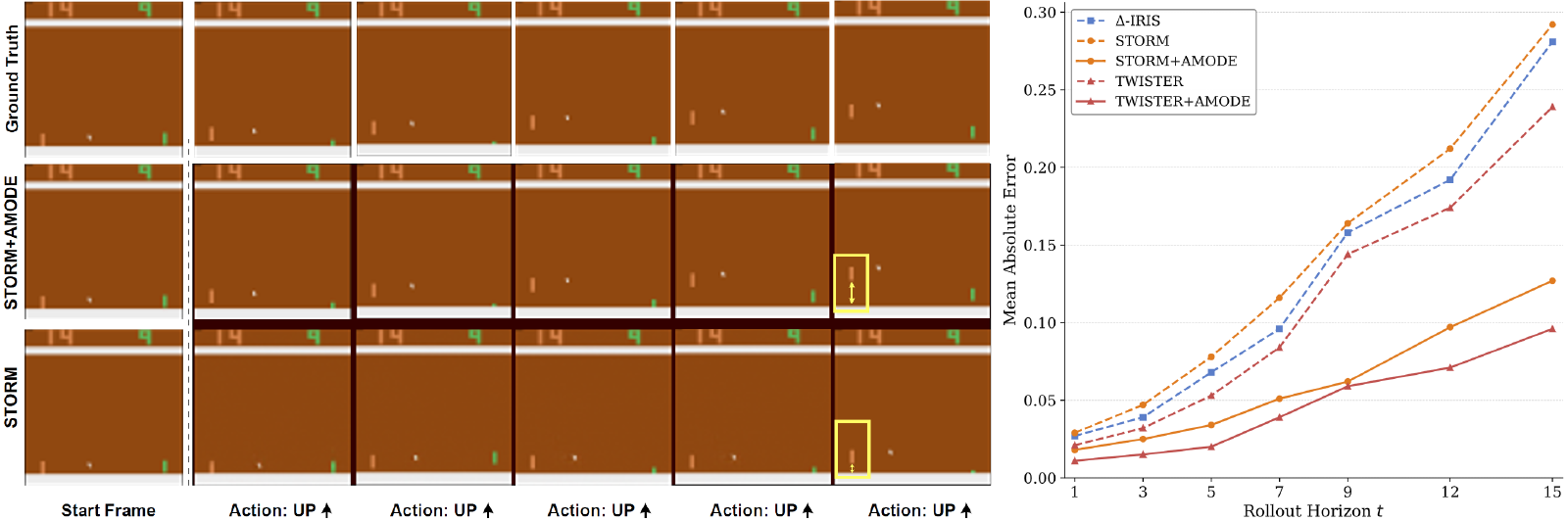}
\caption{
Long-horizon prediction quality. 
\textbf{Left:} STORM+AMODE preserves sharper object motion and fewer visual artifacts than STORM under repeated actions. 
\textbf{Right:} AMODE consistently slows MAE growth over rollout horizon across Atari100K.
}

\label{fig:rollout-error}
% \vspace{-13pt}
\end{figure*}

In this section, we evaluate AMODE on three representative TSSM-based world models: TWM, STORM, and TWISTER. Our experiments are designed to answer three questions: \textit{(i) Does AMODE improve backbone performance under strict compute and memory budgets compared to their unconstrained default configuration? (ii) To what extent does AMODE reduce computational and memory costs? (iii) How effectively does AMODE improve long-horizon controllability?} 

\subsection{Benchmarks and Results}

We evaluate AMODE on two widely used sample-efficient reinforcement learning benchmarks: Atari100K and the DeepMind Visual Control Suite. Table~\ref{tab:aggregate_scores_all_methods} reports aggregate scores for AMODE-enhanced agents and prior baselines, while per-environment scores and training curves are provided in the Appendix C. Unless otherwise specified, AMODE variants use \textbf{hidden size 384} compare to 512 of unconstrained default methods. All results are averaged 5 random seeds.

\paragraph{Atari100K Benchmark.}
We first consider Atari100K, a 26-game benchmark from the Arcade Learning Environment in which agents are limited to 100K environment interactions, equivalent to 400K frames. This low-data regime emphasizes sample efficiency and the reliability of imagined rollouts. AMODE consistently improves performance over the corresponding TSSM backbones, demonstrating that motion-centric dynamics modeling provides a general enhancement across different TSSM-based world models. In particular, TWISTER+AMODE achieves the strongest aggregate performance among all evaluated methods, reaching a mean human-normalized score (HNS) of 178\%, a median score of 89\%, and 13 human-level games.

\paragraph{DeepMind Visual Control Suite.}
We next evaluate AMODE on the full set of 20 tasks in DeepMind Visual Control Suite to assess its effectiveness in continuous-control tasks from high-dimensional visual observations. AMODE improves both STORM and TWISTER under the same evaluation protocol. STORM+AMODE increases the task mean from 728.7 to 753.7, while TWISTER+AMODE improves over TWISTER from 801.8 to 832.9 and achieves the best task median score of 913.4. These results show that action-grounded motion-centric learning generalizes beyond discrete Atari domains and provides consistent gains for visual world models in continuous control.

\paragraph{Performance Analysis}

We provide per-game results in Appendix C.1 and provide insights here. The results show that AMODE brings clear gains in games where progress depends on tracking localized motion over extended rollouts. On Alien and Chopper Command, AMODE improves all three backbones, with TWISTER increasing from $970$ to $1602$ on Alien and from $910$ to $1765$ on Chopper Command. These games involve small enemies, projectiles, and delayed consequences of movement, making accurate short-term motion prediction important for downstream control. On Kung Fu Master and Ms.\ Pacman, AMODE again improves TWM, STORM, and TWISTER, suggesting benefits in contact-rich games where rewards depend on agent-object interactions and nearby moving entities. AMODE also provides consistent gains on Battle Zone and Hero, where the agent must maintain navigation state while reacting to sparse but reward-critical events. Finally, on Qbert and Up N Down, AMODE improves every backbone, including TWISTER on Qbert ($3197 \rightarrow 5270$) and TWM on Up N Down ($15982 \rightarrow 18255$), indicating that motion-centric prediction is useful when local movements must be integrated with longer-horizon positional progress.

\subsection{Resource Efficiency}
\begin{figure}[t]

    \begin{subfigure}[b]{\linewidth}
        \centering
        \includegraphics[width=0.8\linewidth]{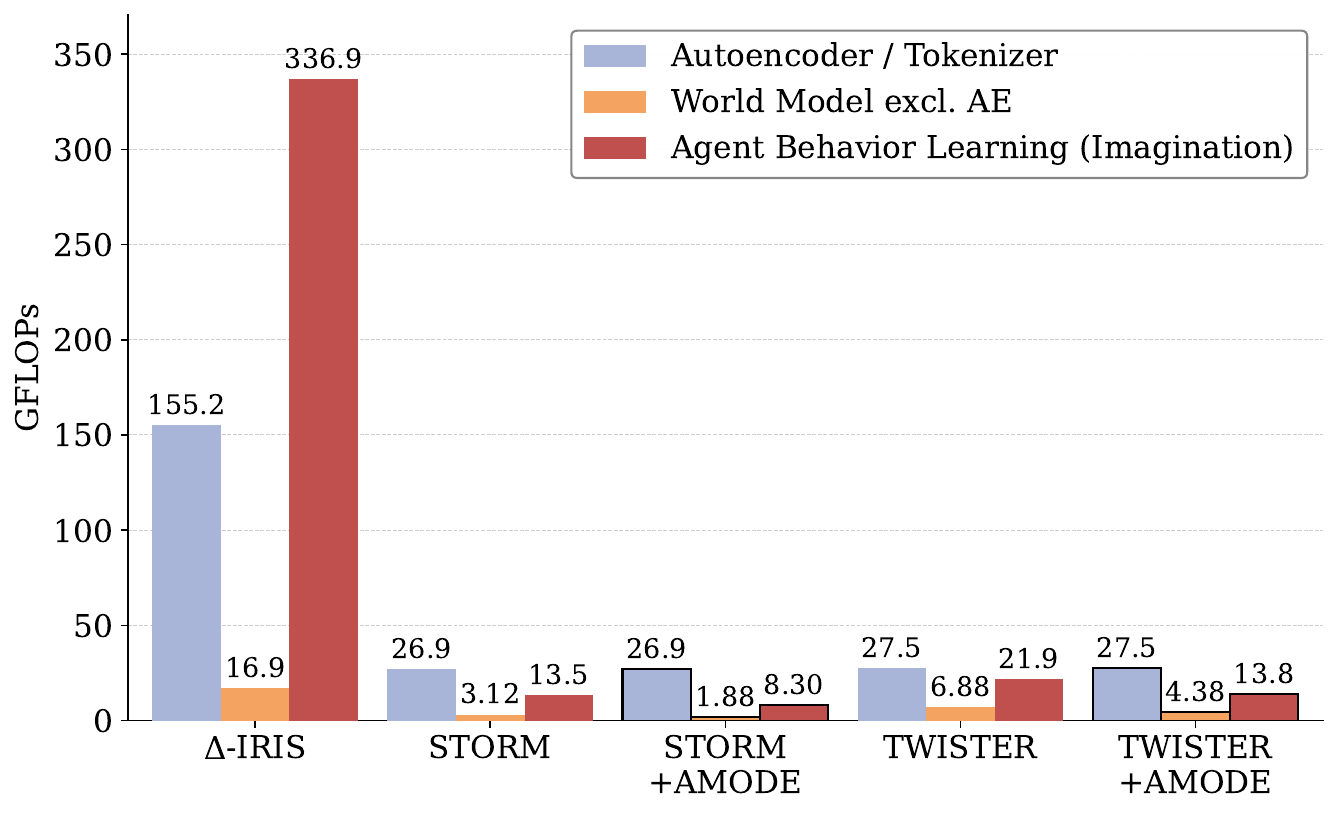}
        \caption{FLOPs}
        \label{fig:flops}
    \end{subfigure}
    \hfill
    \begin{subfigure}[b]{\linewidth}
        \centering
        \includegraphics[width=0.8\linewidth]{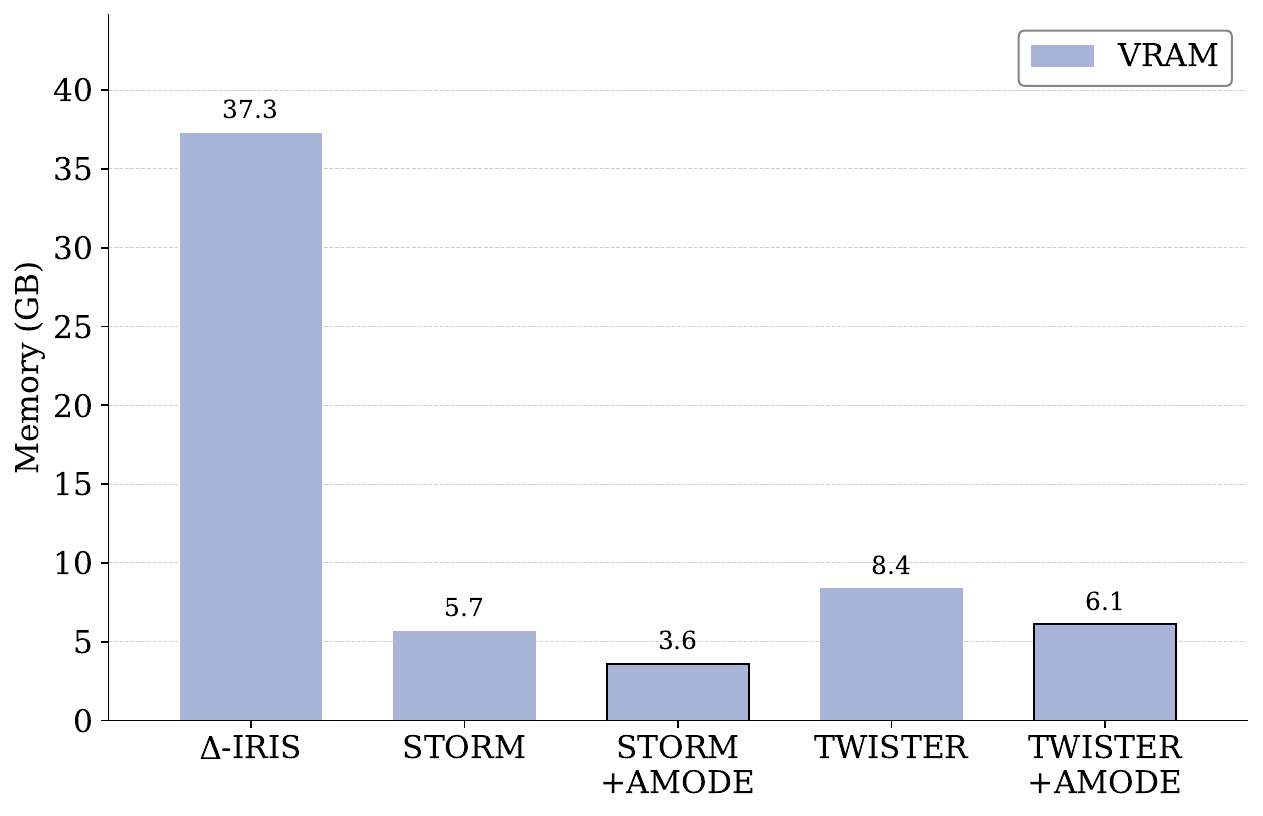}
        \caption{Memory}
        \label{fig:memory}
    \end{subfigure}

    \caption{Training efficiency of different methods
    that are trained on images with resolution of $64 \times 64$ from Atari100K. FLOPs are measured with batch size of 1, while memory measured under default batchsize reported in official papers. All values are measured with a single NVIDIA H100 80GB GPU with mixed precision. For a fair comparison, we do not apply gradient checkpointing for all models. See Appendix C.5 for details.}
    % \vspace{-18pt}
    \label{fig:three_metrics}
\end{figure}

\textbf{Training efficiency.}
Figure~\ref{fig:three_metrics} compares the training cost of the autoencoder/tokenizer, world model, and agent behavior learning stages. Agent behavior learning is often the dominant component because it is not a single actor-critic update: the policy is optimized from imagined trajectories, requiring the learned world model to be rolled out repeatedly over the imagination horizon. Thus, its cost compounds the dynamics model, reward and continuation prediction, action sampling, and policy-value evaluation.
AMODE reduces this cost by changing what the dynamics model has to propagate. Instead of modeling full latent states at every step, AMODE separates persistent content from action-conditioned motion and lets the Transformer operate on a compact residual representation. This directly lowers the world-model cost and reduces the cost of imagined rollouts used for behavior learning. As shown in Figure~\ref{fig:three_metrics}, applying AMODE to both STORM and TWISTER consistently reduces FLOPs and peak memory while leaving the visual tokenizer unchanged. The improvement therefore comes from removing temporal redundancy in the transition model rather than weakening the visual representation.

We also include $\Delta$-IRIS \cite{micheli2024efficient} as a representative efficient Transformer-based world model as baseline. Although $\Delta$-IRIS is designed to reduce the number of discrete tokens by encoding stochastic deltas, it remains expensive in this comparison because much of its computation is still image-centric. Its context-aware autoencoder conditions both encoding and decoding on past frames and actions, and the decoder reconstructs images using feature maps extracted from previous frames. Its dynamics model further introduces continuous I-tokens, obtained by an auxiliary CNN over frames, so part of the world-model cost still comes from image-level convolutional processing. Finally, policy learning in $\Delta$-IRIS is performed from reconstructed observations: each imagined step requires decoding predicted $\Delta$-tokens back into an image, after which the actor-critic processes the reconstructed frame. This explains why $\Delta$-IRIS has high FLOPs and memory despite using fewer discrete tokens. In contrast, AMODE-enhanced latent-space TSSM agents avoid repeatedly propagating redundant visual content during dynamics learning and imagination, leading to lower resource requirements.

\subsection{Long-horizon Controllability}

Figure~\ref{fig:rollout-error} evaluates long-horizon prediction error using frame-level MAE. The qualitative rollout shows that STORM accumulates visible artifacts as predictions progress, while STORM+AMODE better preserves object location and background consistency. Quantitatively, AMODE reduces the growth rate of MAE for both STORM and TWISTER across rollout horizons, indicating that motion-content decomposition mitigates error accumulation during imagination. This supports the central design choice of AMODE: by carrying persistent content through a stable anchor and predicting only compact action-conditioned motion, the world model avoids repeatedly regenerating redundant visual structure and produces more temporally coherent rollouts.

\begin{table}[t]
\centering

{\small
\setlength{\tabcolsep}{4pt}
\begin{tabular}{lcc}
\toprule
Method & HNS Mean & HNS Median \\
\midrule
STORM        & 127\% & 58\% \\
STORM+(1)    & 140\% & 67\% \\
STORM+(2)    & 134\% & 64\% \\
STORM+AMODE  & \textbf{145\%} & \textbf{70\%} \\
\bottomrule
\end{tabular}
}
\caption{Ablation studies. (1) denotes motion decomposition, and (2) denotes action-grounded diversity regularization with temporal discriminators.}
\label{table:ablations}
% \vspace{-13pt}
\end{table}

\subsection{Ablation Studies}
Table~\ref{table:ablations} isolates the contribution of each component in AMODE using STORM as the backbone. Motion decomposition alone already provides a large improvement over STORM, increasing both mean and median HNS, which confirms that modeling action-conditioned residual motion over a stable content anchor is the primary source of the gain. The regularization-only variant also improves performance, showing that action-grounded diversity and temporal discrimination help mitigate action-insensitive or incoherent rollouts even without the full decomposition. Combining both components gives the best result. Overall, the ablation supports the design of AMODE as a lightweight but structured extension, where the main efficiency and performance gains come from motion-centric dynamics and the auxiliary objectives further stabilize imagination.

\paragraph{Diversity Regularization under Strong Action-independent Motion.}

\begin{figure}[t]
    \centering
    \includegraphics[width=0.9\linewidth]{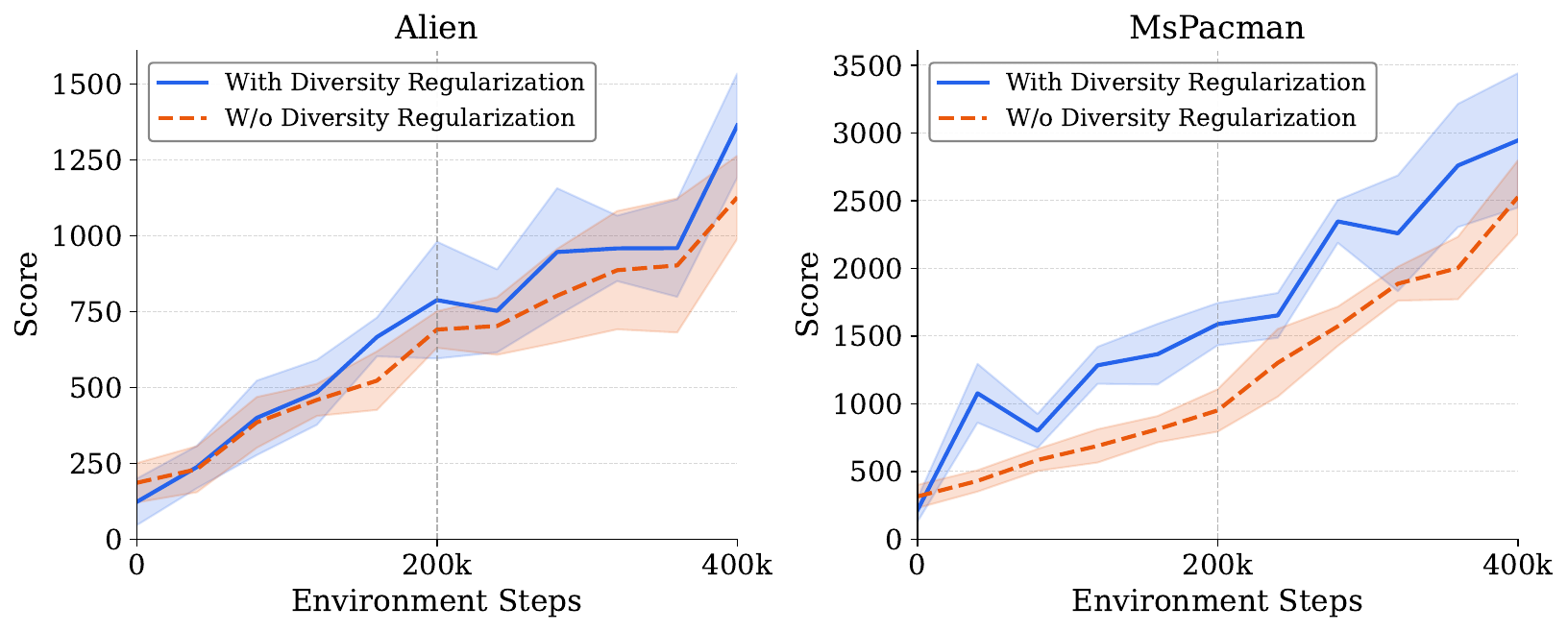}
    \caption{
    Effect of diversity regularization in Atari environments with strong action-independent motion. 
    }
    \label{fig:diversity_reg_action_independent}
    % \vspace{-14pt}
\end{figure}

We empirically show whether the diversity term introduces an obvious failure mode in environments with strong action-independent motion. The diversity loss is intended only as a weak anti-collapse regularizer, not as a constraint that forces every latent motion factor to vary with the action. In particular, action-independent dynamics are still supervised by the dynamics, reconstruction, reward, continuation, and temporal adversarial objectives. To examine this issue, we compare variants with and without diversity regularization on Alien and Ms. Pacman, both of which contain substantial autonomous NPC motion. As shown in Figure~\ref{fig:diversity_reg_action_independent}, adding the diversity term does not degrade performance in either environment and yields higher returns, especially later in training. While this does not prove that the diversity gradients are always perfectly aligned with only action-dependent motion, it suggests that the regularizer is not empirically harmful in these NPC-heavy settings and may help reduce action-insensitive transition collapse while remaining compatible with autonomous environment dynamics. 

\section{Conclusion}
We presented AMODE, a motion-centric learning extension for lightweight and temporally accurate TSSM-based world models. By anchoring transitions on slowly varying content and predicting only action-driven residual motion, AMODE reduces redundant computation and enables more compact dynamics modeling. We further introduced an action-grounded diversity objective to mitigate action insensitivity and sparse temporal discriminators to stabilize long-horizon rollouts. Experiments on Atari100K and DeepMind Visual Control Suite show consistent improvements over state-of-the-art world models, particularly under aggressive compression. Overall, AMODE highlights motion-centric representations as an effective direction for scalable and efficient imagination.

\bibliography{aaai2027}

% ---- arXiv version only: the appendix is typeset in ONE column, with left-aligned headings
\onecolumn
\makeatletter
\def\section{\@startsection{section}{1}{\z@}{-2.0ex plus -0.5ex minus -.2ex}{3pt plus 2pt minus 1pt}{\Large\bf\raggedright}}
\makeatother
\raggedbottom % no stretched vertical glue next to unbreakable tables and figures
\SetAlFnt{\small} % Algorithm 1 would otherwise be taller than a page together with its heading
\appendix
\setcounter{secnumdepth}{2}
\numberwithin{theorem}{section}

\section{Detailed Algorithm}
\label{app:algo}

\begin{algorithm}[H]
\caption{World Model Training with Motion-Content Decomposition. The \colorbox{motion}{box} refers to the motion-content decomposition via action-conditioned delta-based latent transitions, the \colorbox{discriminator}{box} refers to the sparse temporal discriminator for temporal regularization, and the \colorbox{action}{box} refers to the action-grounded diversity  regularization enforcing action-sensitive dynamics.}
    \KwIn{Batch size B, batch of sequences $\{(o_t, a_t, r_t, c_t)\}_{t=1}^T$, number of training steps $S$, available action set $\mathcal{A}$, valid starting indices $\{\mathcal{T}_k\}_{k \in \mathcal{K}}$ learning rates $\eta_{\phi}$, $\eta_{\omega}$, adversarial sampling lengths $\mathcal{K}$, adversarial sequences number $\{m_i\}_{i \in \{1,\dots,|\mathcal{K}|\}}$ adversarial weight $\beta_{\mathtt{adv}}$, diversity weight $\beta_{\mathtt{div}}$}
    \KwOut{World model parameters $\phi$, discriminator parameters $\{\omega_i\}_{i \in \{1,\dots,|\mathcal{K}|\}}$}
    
    \For{step $s = 1$ to $S$}{
        % Encode observations: 
        Image encoder: $z_t = q_{\phi}(o_t)$
        % \tcp*{\scriptsize$\triangleleft$ Encoding}
        
        % Reconstruct observations: 
        Image decoder: $\hat{o}_t = p_{\phi}(z_t)$\;
        
        \colorbox{motion}{Transformer network: $\Delta m_{t+1} = f_{\phi}\left(\{\mathcal{M}(\mathtt{sg}(z_k), \mathtt{sg}(z_{k-1}))\}_{k=1}^{t},\; a_{1:t}\right)$}\;

        \colorbox{motion}{Dynamic predictor: $\hat{z}_{t+1} = g^{D}_{\phi}\left(z_t + g^{\mathtt{MoL}}_{\phi}(\Delta m_{t+1})\right)$}\;

        Reward predictor: $\hat{r}_{t+1} =g^{R}_{\phi}\left(z_t + g^{\mathtt{MoL}}_{\phi}(\Delta m_{t+1})\right)$\;
        
        Continuation predictor: $\hat{c}_{t+1} =g^{C}_{\phi}\left(z_t + g^{\mathtt{MoL}}_{\phi}(\Delta m_{t+1})\right)$\; 

        \colorbox{action}{Sample alternative action $\tilde a_{t} \sim \mathcal{A}, \quad \tilde a_{t} \neq a_{t}$}\;
        % \tcp*{\scriptsize$\triangleleft$ Action-grounded Diversity Regularization}
        
        \colorbox{action}{Re-predict motion with same history: 
        $\Delta \tilde m_{t+1} = f_{\phi}\left(\{\mathcal{M}(\mathtt{sg}(z_k), \mathtt{sg}(z_{k-1}))\}_{k=1}^{t},\; \tilde a_{t},a_{1:t-1}\right)$}\;
        
        \colorbox{action}{Lift alternative motion: 
        $\Delta \tilde z_{t+1} = g^{\mathtt{MoL}}_{\phi}\left(\Delta \tilde m_{t+1}\right)$}\;
        
        \colorbox{action}{Diversity loss:
        $\mathcal{L}_{\mathtt{div}}(\phi)
        $ following Eq.~\ref{equa:diversity-loss-discrete}}\; 

        \For{$k_i \in \mathcal{K}$}{
        \colorbox{discriminator}{Sample start indices
        $\mathcal{T}_{k_i}^{(m_i)} \subset \mathcal{T}_{k_i}$ uniformly without replacement}\;
    
        \colorbox{discriminator}{Collect action windows
        $\{a_{t:t+k_i-1} \mid t \in \mathcal{T}_{k_i}^{(m_i)}\}$}\;
    
        \colorbox{discriminator}{Generate imagined latent subsequences
        $\{\hat z_{t:t+k_i} \mid t \in \mathcal{T}_{k_i}^{(m_i)}\}$}\;
    
        \colorbox{discriminator}{Sample corresponding real latent subsequences
        $\{z_{t:t+k_i} \mid t \in \mathcal{T}_{k_i}^{(m_i)}\}$ from the posterior}\;
    
        \colorbox{discriminator}{Form real and imagined latent-action pairs:
        $x_{t:t+k_i}=(z_{t:t+k_i},a_{t:t+k_i-1})$,
        $\hat x_{t:t+k_i}=(\hat z_{t:t+k_i},a_{t:t+k_i-1})$}\;
    
        \colorbox{discriminator}{\parbox{0.88\linewidth}{Compute discriminator loss:
        \[
        \mathcal{L}_{D}(\omega_i)
        =
        \mathbb{E}_{t \sim \mathcal{T}_{k_i}^{(m_i)}}
        \Big[
            \max(0, 1 + D_{\omega_i}(\hat x_{t:t+k_i}))
            +
            \max(0, 1 - D_{\omega_i}(x_{t:t+k_i}))
        \Big]
        \]}}\;
    
        \colorbox{discriminator}{Update discriminator parameters:
        $\omega_i \leftarrow \omega_i - \eta_{\omega}\nabla_{\omega_i}\mathcal{L}_{D}(\omega_i)$}\;
        }
        
        \colorbox{discriminator}{\parbox{0.88\linewidth}{Compute world model adversarial loss:
        \[
        \mathcal{L}_{\mathrm{adv}}(\phi)
        =
        -\sum_{k_i \in \mathcal{K}}
        \mathbb{E}_{t \sim \mathcal{T}_{k_i}^{(m_i)}}
        \Big[
        D_{\omega_i}(\hat x_{t:t+k_i})
        \Big]
        \]}}\;
        
        Compute reconstruction loss: $\mathcal{L}_{\mathtt{rec}}(\phi) = \lVert \hat{o}_t - o_t \rVert_2^2$\; 
        
        Compute reward loss: $\mathcal{L}_{\mathtt{rew}}(\phi) = \operatorname{SCE}(\hat{r}_{t+1}, r_{t+1})$\;
        
        Compute continuation loss: $\mathcal{L}_{\mathtt{con}}(\phi) = \operatorname{BCE}(\hat{c}_{t+1}, c_{t+1})$\;
        
        Compute dynamics loss: 
        $\mathcal{L}_{\mathtt{dyn}}(\phi)
        = \beta_{\mathtt{dyn}}
        \max\Big(1,\;
        \mathrm{KL}\big[
        sg(z_{t+1})
        \;\Vert\;
        \hat{z}_{t+1}
        \big]\Big)
        + \beta_{\mathtt{reg}}
        \max\Big(1,\;
        \mathrm{KL}\big[
        z_{t+1}
        \;\Vert\;
        sg(\hat{z}_{t+1})
        \big]\Big)$\;

        Update World Model:
        $\phi \leftarrow \phi - \eta_{\phi} \nabla_{\phi} \mathcal{L}(\phi)$ \\ where 
        $\mathcal{L}(\phi) = \frac{1}{BT}\sum_{n=1}^{B}\sum_{t=1}^{T}(\mathcal{L}_{\mathtt{rec}} + \mathcal{L}_{\mathtt{rew}} + \mathcal{L}_{\mathtt{con}} + \mathcal{L}_{\mathtt{dyn}} + \beta_{\mathtt{adv}}\mathcal{L}_{\mathtt{adv}} + \beta_{\mathtt{div}}\mathcal{L}_{\mathtt{div}})$\;
    }
\end{algorithm}

Following prior work~\citep{hafner2023mastering, robine2023transformer, zhang2024storm}, we encode each image observation $o_t$ using a convolutional variational autoencoder (VAE) with categorical latent variables. The encoder outputs a continuous logit representation
\begin{equation}
    z_t = e_{\phi}(o_t) \in \mathbb{R}^{N \times K},
\end{equation}
where $N=32$ denotes the number of categorical variables and $K=32$ denotes the number of classes for each variable. These logits parameterize the categorical posterior
\begin{equation}
    q_{\phi}(\zeta_t \mid o_t)
    =
    \operatorname{Cat}\!\left(\operatorname{softmax}(z_t)\right),
    \qquad
    \zeta_t \sim q_{\phi}(\zeta_t \mid o_t),
\end{equation}
where $\zeta_t$ denotes the sampled categorical stochastic latent. Throughout AMODE, and in particular in the motion extractor, $z_t$ refers to the continuous encoder logits rather than the sampled categorical latent $\zeta_t$. Thus, latent differencing and motion compression are performed in logit space:
\begin{equation}
    \mathcal{M}_{k}(z_t,z_{t-k})
    =
    g^{\mathtt{MoC}}_{\phi}
    \left(
    \mathbbm{1}\!\left(\lVert z_t-z_{t-k}\rVert_2>\epsilon\right)
    \odot
    (z_t-z_{t-k})
    \right).
\end{equation}
This convention matches the main method: the residual $z_t-z_{t-k}$ is a difference between continuous logit representations, not a subtraction between categorical samples.

The sampled categorical latent is used for observation reconstruction,
\begin{equation}
    \hat{o}_t = p_{\phi}(\zeta_t),
\end{equation}
and the encoder-decoder pair is trained jointly so that the categorical posterior preserves visual information useful for reconstruction and control.

The Transformer dynamics model predicts an action-conditioned compact motion representation $\Delta m_{t+1}$ from the history of compressed logit-space motion features and actions. The predicted compact motion is lifted back to the full logit dimensionality,
\begin{equation}
    \Delta z_{t+1}
    =
    g^{\mathtt{MoL}}_{\phi}(\Delta m_{t+1}),
\end{equation}
and combined with the current logit representation as a content anchor. The dynamics head then outputs predicted logits for the next categorical posterior:
\begin{equation}
    \hat{z}_{t+1}
    =
    g^{D}_{\phi}\!\left(z_t+\Delta z_{t+1}\right).
\end{equation}
The predicted logits $\hat{z}_{t+1}$ parameterize the predicted categorical distribution
\begin{equation}
    \hat{q}_{\phi}(\zeta_{t+1}\mid o_{\le t},a_{\le t})
    =
    \operatorname{Cat}\!\left(\operatorname{softmax}(\hat{z}_{t+1})\right).
\end{equation}
The reward and continuation predictors are applied to the same predicted logit-space transition representation:
\begin{equation}
\setlength{\tabcolsep}{0.1pt}
\renewcommand{\arraystretch}{1.2}
\begin{tabular}{rllrl}
    & Reward Predictor: & &
    $\hat{r}_{t+1}
    =
    g^{R}_{\phi}
    \left(
    z_t+g^{\mathtt{MoL}}_{\phi}(\Delta m_{t+1})
    \right)$, \\
    & Continue Predictor: & &
    $\hat{c}_{t+1}
    =
    g^{C}_{\phi}
    \left(
    z_t+g^{\mathtt{MoL}}_{\phi}(\Delta m_{t+1})
    \right)$ .
\end{tabular}
\end{equation}
Both predictors are implemented as lightweight multi-layer perceptrons (MLPs). This design follows prior Dreamer-style model-based RL approaches while adapting the latent transition to AMODE's motion-centric formulation: static content is carried through the anchor $z_t$, whereas action-conditioned changes are represented by $\Delta z_{t+1}$.

\paragraph{World Model Losses.}
Given a training batch of $B$ sequences of length $T$, consisting of image observations $o_{1:T}$, actions $a_{1:T}$, rewards $r_{1:T}$, and episode continuation indicators $c_{1:T}$, the world model parameters $\phi$ are optimized by minimizing
\begin{equation}
\mathcal{L}(\phi)
=
\frac{1}{BT}
\sum_{n=1}^{B}
\sum_{t=1}^{T}
\left(
\mathcal{L}_{\mathtt{rec}}
+
\mathcal{L}_{\mathtt{rew}}
+
\mathcal{L}_{\mathtt{con}}
+
\mathcal{L}_{\mathtt{dyn}}
+
\beta_{\mathtt{adv}}\mathcal{L}_{\mathtt{adv}}
+
\beta_{\mathtt{div}}\mathcal{L}_{\mathtt{div}}
\right).
\end{equation}

The reward and continuation losses train the world model to predict quantities required for imagination-based behavior learning. Following DreamerV3~\citep{hafner2023mastering}, reward prediction is optimized using a symlog cross-entropy (SCE) loss, which improves numerical stability across tasks with different reward scales. Episode continuation is modeled as a Bernoulli variable and trained using binary cross-entropy (BCE). The reconstruction loss trains the categorical VAE to preserve visual information in the sampled stochastic latent $\zeta_t$:
\begin{subequations}
\begin{align}
\mathcal{L}_{\mathtt{rew}}(\phi)
&=
\operatorname{SCE}(\hat{r}_{t+1}, r_{t+1}), \\
\mathcal{L}_{\mathtt{con}}(\phi)
&=
\operatorname{BCE}(\hat{c}_{t+1}, c_{t+1}), \\
\mathcal{L}_{\mathtt{rec}}(\phi)
&=
\lVert \hat{o}_{t} - o_{t} \rVert_2^2 .
\end{align}
\end{subequations}

The dynamics loss aligns the predicted categorical distribution parameterized by $\hat{z}_{t+1}$ with the encoder posterior parameterized by $z_{t+1}=e_{\phi}(o_{t+1})$. Although the notation uses $z$ for consistency with the main method, the KL divergence below is taken between categorical distributions induced by the corresponding logits:
\begin{equation}
    q_{\phi}(\zeta_{t+1}\mid o_{t+1})
    =
    \operatorname{Cat}\!\left(\operatorname{softmax}(z_{t+1})\right),
    \qquad
    \hat{q}_{\phi}(\zeta_{t+1}\mid o_{\le t},a_{\le t})
    =
    \operatorname{Cat}\!\left(\operatorname{softmax}(\hat{z}_{t+1})\right).
\end{equation}
To stabilize training and prevent representational collapse, we use a symmetric KL objective with stop-gradient operators:
\begin{align}
\mathcal{L}_{\mathtt{dyn}}(\phi)
&=
\beta_{\mathtt{dyn}}
\max\Big(
1,\;
\mathrm{KL}\big[
q_{\phi}(\zeta_{t+1}\mid o_{t+1};\mathtt{sg}(z_{t+1}))
\;\Vert\;
\hat{q}_{\phi}(\zeta_{t+1}\mid o_{\le t},a_{\le t};\hat{z}_{t+1})
\big]
\Big)
\nonumber\\
&\quad+
\beta_{\mathtt{reg}}
\max\Big(
1,\;
\mathrm{KL}\big[
q_{\phi}(\zeta_{t+1}\mid o_{t+1};z_{t+1})
\;\Vert\;
\hat{q}_{\phi}(\zeta_{t+1}\mid o_{\le t},a_{\le t};\mathtt{sg}(\hat{z}_{t+1}))
\big]
\Big).
\end{align}
where $\mathtt{sg}(\cdot)$ denotes the stop-gradient operator. The first term trains the transition model to predict the encoder posterior, while the second term regularizes the encoder toward consistency with the predicted dynamics without allowing gradients to flow into the transition model. Clipping the KL divergence with $\max(1,\cdot)$ prevents over-optimization once sufficient agreement is achieved and improves robustness during early training. We set $\beta_{\mathtt{dyn}}=0.5$ and $\beta_{\mathtt{reg}}=0.1$.

The adversarial loss $\mathcal{L}_{\mathtt{adv}}$ and the action-grounded diversity loss $\mathcal{L}_{\mathtt{div}}$ are defined in the main manuscript.

\paragraph{Agent Behavior Learning.}

The actor and critic are optimized using imagined rollouts produced by the learned world model. To enable a fair comparison with prior world-model-based agents, we follow the agent learning protocol introduced in DreamerV3~\citep{hafner2023mastering}. Policy learning is performed entirely in latent space. The latent states from sampled sequences are reshaped across batch and temporal dimensions, yielding $B^{\mathtt{img}}=B\times T$ initial states for imagination.

The world model imagines trajectories over a horizon of $H=15$ using the Transformer dynamics model. At each imagined step, the dynamics model predicts compact motion $\Delta m_{t+1}$, lifts it to a logit-space residual $\Delta z_{t+1}=g^{\mathtt{MoL}}_{\phi}(\Delta m_{t+1})$, and produces predicted next logits $\hat{z}_{t+1}=g^{D}_{\phi}(z_t+\Delta z_{t+1})$. The agent state is defined using the current content anchor and the predicted motion update:
\begin{equation}
    s_t
    =
    \left\{
    z_t,\,
    \Delta z_t
    \right\},
\end{equation}
where $z_t$ denotes the current logit representation and $\Delta z_t$ denotes the action-conditioned logit-space motion residual. Both the actor and critic are implemented as lightweight MLPs with parameters $\theta$ and $\psi$, respectively:
\begin{equation}
\setlength{\tabcolsep}{10pt}
\begin{tabular}{ll}
    Actor Network: & $a_t \sim \pi_{\theta}(\cdot \mid s_t)$, \\
    Critic Network: & $v_t = V_{\psi}(s_t)$ .
\end{tabular}
\end{equation}

In accordance with DreamerV3, the critic is trained to minimize a symlog cross-entropy loss over discretized $\lambda$-returns computed from imagined rollouts, where rewards and continuation probabilities are predicted by the world model:
\begin{equation}
\begin{aligned}
R_t^{\lambda}
&=
\hat{r}_{t+1}
+
\gamma \hat{c}_{t+1}
\Bigl(
(1-\lambda)V_{\psi}(s_{t+1})
+
\lambda R_{t+1}^{\lambda}
\Bigr), \\
R_{H+1}^{\lambda}
&=
V_{\psi}(s_{H+1}) .
\end{aligned}
\end{equation}
Rather than relying on a separate target network, the critic bootstraps from its own predictions beyond the imagination horizon. To stabilize this process, we introduce an additional regularization term that encourages consistency with an exponential moving average (EMA) version of the critic, denoted by $V_{\psi'}$. The critic loss is
\begin{equation}
\mathcal{L}_{\mathtt{critic}}(\psi)
=
\frac{1}{BH}
\sum_{b=1}^{B}
\sum_{t=1}^{H}
\left[
\operatorname{SymlogCrossEnt}\bigl(v_t,R_t^{\lambda}\bigr)
+
\operatorname{SymlogCrossEnt}\bigl(v_t,V_{\psi'}(s_t)\bigr)
\right].
\label{equation:critic_loss}
\end{equation}

The actor is trained to maximize predicted returns using REINFORCE~\citep{williams1992simple}, with an entropy bonus to promote exploration during both real data collection and imagined rollouts:
\begin{equation}
\mathcal{L}_{\mathtt{actor}}(\theta)
=
\frac{1}{BH}
\sum_{b=1}^{B}
\sum_{t=1}^{H}
\left[
-
\mathtt{sg}(A_t^{\lambda})
\log \pi_{\theta}(a_t\mid s_t)
-
\eta\,
\mathrm{H}\!\left(\pi_{\theta}(\cdot\mid s_t)\right)
\right].
\end{equation}
The advantage is computed as
\begin{equation}
    A_t^{\lambda}
    =
    \frac{R_t^{\lambda}-V_{\psi}(s_t)}
    {\max(1,S)}.
\end{equation}
To maintain stable learning dynamics across Atari environments, return magnitudes are scaled using exponential moving average statistics of the $5^{\mathrm{th}}$ and $95^{\mathrm{th}}$ percentiles of the batch:
\begin{equation}
S
=
\operatorname{EMA}
\left(
\operatorname{Per}(R_t^{\lambda},95)
-
\operatorname{Per}(R_t^{\lambda},5),
\;
\operatorname{momentum}=0.99
\right).
\end{equation}

\section{Related Works}\label{app:detailed-related-works}

Model-based reinforcement learning (MBRL) methods explicitly learn a model of the environment to simulate future trajectories, enabling improved sample efficiency, generalization, and planning. With the success of deep neural networks as function approximators, early MBRL approaches focused on learning differentiable world models via gradient-based optimization. Initial efforts primarily addressed low-dimensional control tasks with proprioceptive observations~\cite{silver2017predictron, henaff2017model, wang2019benchmarking, wang2019exploring}. More recent work has extended these ideas to high-dimensional sensory inputs such as images~\cite{kaiser2019model, hafner2019learning}.

One of the earliest image-based MBRL approaches is SimPLe~\cite{kaiser2019model}, which learns a pixel-level world model using a convolutional autoencoder to predict future observations and rewards. The learned model is then used to train a policy with Proximal Policy Optimization (PPO)~\cite{schulman2017proximal} on reconstructed trajectories. PlaNet~\cite{hafner2019learning} instead introduced a latent-space formulation based on a Recurrent State-Space Model (RSSM), combining stochastic latent variables with deterministic recurrent dynamics implemented using a gated recurrent unit (GRU)~\cite{cho2014learning}. PlaNet performs planning via model predictive control and demonstrated strong performance on visual continuous-control benchmarks~\cite{tassa2018deepmind}.

Building on this framework, Dreamer~\cite{hafner2019dream} proposed learning both a policy and a value function directly from imagined latent trajectories, avoiding pixel-space rollouts. DreamerV2~\cite{hafner2020mastering} extended this approach to Atari by replacing Gaussian latents with categorical variables trained using straight-through gradients~\cite{bengio2013estimating}. DreamerV3~\cite{hafner2023mastering} further introduced architectural and training refinements, including symlog-scaled reward and value predictions, layer normalization~\cite{ba2016layer}, and normalization of returns using exponential moving averages of return percentiles. These changes enabled stable scaling across diverse domains using a single set of hyperparameters and allowed DreamerV3 to outperform specialized model-free and model-based baselines.

In parallel, MuZero~\cite{schrittwieser2020mastering} combined a learned dynamics model with Monte Carlo Tree Search (MCTS)~\cite{coulom2006efficient} to achieve superhuman performance in precision planning domains such as Chess, Go, and Shogi. Rather than reconstructing observations, MuZero focuses on predicting abstract quantities relevant for planning, including rewards, values, and policies. EfficientZero~\cite{ye2021mastering} later improved sample efficiency by introducing self-supervised consistency objectives, achieving strong performance in data-limited Atari settings.

MBRL has also been applied extensively to robotics and embodied control. DayDreamer~\cite{wu2023daydreamer} demonstrated that locomotion and manipulation skills can be learned using DreamerV2~\cite{hafner2021mastering} in simulated robotic environments, while RoboDreamer~\cite{zhou2024robodreamer} leveraged compositional skill representations to generate novel actions. UniSim~\cite{yang2024learning} proposed a diffusion-based world model that generates multiple plausible future observations conditioned on robot actions. However, these approaches remain limited in their ability to fully capture environment-specific motion dynamics and physical interactions, particularly when generalizing beyond their training distributions.

Several recent works emphasize latent-space planning and long-horizon reasoning. LatentDriver~\cite{xiao2025learning} performs planning entirely in latent space by conditioning a probabilistic planner on a scene-level class token to predict action distributions and future latent states. LS-Imagine~\cite{li2025openworld} and LUMOS~\cite{nematollahi2025lumos} focus on learning long-horizon skills through extensive imagined rollouts in the latent space of learned world models. DreMa~\cite{barcellona2025dream} generates additional imitation learning data by applying equivariant transformations to a small set of demonstrations, improving generalization under limited supervision.

Additional work incorporates hierarchical abstractions, structured planning, and offline objectives. DTAMP~\cite{hong2023diffused} jointly trains a goal-conditioned encoder, actor, and critic, using diffusion-based milestone planning to predict shortest paths to goals and integrating milestone generation with sequential decision making. HIPS~\cite{kujanpaa2023hierarchical} learns subgoal representations via a training-only detector, encodes them with a VQ-VAE, and performs test-time planning using a subgoal-conditioned low-level policy. Offline ML-IRL~\cite{zeng2023demonstrations} estimates a world model from transition data and applies offline inverse reinforcement learning to recover reward functions from expert demonstrations. AIME~\cite{zhang2023action} learns a variational world model from embodiment data with observed actions and infers latent states and actions from observation-only demonstrations. SEMAIL~\cite{wan2023semail} separates task-relevant and distractor latent transitions for observation reconstruction and learns policies by sampling task-relevant imagined trajectories guided by discriminator-based rewards.

RL is also used well beyond the visual benchmarks studied here. In wireless networks, \citet{nguyen2026adaptive} study adaptive resource allocation and semantic priority control for multi-UAV-aided relaying systems, and network access selection for URLLC and eMBB applications across sub-6~GHz, mmWave and THz networks has been addressed with game-theoretic solutions and with multi-agent RL~\citep{nguyen2025network}. Like the settings of this paper, these problems are costly to interact with and require long training under a limited interaction budget, so a learned world model that supports training in imagination is a natural tool, and its cost determines how much imagination is affordable. We have not evaluated AMODE on these domains. We mention them because a compact and cheap motion-centric world model could be useful whenever the state combines slowly varying context with fast, action-dependent changes.

RL can also be seen as a form of continual learning. As the policy improves, the distribution of the collected experience changes, so the world model is trained on a non-stationary stream in which early experience is gradually replaced by later experience, and noise and representation drift accumulate over long training. Continual learning, and its federated variant, studies how to keep what is stable while adapting to what changes. HERO provides a benchmark library for federated continual learning that separates the task split, the client data split and the client task sequence~\citep{nguyen2026hero}. Prototypical exemplar condensation makes rehearsal memory-efficient by storing a few prototypical exemplars instead of many raw samples~\citep{nguyen2026protocore}, and spatio-temporal gradient matching aligns gradients across clients and across tasks, using prototypes to approximate task-wise gradients~\citep{nguyen2025spatio}. These works and AMODE share one principle: separate the stable part of the data from the part that changes, and compress the stable part so that capacity and gradient signal are spent on what actually changes. AMODE applies this principle to the latent dynamics. The content anchor $z_t$ carries the slowly varying content forward untouched, and the Transformer only predicts a compact action-conditioned motion residual. Under the assumptions of Theorem~1, motion residuals lose less energy under a rank-$r$ bottleneck than the full latents, so the compression keeps most of the signal that matters for control, while static content is not a prediction target at every step and fluctuations of the encoder and of static regions do not accumulate in imagined rollouts. We therefore expect AMODE to reduce the noise seen by the world model and the actor-critic over long training, and a less noisy world model should benefit the downstream tasks that consume its predictions, such as the control and resource-allocation problems above, as well as federated unlearning with on-server gradient conflict mitigation~\citep{nguyen2026unlearning} and aggregation in federated low-rank adaptation~\citep{nguyen2025lora}, where noisy or conflicting signals limit what is learned. This is an expectation that we have not tested. Two observations are consistent with it but do not prove it: the standard error over seeds is about half as large with AMODE (Table~\ref{tab:stderr}: Atari HNS 11\% $\rightarrow$ 6\% for STORM and 9\% $\rightarrow$ 5\% for TWISTER), and the main-text long-horizon evaluation shows a slower growth of the prediction error. We did not test AMODE under task switches, non-stationary rewards or federated training. Combining the motion-centric world model with prototype-based replay or gradient matching across tasks is a natural direction for future work.

\section{Experimental Details}
\label{app:experiment-details}

\subsection{Atari100K}

\subsubsection{Experiment results}
The Atari100k benchmark consists of 26 Atari games with discrete action spaces of up to 18 actions, evaluated under a strict budget of 100k environment interactions. Due to the standard frame-skip setting of four and repeated actions across skipped frames, this corresponds to approximately 400k raw frames, or about 1.85 hours of real-time gameplay.
Agent human-normalized score is calculated as
% ${\scriptstyle \text{normalized score}} = (\text{agent score} - \text{random score})/(\text{human score} - \text{random score})$
${\scriptstyle \text{normalized score}} = \frac{\text{agent score} - \text{random score}}{\text{human score} - \text{random score}}$
which measures performance relative to a random policy, normalized by the gap between human and random scores. The human baseline is estimated by allowing the human player to familiarize themselves with each game under the same interaction budget.
We compare against recent model-based methods that do not employ look-ahead search or planning mechanisms~\cite{hafner2023mastering,zhang2024storm,burchilearning}. Incorporating such components is orthogonal to AMODE and left for future work.

\par\medskip\begin{center}\begin{minipage}{\linewidth}
    \captionof{table}{Agent scores and human-normalized performance on the 26 Atari-100k games, averaged over 5 seeds. Best results per game are shown in bold. Performance curves for each individual game are provided in the Appendix \ref{app:atari-curves}.}
    \centering
    \setlength{\tabcolsep}{3pt}
    \scriptsize
    \resizebox{\textwidth}{!}{%
    \begin{tabular}{lrrrrrrr>{\columncolor{amodegray}}r r>{\columncolor{amodegray}}r r>{\columncolor{amodegray}}r}
    \toprule
    Game & Random & Human & SimPLe & IRIS & DreamerV3 & $\Delta$-IRIS & TWM & \shortstack{TWM\\+AMODE} & STORM & \shortstack{STORM\\+AMODE} & TWISTER & \shortstack{TWISTER\\+AMODE} \\ 
    \midrule
    Alien & 228 & 7128 & 617 & 420 & 959 & 391 & 675 & 921 & 984 & 1356 & 970 & \textbf{1602} \\
    Amidar & 6 & 1720 & 74 & 143 & 139 & 64 & 122 & 142 & 205 & 213 & 184 & \textbf{228} \\
    Assault & 222 & 742 & 527 & \textbf{1524} & 706 & 1123 & 683 & 806 & 801 & 891 & 721 & 845 \\
    Asterix & 210 & 8503 & 1128 & 854 & 932 & \textbf{2492} & 1116 & 1175 & 1028 & 1267 & 1306 & 1185 \\
    Bank Heist & 14 & 753 & 34 & 53 & 649 & \textbf{1148} & 467 & 452 & 641 & 592 & 942 & 1015 \\
    Battle Zone & 2360 & 37188 & 4031 & 13074 & 12250 & 11825 & 5068 & 8526 & 13540 & 14400 & 9920 & \textbf{14780} \\
    Boxing & 0 & 12 & 8 & 70 & 78 & 70 & 78 & 75 & 80 & 78 & \textbf{88} & 88 \\
    Breakout & 2 & 30 & 16 & 84 & 31 & \textbf{302} & 20 & 19 & 16 & 22 & 35 & 40 \\
    Chopper Command & 811 & 7388 & 979 & 1565 & 420 & 1183 & 1697 & 1913 & 1888 & \textbf{2150} & 910 & 1765 \\
    Crazy Climber & 10780 & 35829 & 62584 & 59324 & \textbf{97190} & 57854 & 71820 & 74685 & 66776 & 76540 & 81880 & 82210 \\
    Demon Attack & 152 & 1971 & 208 & \textbf{2034} & 303 & 533 & 350 & 447 & 165 & 283 & 289 & 305 \\
    Freeway & 0 & 30 & 17 & 31 & 0 & 31 & 24 & 25 & \textbf{34} & 33 & 32 & 32 \\
    Frostbite & 65 & 4335 & 237 & 259 & 909 & 279 & 1476 & \textbf{1610} & 1316 & 1231 & 305 & 410 \\
    Gopher & 258 & 2412 & 597 & 2236 & 3730 & 6445 & 1675 & 4972 & 8240 & 15147 & 22234 & \textbf{23980} \\
    Hero & 1027 & 30826 & 2657 & 7037 & 11161 & 7049 & 7254 & 9364 & 11044 & \textbf{11812} & 8773 & 10630 \\
    James Bond & 29 & 303 & 100 & 463 & 445 & 309 & 362 & 369 & 509 & 521 & \textbf{573} & 585 \\
    Kangaroo & 52 & 3035 & 51 & 838 & 4098 & 2269 & 1240 & 1607 & 4208 & 4812 & 6016 & \textbf{6938} \\
    Krull & 1598 & 2666 & 2205 & 6616 & 7782 & 5978 & 6349 & 7538 & 8413 & 8632 & 8839 & \textbf{10225} \\
    Kung Fu Master & 258 & 22736 & 14862 & 21760 & 21420 & 21534 & 24555 & 27371 & 26182 & \textbf{29344} & 23442 & 27510 \\
    Ms Pacman & 307 & 6952 & 1480 & 999 & 1327 & 1067 & 1588 & 2144 & 2673 & 2945 & 2206 & \textbf{3027} \\
    Pong & $-21$ & 15 & 13 & 15 & 18 & \textbf{20} & 19 & \textbf{20} & 11 & \textbf{20} & \textbf{20} & \textbf{20} \\
    Private Eye & 25 & 69571 & 35 & 100 & 882 & 103 & 87 & 101 & \textbf{7781} & 6875 & 1608 & 2521 \\
    Qbert & 164 & 13455 & 1289 & 746 & 3405 & 1444 & 3331 & 3728 & 4522 & 4762 & 3197 & \textbf{5270} \\
    Road Runner & 12 & 7845 & 5641 & 9615 & 15565 & 10414 & 9107 & 9541 & 17564 & 17757 & 17832 & \textbf{18910} \\
    Seaquest & 68 & 42055 & 683 & 661 & 618 & \textbf{827} & 774 & 731 & 525 & 485 & 532 & 615 \\
    Up N Down & 533 & 11693 & 3350 & 3546 & 7600 & 4072 & 15982 & \textbf{18255} & 7985 & 8214 & 7068 & 8420 \\
    \midrule
    \# Superhuman & 0 & N/A & 1 & 10 & 9 & 11 & 8 & 10 & 10 & 11 & 12 & \textbf{13} \\
    Normed Mean (\%) & 0 & 100 & 33 & 105 & 112 & 139 & 96 & 110 & 127 & 145 & 162 & \textbf{178} \\
    Normed Median (\%) & 0 & 100 & 13 & 29 & 49 & 53 & 51 & 56 & 58 & 70 & 77 & \textbf{89} \\
    \bottomrule
    \end{tabular}%
    }
    \label{table:results_atari100k}
\end{minipage}\end{center}\par\medskip

\clearpage
\subsubsection{Atari 100K Evaluation Curves}
\label{app:atari-curves}
\par\medskip\begin{center}\begin{minipage}{\linewidth}
    \centering

    % -------- Row 1 --------
    \includegraphics[width=0.19\textwidth]{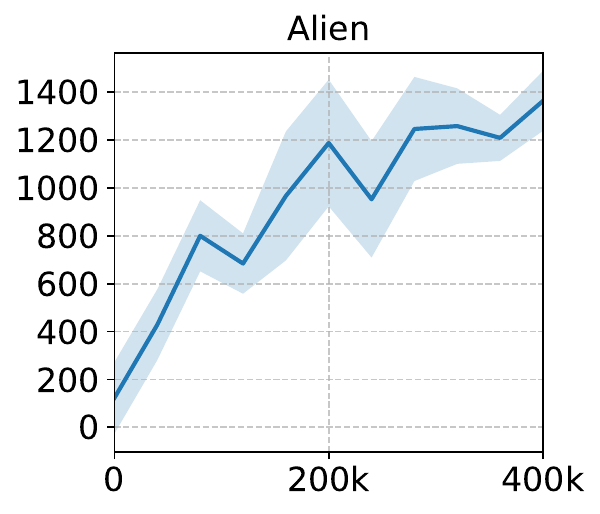}
    \includegraphics[width=0.19\textwidth]{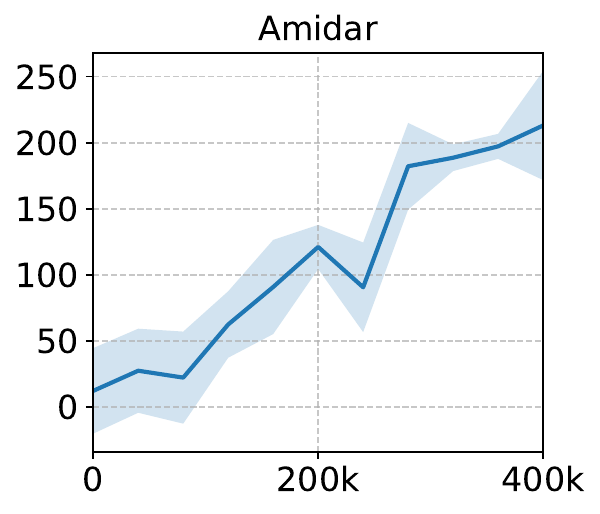}
    \includegraphics[width=0.19\textwidth]{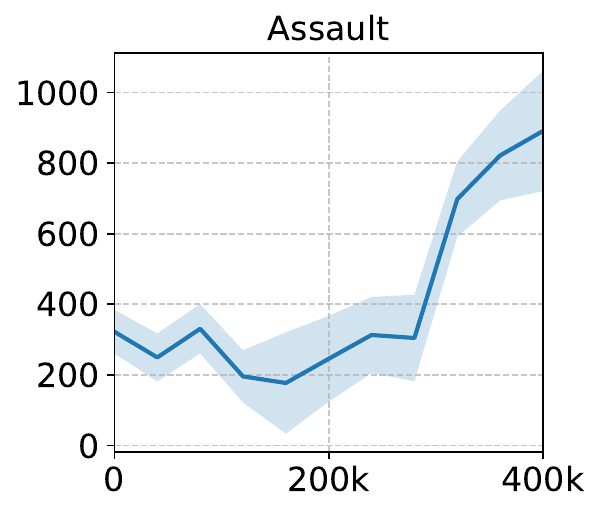}
    \includegraphics[width=0.19\textwidth]{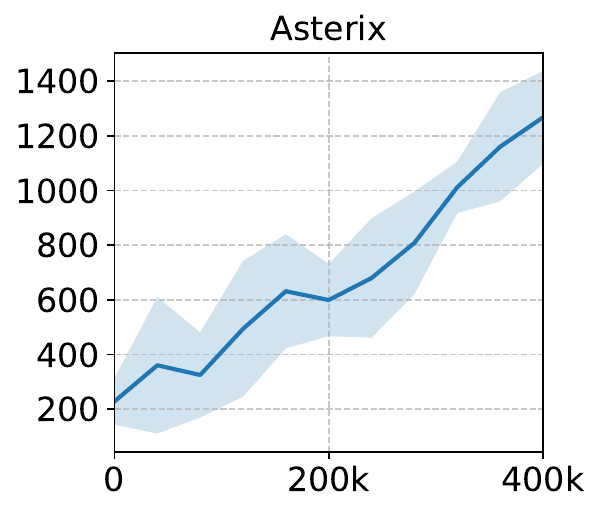}
    \includegraphics[width=0.19\textwidth]{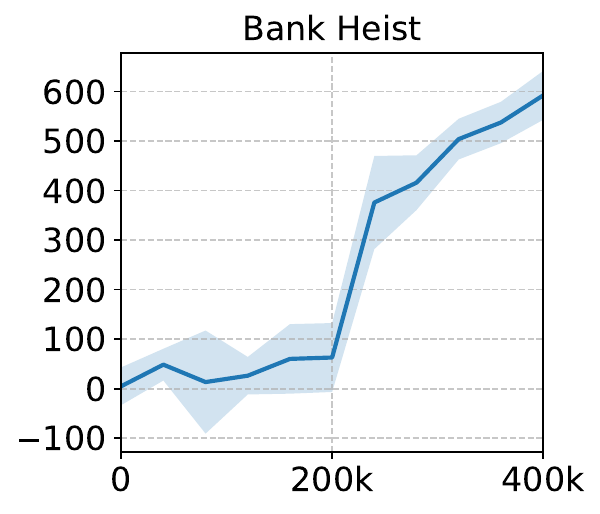}

    % -------- Row 2 --------
    \includegraphics[width=0.19\textwidth]{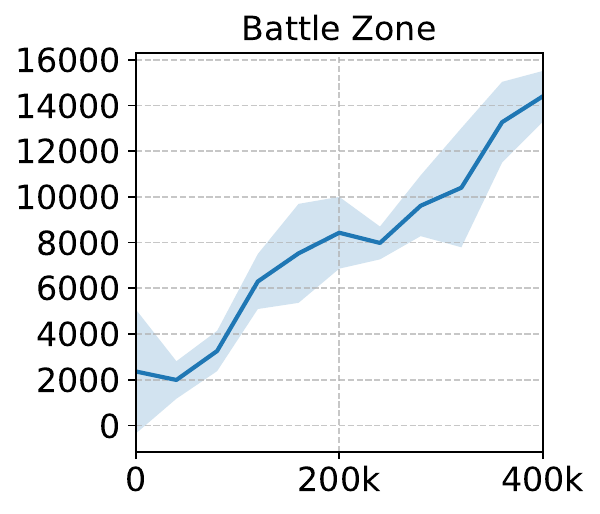}
    \includegraphics[width=0.19\textwidth]{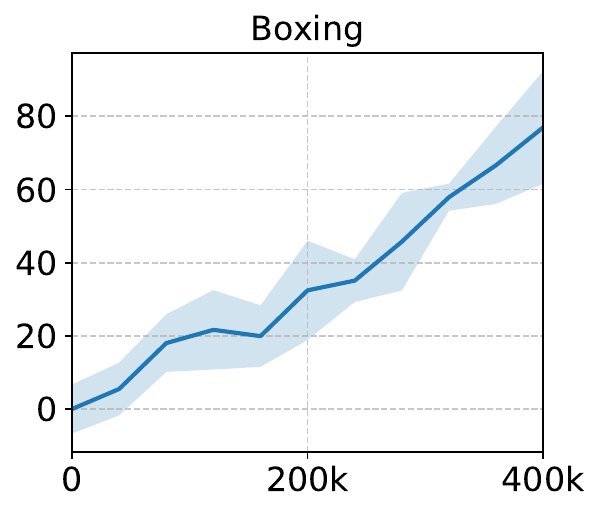}
    \includegraphics[width=0.19\textwidth]{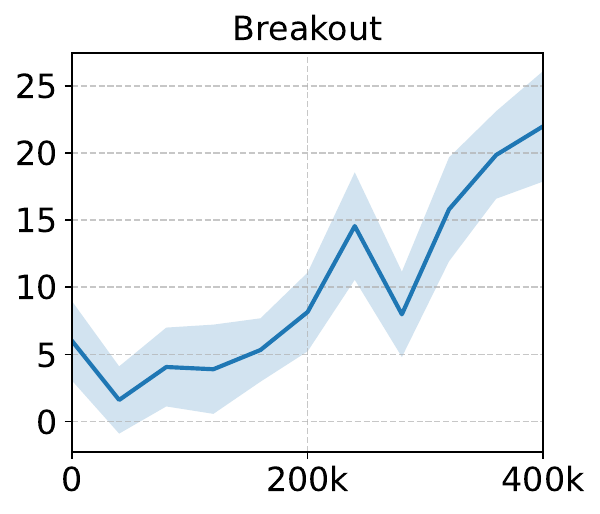}
    \includegraphics[width=0.19\textwidth]{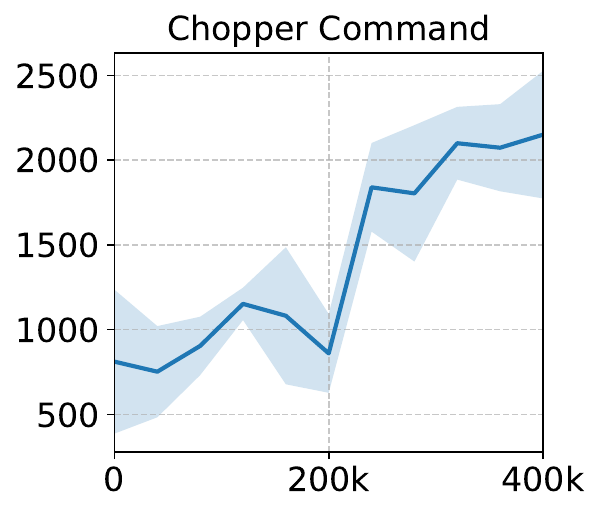}
    \includegraphics[width=0.19\textwidth]{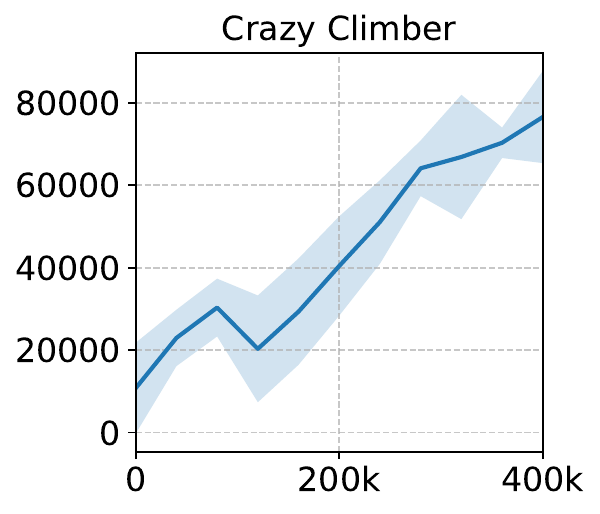}

    % -------- Row 3 --------
    \includegraphics[width=0.19\textwidth]{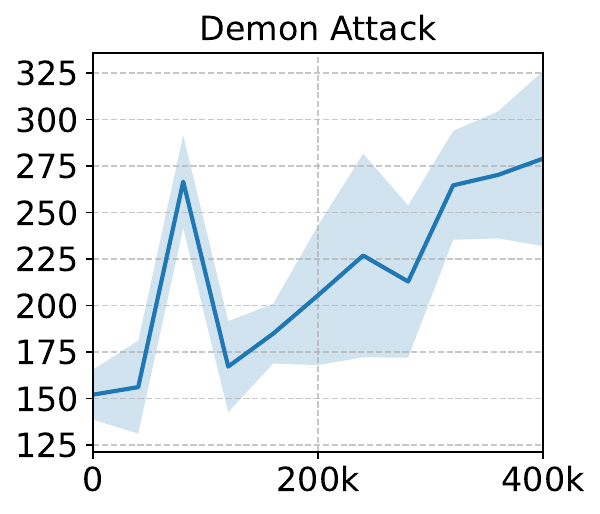}
    \includegraphics[width=0.19\textwidth]{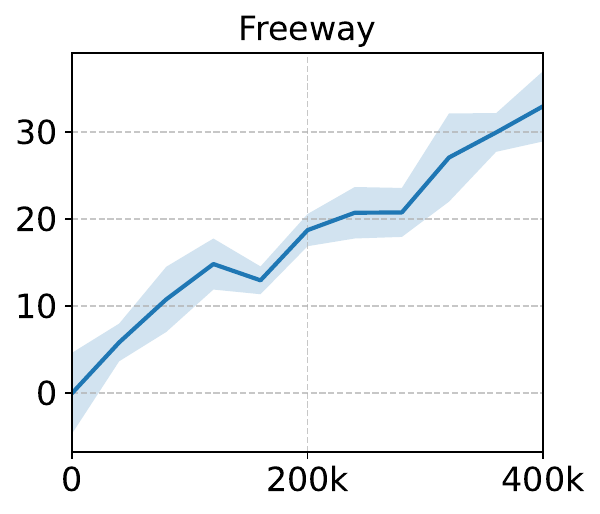}
    \includegraphics[width=0.19\textwidth]{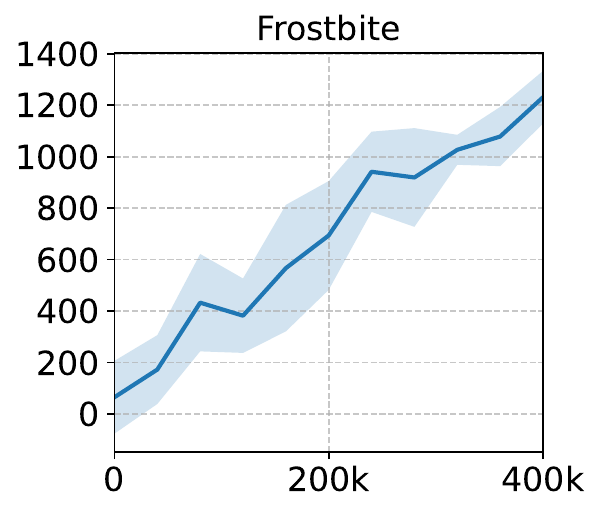}
    \includegraphics[width=0.19\textwidth]{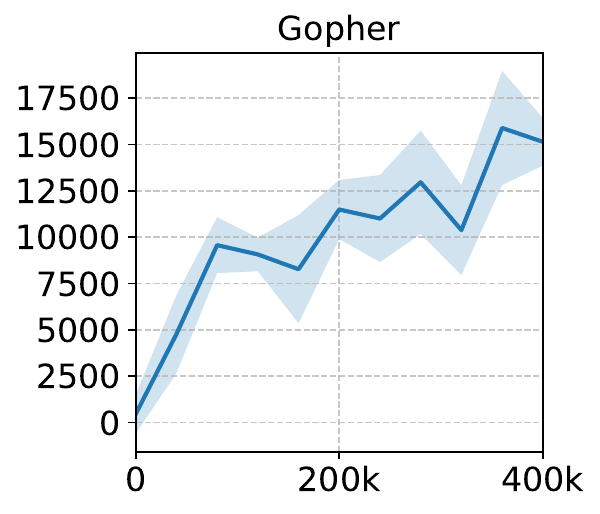}
    \includegraphics[width=0.19\textwidth]{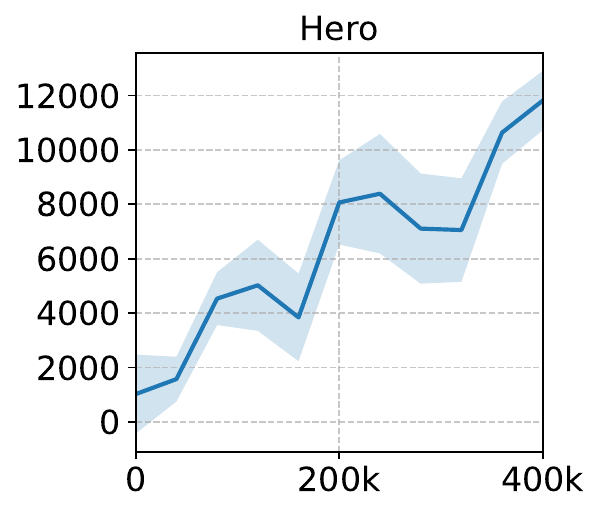}

    % -------- Row 4 --------
    \includegraphics[width=0.19\textwidth]{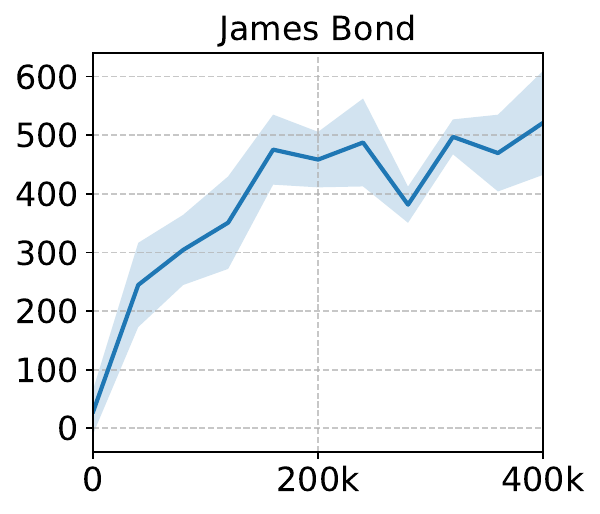}
    \includegraphics[width=0.19\textwidth]{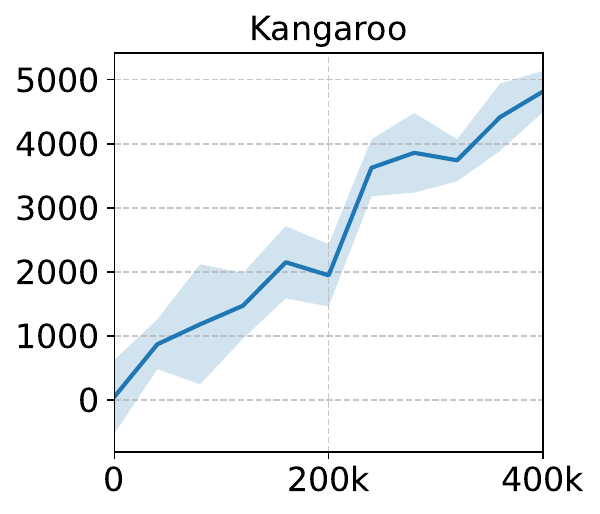}
    \includegraphics[width=0.19\textwidth]{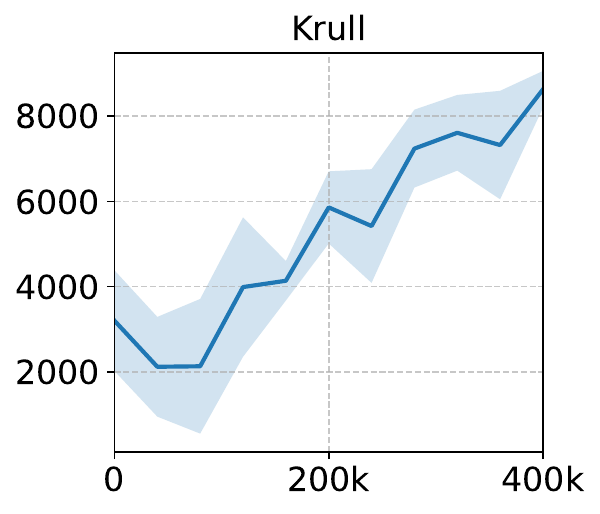}
    \includegraphics[width=0.19\textwidth]{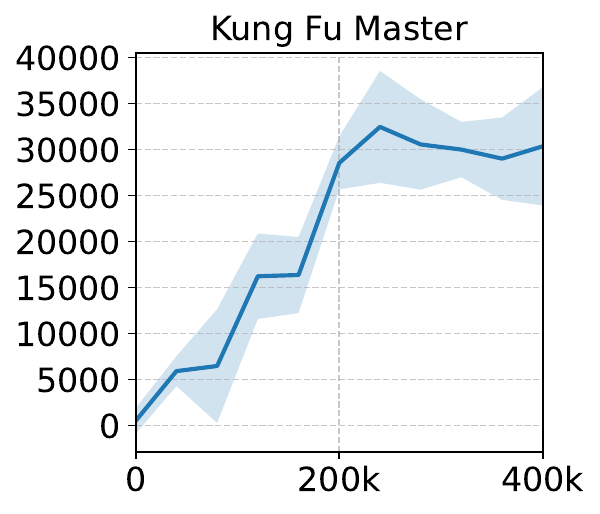}
    \includegraphics[width=0.19\textwidth]{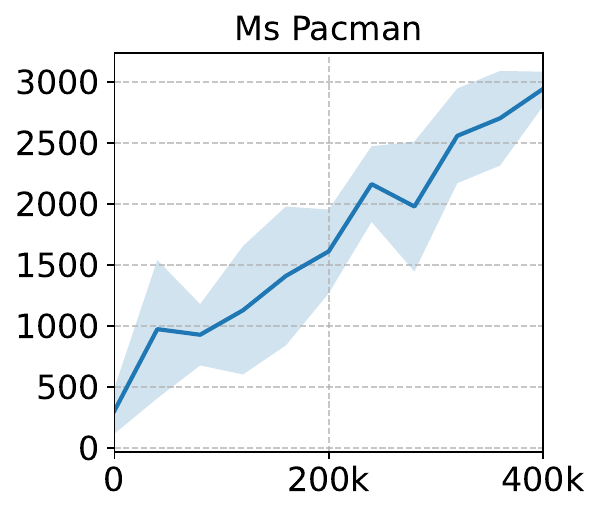}

    % -------- Row 5 --------
    \includegraphics[width=0.19\textwidth]{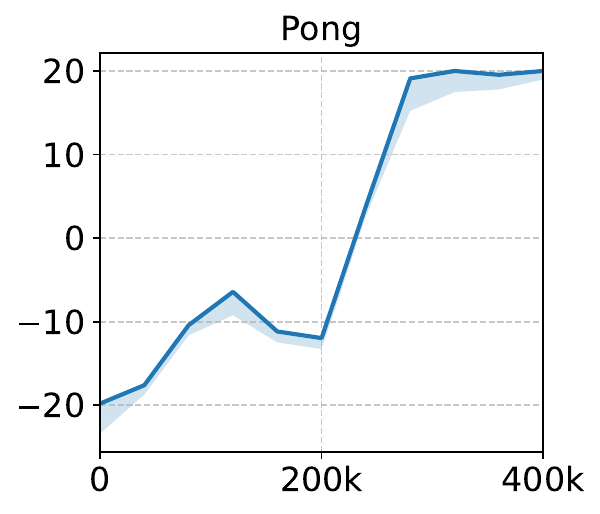}
    \includegraphics[width=0.19\textwidth]{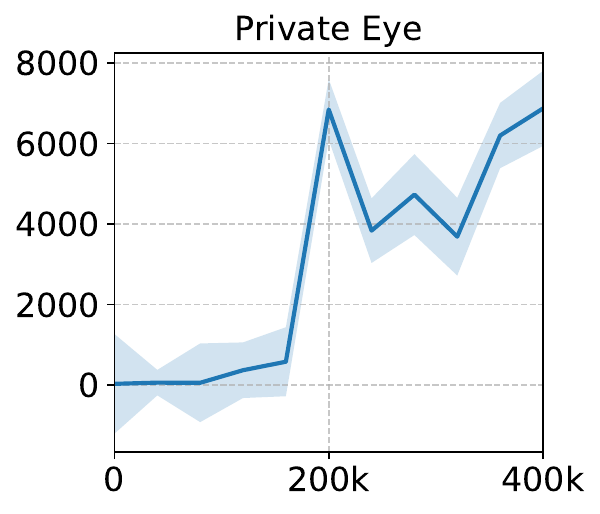}
    \includegraphics[width=0.19\textwidth]{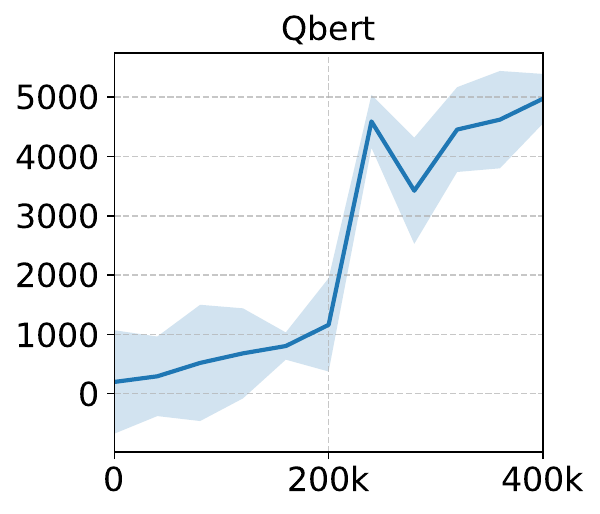}
    \includegraphics[width=0.19\textwidth]{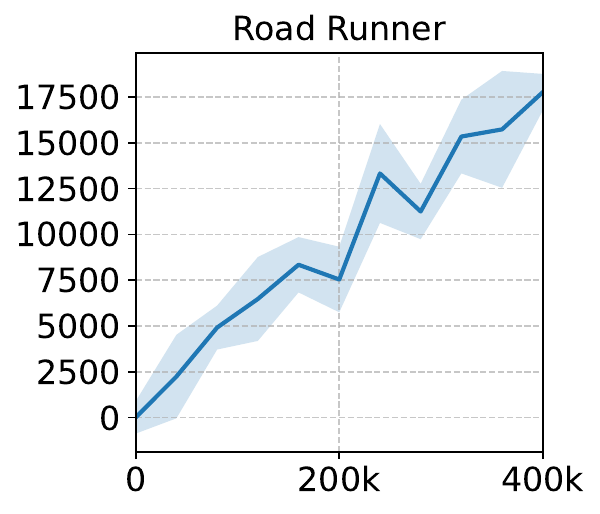}
    \includegraphics[width=0.19\textwidth]{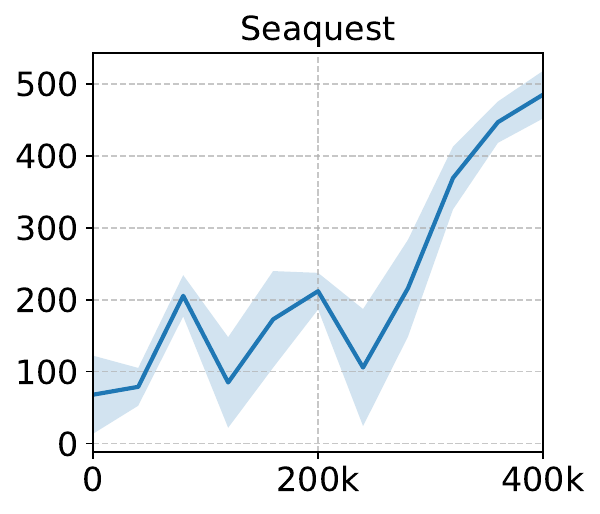}

    % -------- Row 6 --------
    \includegraphics[width=0.19\textwidth]{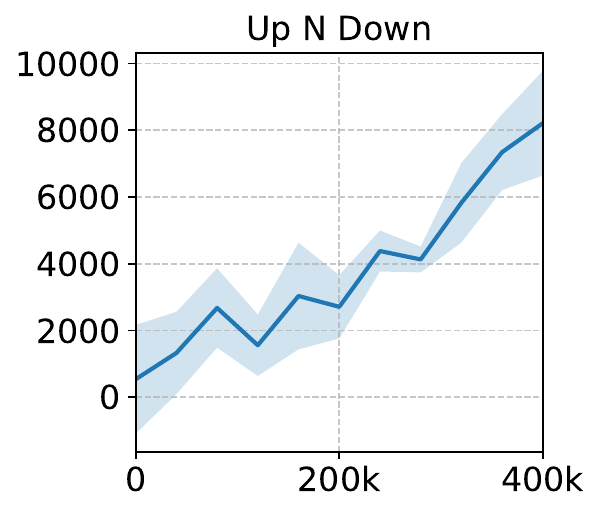}

    \captionof{figure}{
    Evaluation curves of STORM + AMODE on the Atari-100k benchmark across individual games (400K environment steps). Solid lines denote the mean performance over five seeds, while shaded regions indicate the corresponding standard deviation.
    }
    \label{fig:atari_curves_storm}
\end{minipage}\end{center}\par\medskip

\par\medskip\begin{center}\begin{minipage}{\linewidth}
    \centering

    % -------- Row 1 --------
    \includegraphics[width=0.19\textwidth]{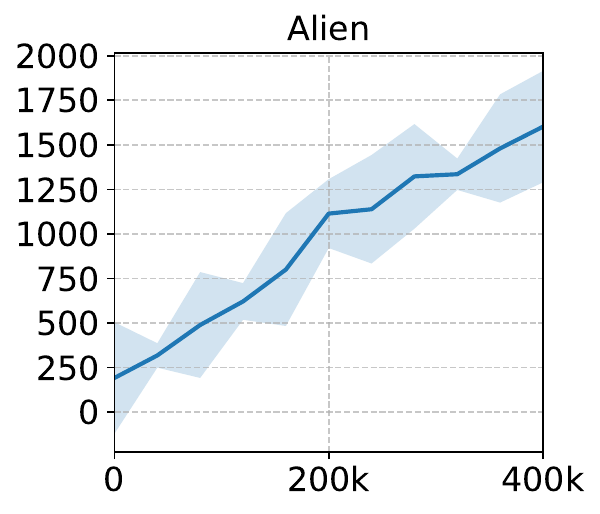}
    \includegraphics[width=0.19\textwidth]{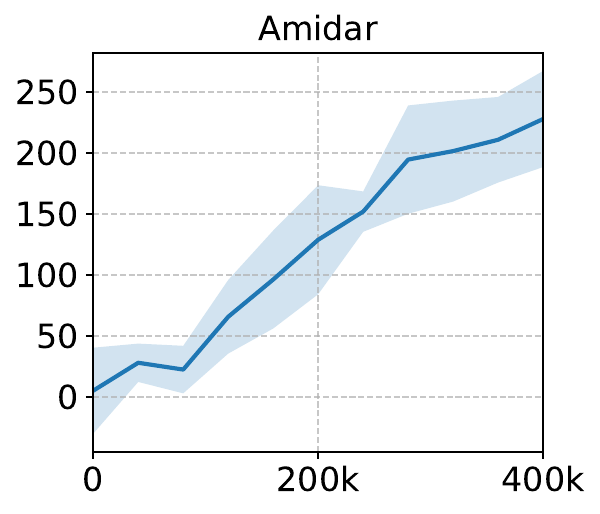}
    \includegraphics[width=0.19\textwidth]{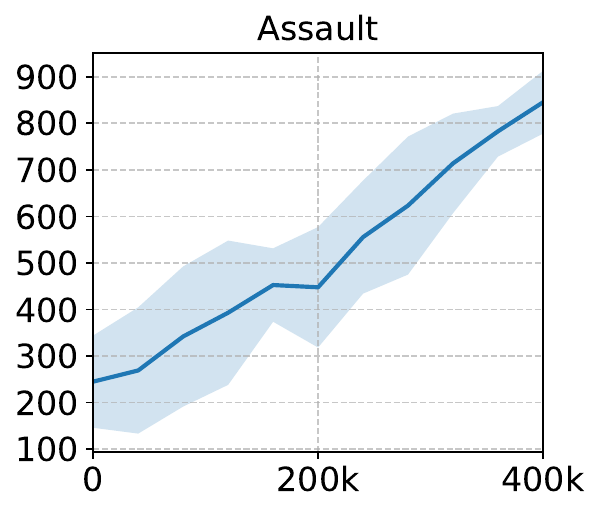}
    \includegraphics[width=0.19\textwidth]{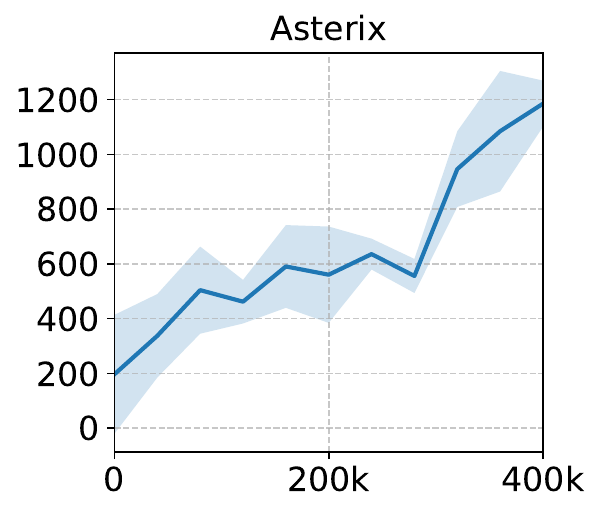}
    \includegraphics[width=0.19\textwidth]{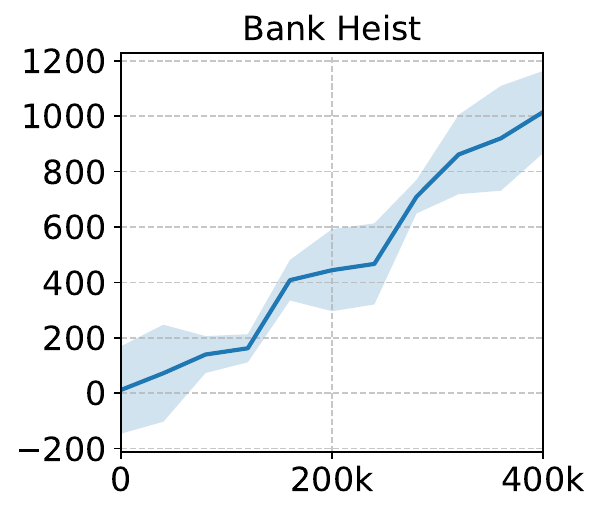}

    % -------- Row 2 --------
    \includegraphics[width=0.19\textwidth]{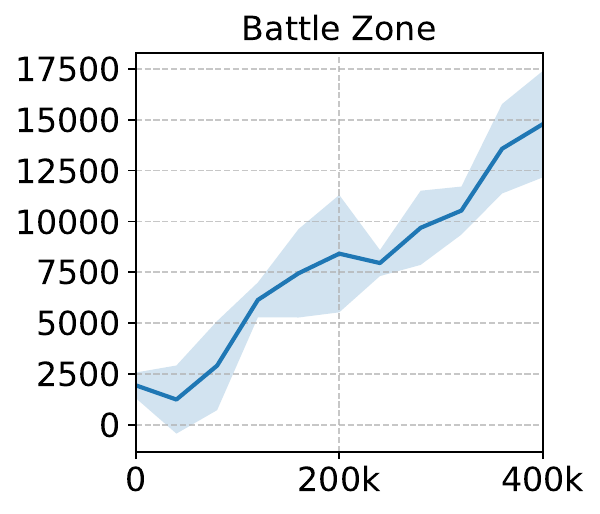}
    \includegraphics[width=0.19\textwidth]{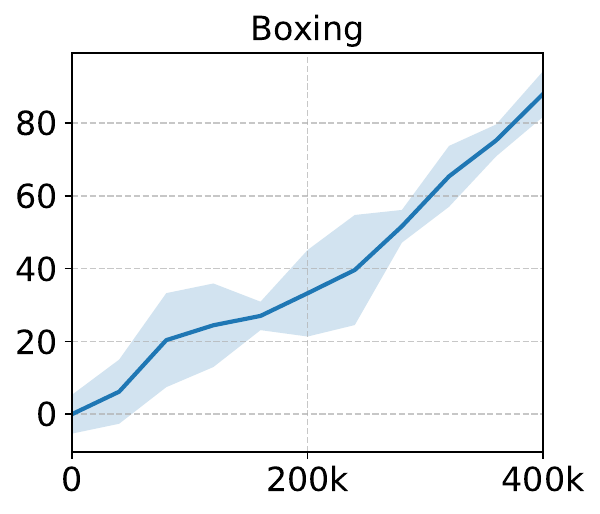}
    \includegraphics[width=0.19\textwidth]{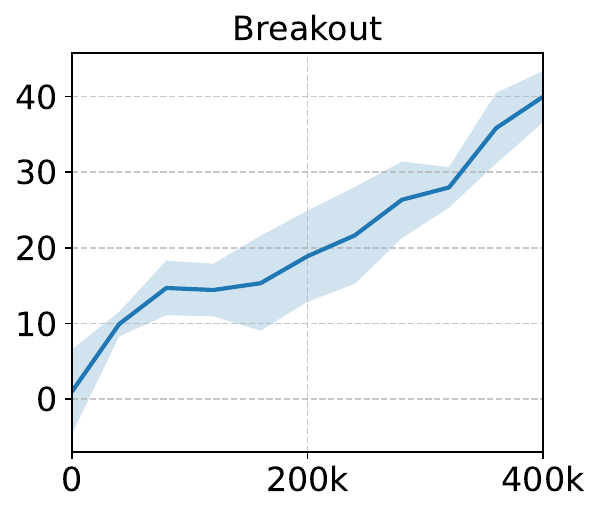}
    \includegraphics[width=0.19\textwidth]{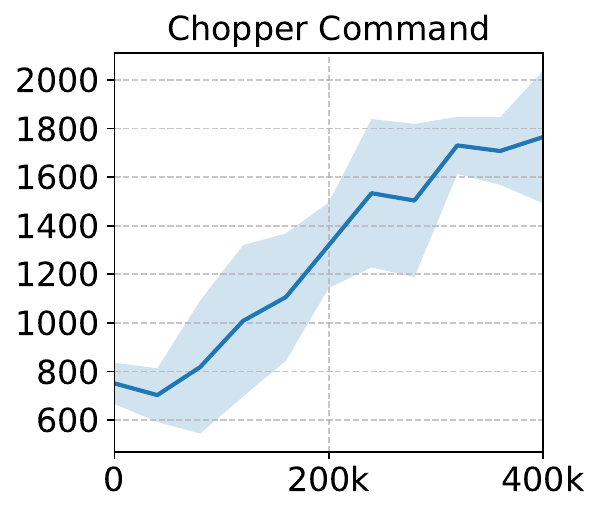}
    \includegraphics[width=0.19\textwidth]{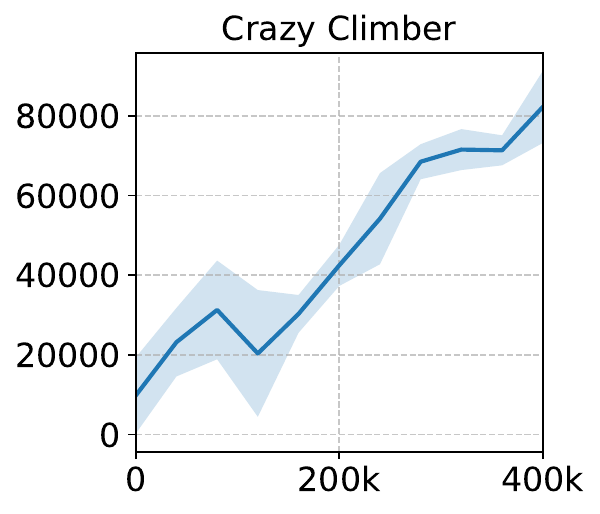}

    % -------- Row 3 --------
    \includegraphics[width=0.19\textwidth]{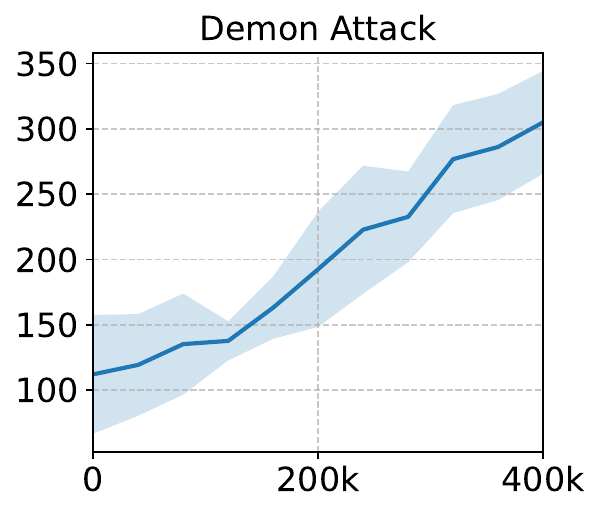}
    \includegraphics[width=0.19\textwidth]{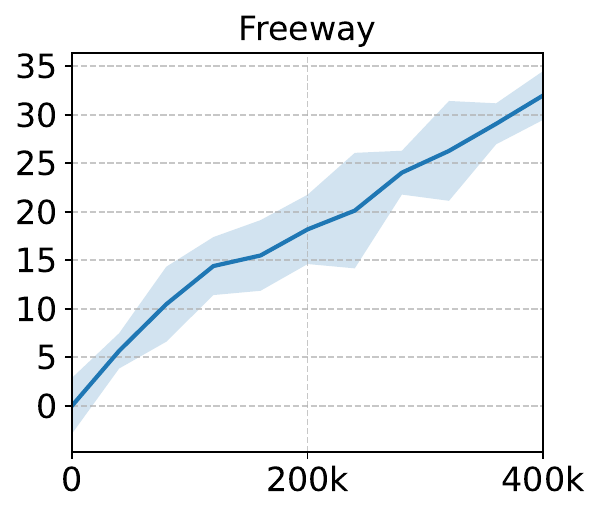}
    \includegraphics[width=0.19\textwidth]{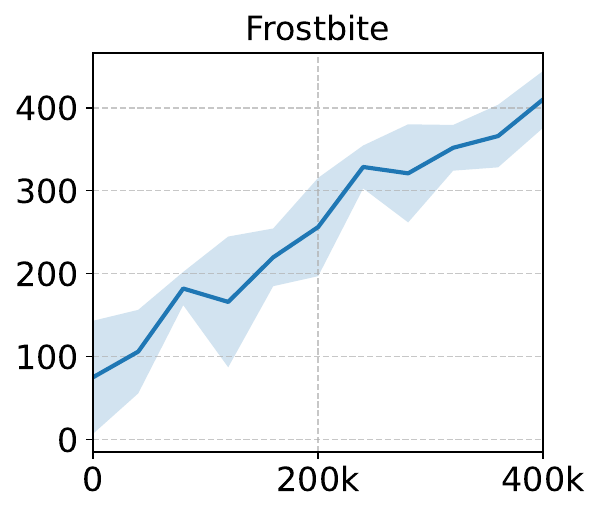}
    \includegraphics[width=0.19\textwidth]{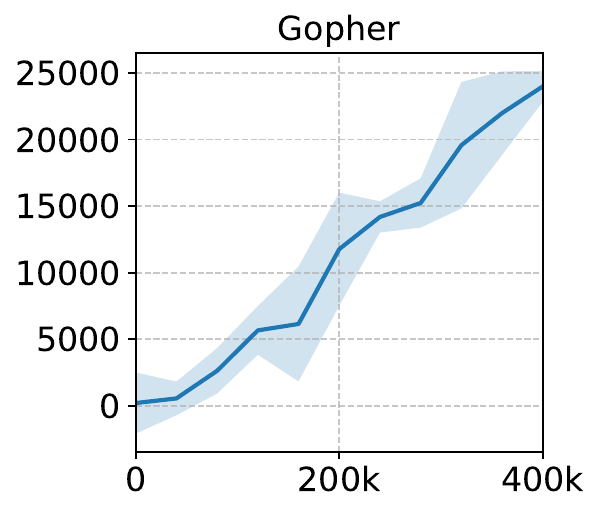}
    \includegraphics[width=0.19\textwidth]{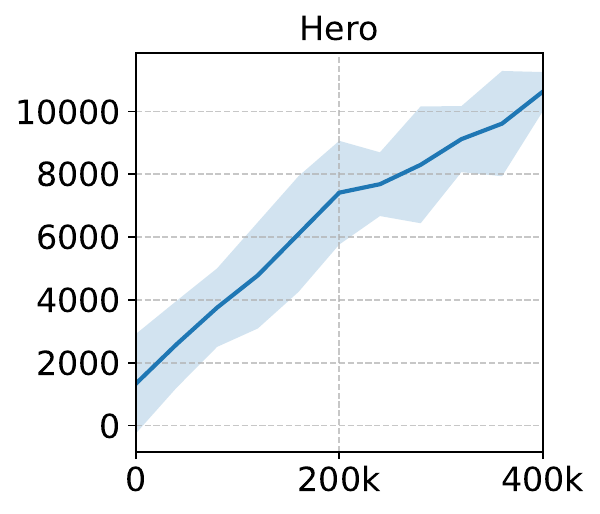}

    % -------- Row 4 --------
    \includegraphics[width=0.19\textwidth]{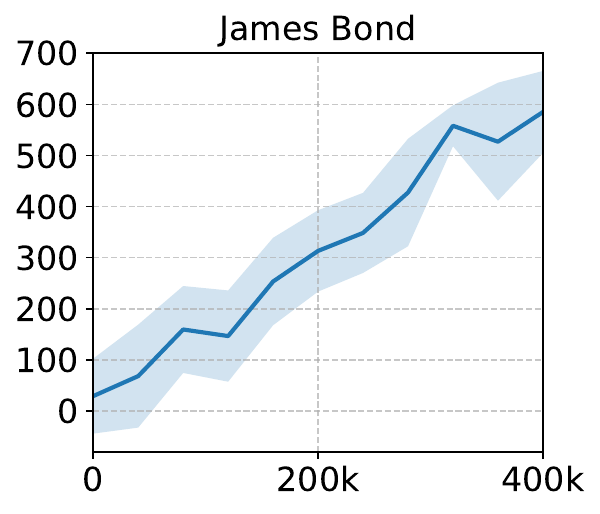}
    \includegraphics[width=0.19\textwidth]{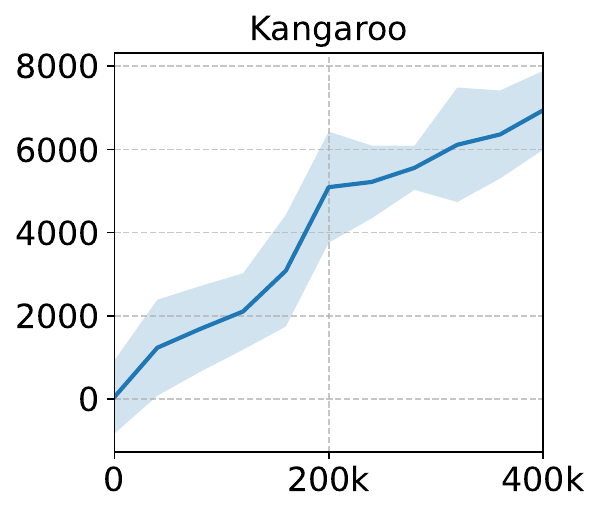}
    \includegraphics[width=0.19\textwidth]{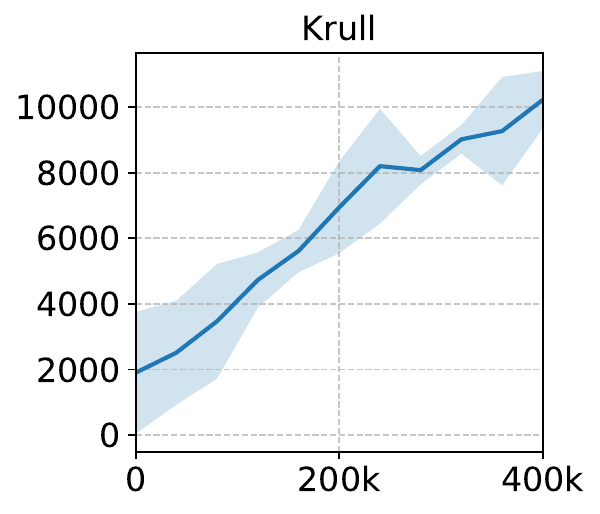}
    \includegraphics[width=0.19\textwidth]{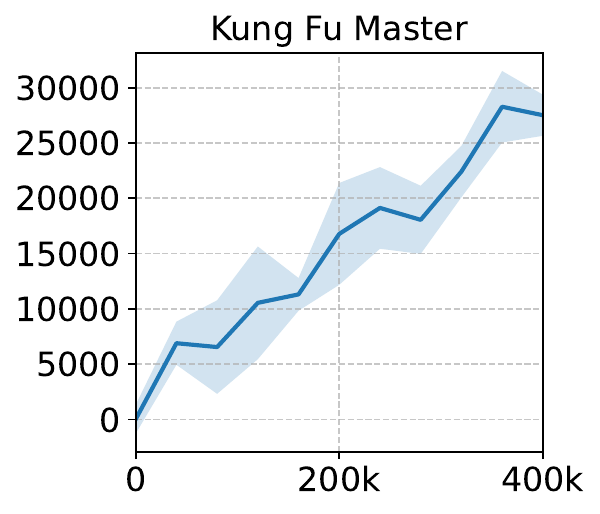}
    \includegraphics[width=0.19\textwidth]{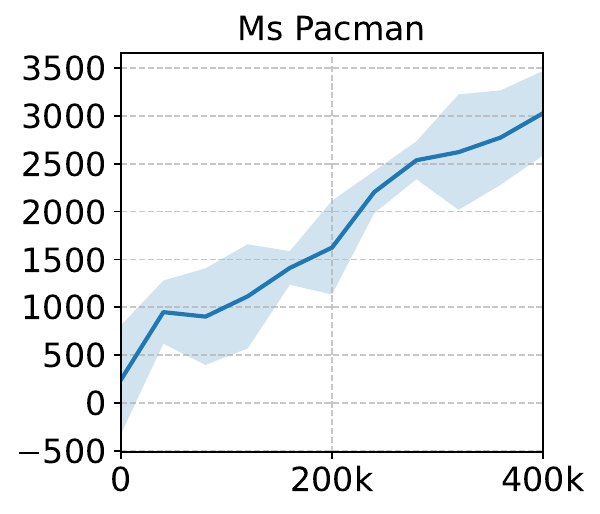}

    % -------- Row 5 --------
    \includegraphics[width=0.19\textwidth]{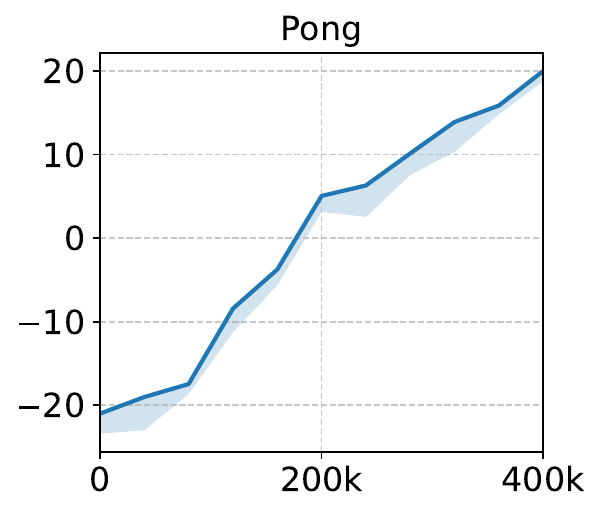}
    \includegraphics[width=0.19\textwidth]{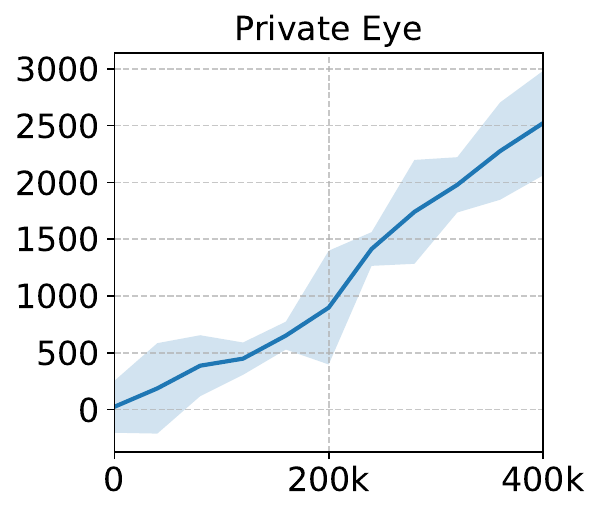}
    \includegraphics[width=0.19\textwidth]{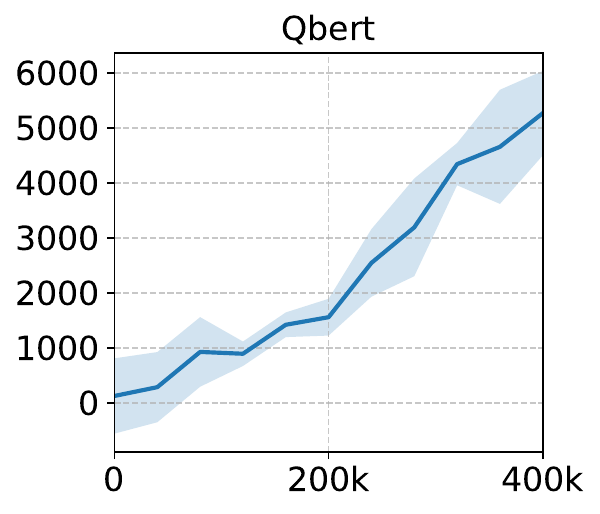}
    \includegraphics[width=0.19\textwidth]{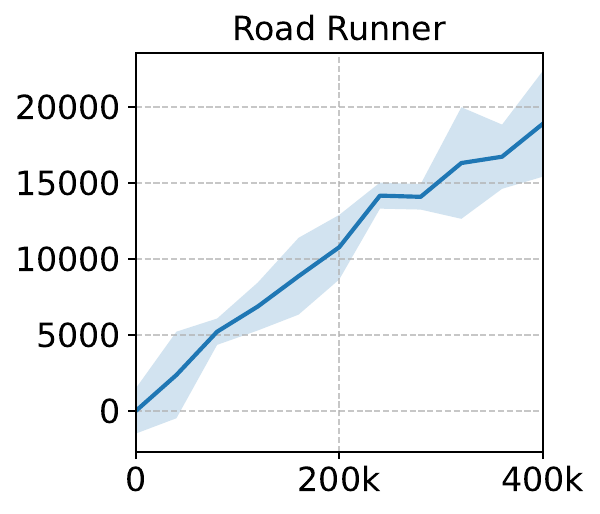}
    \includegraphics[width=0.19\textwidth]{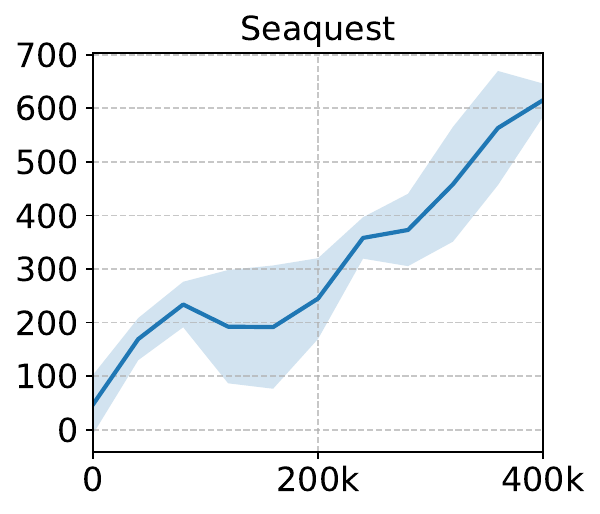}

    % -------- Row 6 --------
    \includegraphics[width=0.19\textwidth]{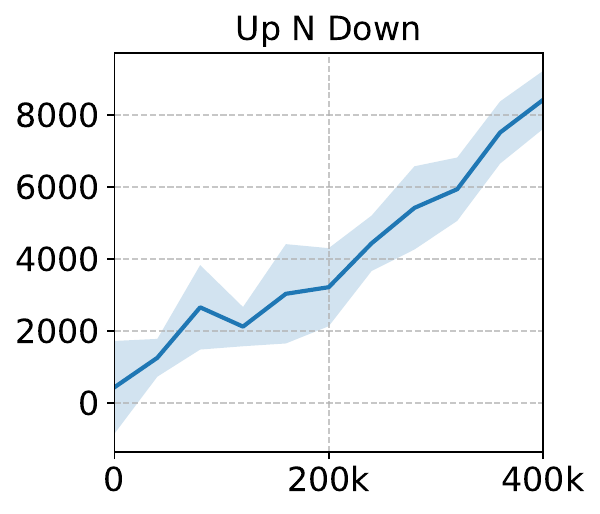}

    \captionof{figure}{
    Evaluation curves of TWISTER + AMODE on the Atari-100k benchmark across individual games (400K environment steps). Solid lines denote the mean performance over five seeds, while shaded regions indicate the corresponding standard deviation.
    }
    \label{fig:atari_curves_storm}
\end{minipage}\end{center}\par\medskip

\subsection{DeepMind Visual Control Suite}
The DeepMind Visual Control Suite is a standard benchmark for evaluating visual locomotion agents. We apply AMODE on STORM \cite{zhang2024storm} and TWISTER \cite{burchilearning}, on all 20 continuous-control tasks, where the agent observes only high-dimensional image inputs and is limited to 1M environment interaction steps. Performance is measured using the final checkpoint over 100 evaluation episodes, and we report the average score. We compare AMODE variant against their non-AMODE variant and recent model-based continuous-control methods, including DreamerPro \cite{deng2022dreamerpro}, DreamerV3 \cite{hafner2023mastering}, TD-MPC2 \cite{hansen2024tdmpc} . The resulting task scores are reported in Table \ref{table:results_dmc_1M}.

\par\medskip\begin{center}\begin{minipage}{\linewidth}
    \captionof{table}{Agent scores on the DeepMind Control Suite under visual inputs. We show average scores over 5 seeds (1M environment steps). Bold numbers indicate best performing method for each task.} 
    \setlength{\tabcolsep}{7pt}
    \scriptsize
    \centering
    \begin{tabular}{lcccc>{\columncolor{amodegray}}cc>{\columncolor{amodegray}}c}
        \toprule
        Task & DreamerPro & DreamerV3 & TD-MPC2 & STORM & \shortstack{STORM\\+AMODE} & TWISTER & \shortstack{TWISTER\\+AMODE} \\ 
        \midrule
        Acrobot Swingup & \textbf{438.3} & 210.0 & 216.0 & 80.9 & 192.3 & 239.4 & 436.9 \\
        Ball In Cup Catch & 962.2 & 957.1 & 717.2 & 963.4 & 960.8 & 966.8 & \textbf{967.5} \\
        Cartpole Balance & \textbf{998.5} & 996.4 & 931.1 & 998.1 & \textbf{998.5} & 997.9 & 998.2 \\
        Cartpole Balance Sparse & \textbf{1000.0} & \textbf{1000.0} & \textbf{1000.0} & \textbf{1000.0} & \textbf{1000.0} & \textbf{1000.0} & \textbf{1000.0} \\
        Cartpole Swingup & \textbf{871.0} & 819.1 & 808.1 & 761.4 & 793.3 & 819.2 & 852.7 \\
        Cartpole Swingup Sparse & \textbf{811.2} & 792.9 & 739.0 & 522.9 & 580.8 & 735.0 & 778.6 \\
        Cheetah Run & \textbf{898.3} & 728.7 & 550.3 & 696.1 & 720.4 & 694.0 & 732.6 \\
        Finger Spin & 600.6 & 818.5 & \textbf{986.0} & 843.1 & 882.4 & 976.3 & 985.4 \\
        Finger Turn Easy & 879.6 & 787.7 & 788.9 & 957.4 & \textbf{962.1} & 923.7 & 930.5 \\
        Finger Turn Hard & 719.6 & 810.8 & 871.8 & 960.3 & \textbf{962.8} & 910.3 & 902.1 \\
        Hopper Hop & 252.6 & \textbf{369.6} & 211.1 & 311.8 & 345.5 & 313.9 & 381.8 \\
        Hopper Stand & 927.5 & 900.6 & 803.0 & 936.5 & 936.7 & 932.0 & \textbf{949.8}\\
        Pendulum Swingup & 845.2 & 806.3 & 743.2 & 528.8 & 568.4 & 832.1 & \textbf{853.1} \\
        Quadruped Run & 616.2 & 352.3 & 361.9 & 504.3 & 564.3 & 652.1 & \textbf{712.6} \\
        Quadruped Walk & 676.9 & 352.6 & 252.6 & 742.6 & 756.8 & 904.9 & \textbf{929.6} \\
        Reacher Easy & 945.5 & 898.9 & \textbf{971.0} & 884.2 & 865.4 & 933.1 & 924.7 \\
        Reacher Hard & 294.0 & 499.2 & \textbf{876.9} & 378.4 & 391.9 & 565.8 & 601.8 \\
        Walker Run & 750.0 & 757.8 & 728.1 & 566.2 & 686.1 & 711.2 & \textbf{795.8} \\
        Walker Stand & 974.8 & 976.7 & 915.8 & 969.1 & 943.8 & \textbf{976.9} & 971.9 \\
        Walker Walk & 956.6 & 955.8 & 945.1 & 960.2 & \textbf{961.4} & 951.3 & 953.3 \\
        \midrule
        Mean & 770.9 & 739.6 & 720.9 & 728.7 & 753.7 & 801.8 & \textbf{832.9} \\
        Median & 858.1 & 808.5 & 795.9 & 802.4 & 829.4 & 907.6 & \textbf{913.4} \\
        \bottomrule
    \end{tabular}
    \label{table:results_dmc_1M}
\end{minipage}\end{center}\par\medskip

\subsection{Action-grounded Diversity Regularization.}
\label{app:action-diversity-loss}

To encourage action sensitivity in the motion space introduced above, we propose action-grounded diversity regularization. The diversity term is used as a weak anti-collapse regularizer with a small loss weight, which we set to $\beta_{\mathtt{div}}=0.05$. Action-independent dynamics remain primarily constrained by the dynamics, reconstruction, reward, continuation, and temporal adversarial objectives introduced below.

For each transition with ground-truth action $a_{t}$, we sample an alternative action $\tilde{a}_{t}\neq a_{t}$ from the action space. Then, from same motion history, we predict $\Delta z_{t+1}$ under $a_{t}$ and alternative prediction $\Delta \tilde{z}_{t+1}$ using $\tilde{a}_{t}$.
This isolates the effect of the action on the predicted next-step motion.

\paragraph{Discrete action spaces.}
For discrete-control tasks, such as Atari, actions are categorical and distinct actions often correspond to qualitatively different control commands. We discourage the two action-conditioned motion predictions from pointing in the same direction. The discrete-action diversity loss is
\begin{equation}
\mathcal{L}^{\mathtt{disc}}_{\mathtt{div}}(\phi)
=
\mathbb{E}
\left[
\max
\left(
0,\;
\mathtt{sim}
\left(
\Delta z_{t+1},
\Delta \tilde z_{t+1}
\right)
\right)
\right],
\qquad
\mathtt{sim}(u,v)
=
\frac{\langle u,v\rangle}
{(\lVert u\rVert_2+\epsilon)(\lVert v\rVert_2+\epsilon)}.
\end{equation}
Here, $\epsilon$ is a small constant for numerical stability. This objective penalizes positive cosine similarity between motion residuals induced by different discrete actions. Hence, it directly discourages action-insensitive dynamics while leaving static content anchored by $z_t$ unaffected.

\paragraph{Continuous action spaces.}
For continuous-control tasks, treating all distinct actions as equally different is inappropriate. For example, in robotic tasks, nearby torques should usually induce nearby latent transitions, while substantially different torques should induce more distinguishable motion. We therefore replace the categorical cosine objective with an action-distance-aware margin loss. We first compute a normalized action distance
\begin{equation}
d_a(a_t,\tilde a_t)
=
\frac{1}{\sqrt{D_a}}
\left\|
\frac{a_t-\tilde a_t}{\sigma_a+\epsilon}
\right\|_2
\qquad
\sigma_{a,j}=a^{\max}_{j}-a^{\min}_{j}.
\end{equation}

Here, $D_a$ is the action dimensionality, and $\sigma_{a,j}$ normalizes each action dimension by its valid range. This prevents high-range action dimensions from dominating the distance.
We then map the action distance to an action-dependent margin in latent-motion space:
\begin{equation}
m(d_a)
=
m_{\max}
\tanh
\left(
\frac{d_a}{\tau}
\right).
\end{equation}
Here, $m_{\max}$ controls the largest margin imposed between motion predictions, $\tau$ controls how quickly the margin saturates as action distance increases. This bounded margin preserves local smoothness for small action perturbations and prevents the regularizer from forcing arbitrarily large latent differences for far-apart actions.
The distance between the two predicted latent motions is measured as
\begin{equation}
d_z
\left(
\Delta z_{t+1},
\Delta \tilde z_{t+1}
\right)
=
\frac{1}{\sqrt{D_z}}
\left\|
\Delta z_{t+1}
-
\Delta \tilde z_{t+1}
\right\|_2,
\end{equation}
where $D_z$ is the latent dimensionality. The continuous-action diversity loss is then
\begin{equation}
\mathcal{L}^{\mathtt{cont}}_{\mathtt{div}}(\phi)
=
\mathbb{E}
\left[
\max
\left(
0,\;
m(d_a(a_t,\tilde a_t))
-
d_z
\left(
\Delta z_{t+1},
\Delta \tilde z_{t+1}
\right)
\right)
\right].
\end{equation}
This objective requires the predicted motion residuals to be separated by an amount proportional to the normalized action difference, up to a bounded maximum. As a result, small action changes are allowed to produce similar motion predictions, while substantially different controls are discouraged from collapsing to the same latent transition.

Overall, the discrete and continuous variants enforce the same principle: action changes should be reflected in the predicted motion. The discrete objective treats different categorical actions as qualitatively distinct, whereas the continuous objective respects the geometry of the action space by scaling the required motion diversity according to action distance.

\subsection{Stabilization via gradient penalty.}
\label{app:gp_stabilization}
Adversarial training can be unstable when the discriminator becomes overly sharp, leading to exploding gradients or rapid overfitting to short windows. To improve stability across temporal scales, we regularize each temporal discriminator with a gradient penalty that constrains the discriminator to be locally smooth in its input space.

For each scale $k_i$, recall the real and imagined latent-action windows
\(
x_{t:t+k_i}=(z_{t:t+k_i}, a_{t:t+k_i-1})
\)
and
\(
\hat{x}_{t:t+k_i}=(\hat{z}_{t:t+k_i}, a_{t:t+k_i-1})
\).
We compute discriminator inputs by embedding and concatenating the latent and action sequences into a token sequence, and denote the resulting embedded representation again by $x$ (and $\hat{x}$) for brevity. We then form an interpolated sample
\begin{equation}
\tilde{x}_{t:t+k_i}
=
\epsilon\, x_{t:t+k_i} + (1-\epsilon)\, \hat{x}_{t:t+k_i},
\qquad
\epsilon \sim \mathrm{Unif}[0,1],
\end{equation}
and apply the interpolation-based gradient penalty~\cite{gulrajani2017improved,sauer2024adversarial}:
\begin{equation}
\mathcal{R}_{\mathrm{gp}}(\omega_i)
=
\mathbb{E}_{t \sim \mathcal{T}_{k_i}^{(m_i)}}
\mathbb{E}_{\epsilon \sim \mathrm{Unif}[0,1]}
\left[
\left(\left\lVert\nabla_{\tilde{x}} D_{\omega_i}(\tilde{x}_{t:t+k_i})\right\rVert_2 - 1\right)^2
\right].
\label{eq:gp_app}
\end{equation}
Intuitively, this term penalizes deviations of the discriminator gradient norm from $1$ on samples interpolated between real and imagined subsequences, encouraging a smoother critic and reducing training pathologies.

With this regularizer, the discriminator objective at scale $k_i$ becomes
\begin{align}
\mathcal{L}_{D}(\omega_i)
=
\mathbb{E}_{t \sim \mathcal{T}_{k_i}^{(m_i)}}
\Big[
&\max(0, 1 + D_{\omega_i}(\hat{x}_{t:t+k_i}))
+
\max(0, 1 - D_{\omega_i}(x_{t:t+k_i}))
\Big]
+
\lambda_{\mathrm{gp}}\,\mathcal{R}_{\mathrm{gp}}(\omega_i),
\label{eq:disc_with_gp}
\end{align}
where $\lambda_{\mathrm{gp}}$ controls the strength of the gradient penalty.

\paragraph{Implementation details.}
We compute $\nabla_{\tilde{x}} D_{\omega_i}(\tilde{x})$ with respect to the embedded discriminator input tokens (after latent/action embedding and concatenation). This avoids mixing discrete action indices with continuous interpolation; for discrete actions, we interpolate their continuous embeddings. Unless otherwise stated, we apply the same $\lambda_{\mathrm{gp}}=10$ across all temporal scales.

\subsection{Efficiency Measurement Details}
\label{app:efficiency_details}

We report the training efficiency of all methods in terms of floating point operations
(FLOPs), parameter numbers, and peak GPU memory usage. To ensure a fair comparison,
all measurements are conducted on Atari100K image observations with resolution
$64 \times 64$, mixed precision training, and a single NVIDIA H100 80GB GPU.
FLOPs are measured with batch size $1$, while peak GPU memory usage is measured
under the default batch size reported in the corresponding official paper for each
method. Gradient checkpointing is disabled for all models when measuring training
efficiency, since it substantially changes the memory-computation trade-off.

For each baseline, we use the official implementation released by the authors whenever
available: $\Delta$-IRIS\footnote{\url{https://github.com/vmicheli/delta-iris}},
STORM\footnote{\url{https://github.com/weipu-zhang/STORM}}, and
TWISTER\footnote{\url{https://github.com/burchim/TWISTER}}. For $\Delta$-IRIS,
we find that the default Atari100K configuration file in the released codebase does
not exactly match the hyperparameters reported in the paper; therefore, we tune the
configuration to match the paper-reported setting. For variants with AMODE, we modify
only the corresponding world-model component while keeping the remaining training and
evaluation pipeline unchanged.

FLOPs are measured using the \texttt{fvcore} library\footnote{\url{https://github.com/facebookresearch/fvcore}}.
Specifically, we measure the computational cost of the major training components:
the autoencoder/tokenizer, the world model excluding the autoencoder, and the agent
behavior learning stage based on imagination. Parameter counts are computed for the
same components. Peak memory is measured as the maximum GPU memory allocated during
training under mixed precision and the default batch size reported in the official
paper for each method.

\subsection{Model Architecture}

AMODE extends a standard TSSM-based world model with an explicit motion pathway that factorizes dynamics from static scene content. The architecture consists of five main components: (i) a convolutional encoder that maps observations to stochastic latent states, (ii) a motion-content decomposition module in latent space, (iii) a lightweight motion Transformer for dynamics prediction, (iv) a convolutional decoder for observation reconstruction, and (v) auxiliary prediction heads and temporal discriminators used during training.

\paragraph{Encoder network.}
The exact sizes of individual submodules are omitted, as they can be inferred from the reported output dimensions. Each convolutional layer (Conv) is followed by layer normalization (LN) and a SiLU nonlinearity. The encoder progressively downsamples the input images using strided convolutions with a kernel size of 4, stride 2, and padding 1. The resulting feature maps are flattened and passed through a linear projection to produce logits of a categorical distribution. Stochastic latent states \(z_t\) are then obtained by sampling from the Softmax-normalized logits and represented as one-hot vectors.

\par\medskip\begin{center}\begin{minipage}{\linewidth}
\captionof{table}{Architecture of the encoder network.}
% \scriptsize
\centering
\hfill \break
\begin{tabular}{cc}
\toprule
Submodule & Output shape \\
\midrule
Input image ($o_{t}$) & $3 \times 64 \times 64$ \\
Conv + LN + SiLU & $32 \times 32 \times 32$ \\
Conv + LN + SiLU & $64 \times 16 \times 16$ \\
Conv + LN + SiLU & $128 \times 8 \times 8$ \\
Conv + LN + SiLU & $256 \times 4 \times 4$ \\
Flatten & $4096$ \\
Linear & $1024$ \\
Reshape + Softmax & $32 \times 32$ \\
Sample + One Hot (outputs $z_{t}$) & $32 \times 32$ \\
\bottomrule
\end{tabular}
\label{table:arch_encoder}
\end{minipage}\end{center}\par\medskip

\paragraph{Decoder network.}
The decoder reconstructs observations from stochastic latent states by first projecting the flattened latent representation into a low-resolution feature map, followed by a sequence of transposed convolutional layers that progressively upsample the features to the original image resolution. Each intermediate transposed convolution is followed by layer normalization and a SiLU activation, while the final layer outputs the reconstructed image \(\hat{o}_t\).

\par\medskip\begin{center}\begin{minipage}{\linewidth}
\captionof{table}{Architecture of the decoder network.}
% \scriptsize
\centering
\hfill \break
\begin{tabular}{cc}
\toprule
Submodule & Output shape \\
\midrule
Input stochastic state ($z_{t}$) & $32 \times 32$ \\
Flatten & $1024$ \\
Linear & $4096$ \\
Reshape & $256 \times 4 \times 4$ \\
ConvTrans + LN + SiLU & $128 \times 8 \times 8$ \\
ConvTrans + LN + SiLU & $64 \times 16 \times 16$ \\
ConvTrans + LN + SiLU & $32 \times 32 \times 32$ \\
ConvTrans (outputs $\hat{o}_{t}$) & $3 \times 64 \times 64$ \\
\bottomrule
\end{tabular}
\label{table:arch_decoder}
\end{minipage}\end{center}\par\medskip

\paragraph{Transformer Network}
The Transformer block follows a standard pre-normalized architecture with a hidden dimension of 384 throughout. Each block consists of a multi-head self-attention (MHSA) submodule followed by a position-wise feed-forward network. Residual connections and layer normalization are applied after both the attention and feed-forward submodules. Dropout is used within linear projections as well as on attention weights to mitigate overfitting. The feed-forward network expands the hidden representation to an intermediate dimension before projecting it back to 384, preserving the model width across all Transformer layers.

\par\medskip\begin{center}\begin{minipage}{\linewidth}
\captionof{table}{Transformer block.}
% \scriptsize
\centering
\hfill \break
\begin{tabular}{ccc}
\toprule
Submodule & Module alias & Output shape \\
\midrule
Input features (label as $x_{1}$) &  \multirow{5}{*}{MHSA} & \multirow{5}{*}{$T \times 384$} \\
Multi-head self-attention & & \\
Linear + Dropout & & \\
Residual (add $x_{1}$) & & \\
LN (label as $x_{2}$) & & \\
\midrule
Linear + ReLU & \multicolumn{1}{c}{\multirow{4}{*}{\begin{tabular}[c]{@{}c@{}}Feed \\ Forward\end{tabular}}} & $T \times 1024$ \\
Linear + Dropout & & $T \times 384$ \\
Residual (add $x_{2}$) & & $T \times 384$ \\
LN & & $T \times 384$ \\
\bottomrule
\end{tabular}
\label{table:arch_trans_block}
\end{minipage}\end{center}\par\medskip

The Transformer network models temporal dependencies over latent states conditioned on actions. Stochastic latent states are first flattened and concatenated with one-hot encoded actions using an action mixer network, which projects the combined features into a 384-dimensional embedding space. These embeddings are then processed by a stack of $K$ Transformer blocks to produce hidden states $h_{1:T}$, which are used for downstream prediction and control.

\par\medskip\begin{center}\begin{minipage}{\linewidth}
\captionof{table}{Transformer network.}
% \scriptsize
\centering
\hfill \break
\begin{tabular}{ccc}
\toprule
Submodule & Module alias & Output shape \\
\midrule
Inputs stochastic states ($z_{0:T-1}$) & \multirow{5}{*}{Action Mixer} & $T \times 32 \times 32$\\
Flatten & & $T \times 1024$\\
Concat actions $a_{0:T-1}$ & & $T \times (1024 + A)$\\
Linear + LN + SiLU & & $T \times 384$\\
Linear + LN  & & $T \times 384$\\
\midrule
Transformer block $\times$ K & \multicolumn{1}{c}{\multirow{2}{*}{\begin{tabular}[c]{@{}c@{}}Transformer \\ Network\end{tabular}}} & \multirow{2}{*}{$T \times 384$} \\
Outputs hidden states ($h_{1:T}$) \\
\bottomrule
\end{tabular}
\label{table:arch_trans_network}
\end{minipage}\end{center}\par\medskip

\paragraph{Multi Layer Perceptrons}
Table~\ref{table:mlps} summarizes all MLP-based components used in AMODE. In addition to standard reward, continuation, actor, and critic networks operating on the latent state \(s_t\), the world model includes a dynamics predictor that maps deterministic features \(h_t\) to categorical logits for the next stochastic state. The motion pathway is implemented via a motion compressor that projects latent differences into a compact motion space and a motion lifter that maps predicted motion back to the full latent dimensionality. Finally, multi-scale temporal discriminators take latent-action subsequences as input and output scalar scores for adversarial training. All MLPs share a common hidden dimension of 384 to maintain architectural consistency.
\par\medskip\begin{center}\begin{minipage}{\linewidth}
\captionof{table}{Networks with Multi Layer Perceptron (MLP) structure.}
\scriptsize
\setlength{\tabcolsep}{6pt}
\centering
\hfill \break
\begin{tabular}{lccccc}
\toprule
Network & MLP layers & Inputs & Hidden dimension & Output dimension & Output Distribution \\
\midrule
Reward predictor & 3 & $s_{t}$ & 384 & 255 & Symlog Discrete \\
Continue predictor & 3 & $s_{t}$ & 384 & 1 & Bernoulli \\
Dynamics predictor $g^{D}_{\phi}$ & 2 & $h_{t}$ & 384 & $32 \times 32$ & Categorical \\
Motion compressor $g^{\mathtt{MoC}}_{\phi}$ & 2 & $z_t - z_{t-1}$ & 384 & $d_m$ & N/A \\
Motion lifter $g^{\mathtt{MoL}}_{\phi}$ & 2 & $\Delta m_{t+1}$ & 384 & $32 \times 32$ & N/A \\
Critic network & 3 & $s_{t}$ & 384 & 255 & Symlog Discrete \\
Actor network & 3 & $s_{t}$ & 384 & $A$ & One-hot Categorical \\
Temporal discriminator $D_{\omega_i}$ & 3 & $(z_{t:t+k_i}, a_{t:t+k_i-1})$ & 384 & 1 & N/A \\
\bottomrule
\end{tabular}
\label{table:mlps}
\end{minipage}\end{center}\par\medskip

\paragraph{Temporal Discriminators}
Each temporal discriminator is action-conditioned and operates on a latent subsequence together with the corresponding action sequence. At each time step, latent features are concatenated with a per-step action embedding, forming action-aware tokens that are projected independently across time. Temporal consistency is then evaluated using a stack of local 1D convolutions with a limited receptive field, preserving fine-grained temporal structure without global pooling. A patch-level classifier produces per-step realism scores, which are weakly aggregated by averaging over time to yield a single scalar output. This design enforces action-trajectory consistency while remaining computationally efficient and stable during adversarial training.

\par\medskip\begin{center}\begin{minipage}{\linewidth}
\captionof{table}{Architecture of the multi-scale, action-conditioned temporal discriminators. Each discriminator operates on a latent subsequence \(z_{t:t+k}\) together with the corresponding action subsequence \(a_{t:t+k-1}\) for \(k \in \{16, 32\}\), and outputs a scalar realism score. Action-conditioning is implemented by concatenating a per-step action embedding to the latent features before temporal convolution.}
\scriptsize
\setlength{\tabcolsep}{4pt}
\centering
\resizebox{\textwidth}{!}{%
\begin{tabular}{lcccc}
\toprule
Submodule & Operation & Output shape (\(k=16\)) & Output shape (\(k=32\)) & Notes \\
\midrule
Latent input & -- & $B \times 16 \times 1024$ & $B \times 32 \times 1024$ & $z_{t:t+k}$ \\
Action input & -- & $B \times 16 \times A$ & $B \times 32 \times A$ & $a_{t:t+k-1}$ \\
\midrule
Action embedding & Linear + LeakyReLU & $B \times 16 \times d_a$ & $B \times 32 \times d_a$ & Per-step action features \\
Concat & Feature concat & $B \times 16 \times (1024+d_a)$ & $B \times 32 \times (1024+d_a)$ & Action-conditioned tokens \\
\midrule
Frame-wise projection & Linear + LeakyReLU & $B \times 16 \times 128$ & $B \times 32 \times 128$ & No temporal mixing \\
Transpose & -- & $B \times 128 \times 16$ & $B \times 128 \times 32$ & Prepare for Conv1D \\
\midrule
Temporal Conv1D $\times 1$ & Conv1D + LeakyReLU + Dropout & $B \times 128 \times 16$ & $B \times 128 \times 32$ & Kernel 3, padding 1 \\
Patch-level classifier & Conv1D ($1 \times 1$) & $B \times 1 \times 16$ & $B \times 1 \times 32$ & Patch-wise logits \\
Weak aggregation & Mean over time & $B$ & $B$ & Average over patches \\
\bottomrule
\end{tabular}%
}
\label{table:temporal_discriminator_action_cond}
\end{minipage}\end{center}\par\medskip

\subsection{Hyper-parameters}

\par\medskip\begin{center}\begin{minipage}{\linewidth}
\captionof{table}{TWISTER hyper-parameters. We apply the same hyper-parameters to all Atari games.}
\scriptsize
\setlength{\tabcolsep}{20pt}
\renewcommand{\arraystretch}{1.25}
\centering
\hfill \break
\begin{tabular}{lcc}
\toprule
Parameter & Symbol & Setting\\ 
\midrule
General & &\\
Batch Size & B & 16 \\
Sequence Length & T & 64 \\
Optimizer & --- & Adam~\citep{kingma2014adam} \\
Image Resolution & --- & $64 \times 64$ (RGB) \\
Training Step per Policy Step  & --- & 1 \\
Environment Instances & --- & 1 \\
\midrule
Transformer Network & & \\
Transformer Blocks & N & 4 \\
Number of Attention Heads & --- & 8 \\
Dropout Probability & --- & 0.1 \\
Attention Context Length & --- & 8 \\
\midrule
World Model & & \\
Stochastic State Features & --- & 32 \\
Classes per Feature & --- & 32 \\
Dynamics Loss Scale & $\beta_{dyn}$ & 0.5 \\
Regression Loss Scale & $\beta_{reg}$ & 0.1 \\
Diversity Loss Scale & $\beta_{div}$ & 0.05 \\
Adversarial Loss Scale & $\beta_{adv}$ & 0.3 \\
Learning Rate & $\alpha$ & $10^{-4}$ \\
Adam Betas & $\beta_{1}$, $\beta_{2}$ & 0.9, 0.999 \\
Adam Epsilon & $\epsilon$ & $10^{-8}$ \\
Gradient Clipping & --- & 1000 \\
\midrule
Temporal Discriminators & & \\
Discriminator Window Sizes & $\mathcal{K}$ & \{16, 32\} \\
Subsequences per Scale & $m_i$ & {32, 32} \\
Learning Rate & --- & $10^{-4}$ \\
Projection Dimension & --- & 128 \\
Hidden Dimension & --- & 128 \\
Temporal Conv Layers & --- & 1 \\
Temporal Conv Kernel Size & --- & 3 \\
Dropout Probability & --- & 0.1 \\
Gradient penalty Weight & $\lambda_{\mathrm{gp}}$ & 10 \\
\midrule
Actor Critic & & \\
Imagination Horizon & H & 15 \\
Return Discount & $\gamma$ & 0.997 \\
Return Lambda & $\lambda$ & 0.95 \\
Critic EMA Decay & --- & 0.98 \\
Return Normalization Momentum & --- & 0.99 \\
Actor Entropy Scale & $\eta$ & $3 \cdot 10^{-4}$ \\
Learning Rate & $\alpha$ & $3 \cdot 10^{-5}$ \\
Adam Betas & $\beta_{1}$, $\beta_{2}$ & 0.9, 0.999 \\
Adam Epsilon & $\epsilon$ & $10^{-5}$ \\
Gradient Clipping & --- & 100 \\
\bottomrule
\end{tabular}
\label{table:hyperparams}
\end{minipage}\end{center}\par\medskip

\section{Additional Experimental Evaluations}
\label{sec:Add-exp}

\subsection{Visualization of rolls out from TWISTER+AMODE}

\par\medskip\begin{center}\begin{minipage}{\linewidth}
\centering
\includegraphics[width=0.8\textwidth]{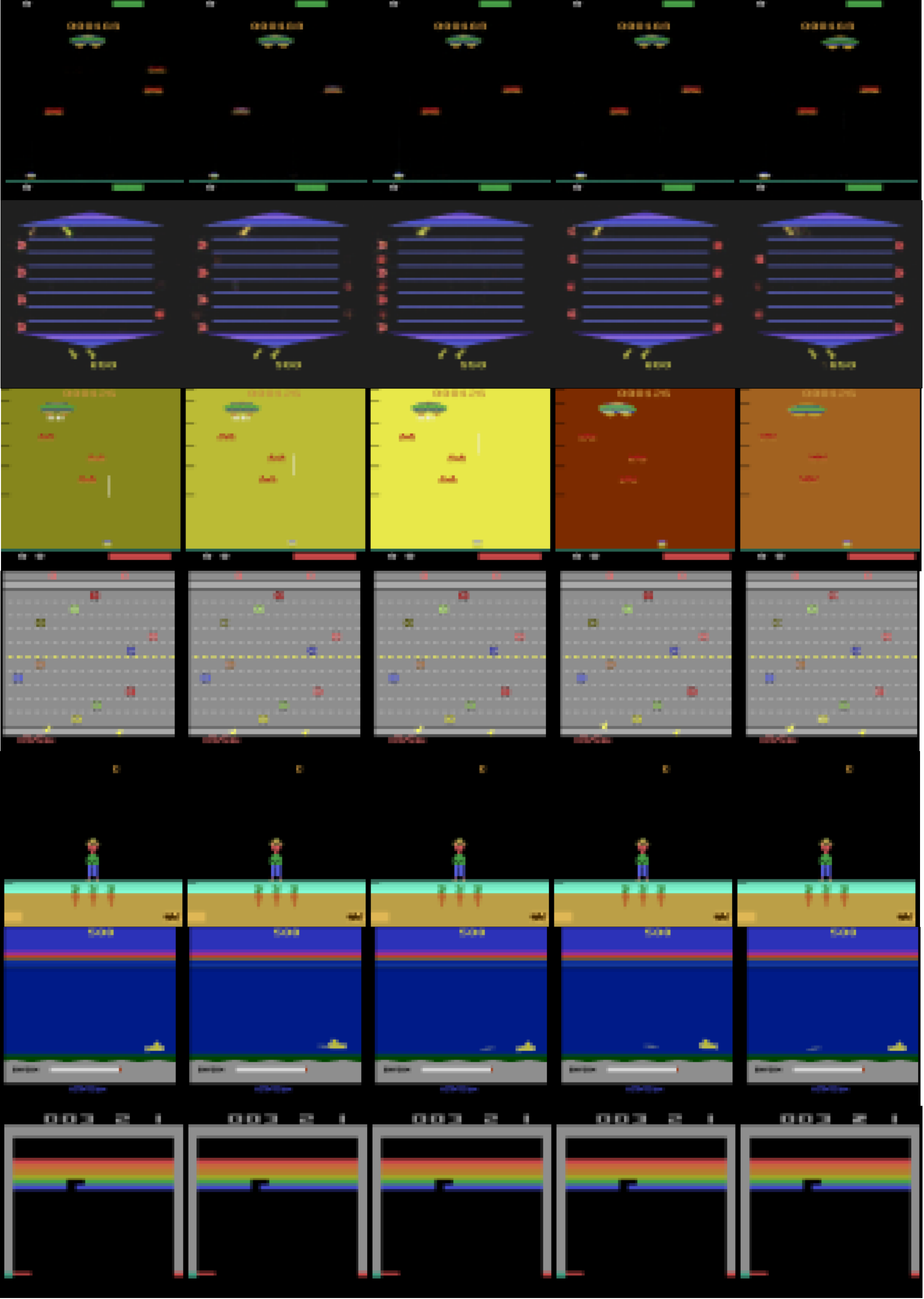}
\captionof{figure}{Visualization of rolls out from TWISTER+AMODE at 5 last time frame in Atari100K.}

\end{minipage}\end{center}\par\medskip

\par\medskip\begin{center}\begin{minipage}{\linewidth}
\centering
\includegraphics[width=0.8\textwidth]{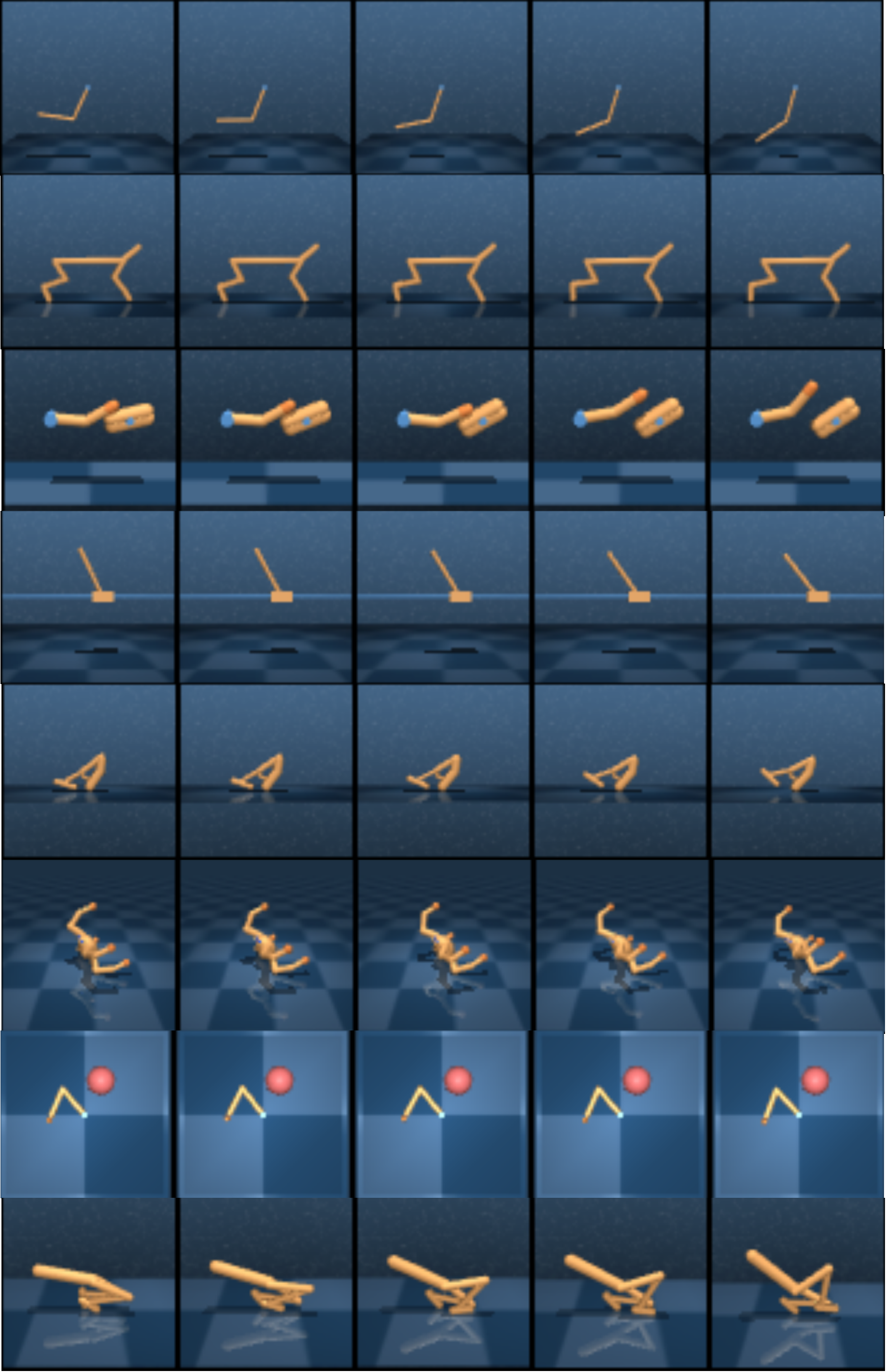}
\captionof{figure}{Visualization of rolls out from TWISTER+AMODE at 5 last time frame in DeepMind Visual Control Suite.}

\end{minipage}\end{center}\par\medskip

% \subsection{Visualization of the effect of accumulate errors}
% \label{app:acc-erorr}

% \par\medskip\begin{center}\begin{minipage}{\linewidth}
% \centering
% \includegraphics[width=\textwidth]{images/acc_error.pdf}
% \captionof{figure}{Visualization of accumulated error over sequential predictions.
% Qualitative comparison between Ground Truth, STORM+AMODE, and STORM across multiple consecutive UP actions starting from the same initial frame. STORM+AMODE maintains stable backgrounds and preserves small static objects over time, while STORM exhibits error accumulation, leading to object drift, disappearance of stationary elements, and visible visual artifacts (highlighted in yellow). This illustrates the effectiveness of motion-content decomposition in mitigating long-term prediction degradation.}

% \label{app:error}
% \end{minipage}\end{center}\par\medskip

\subsection{More evidence on motion-content decomposition}

\par\medskip\begin{center}\begin{minipage}{\linewidth}
\centering
\includegraphics[width=\textwidth]{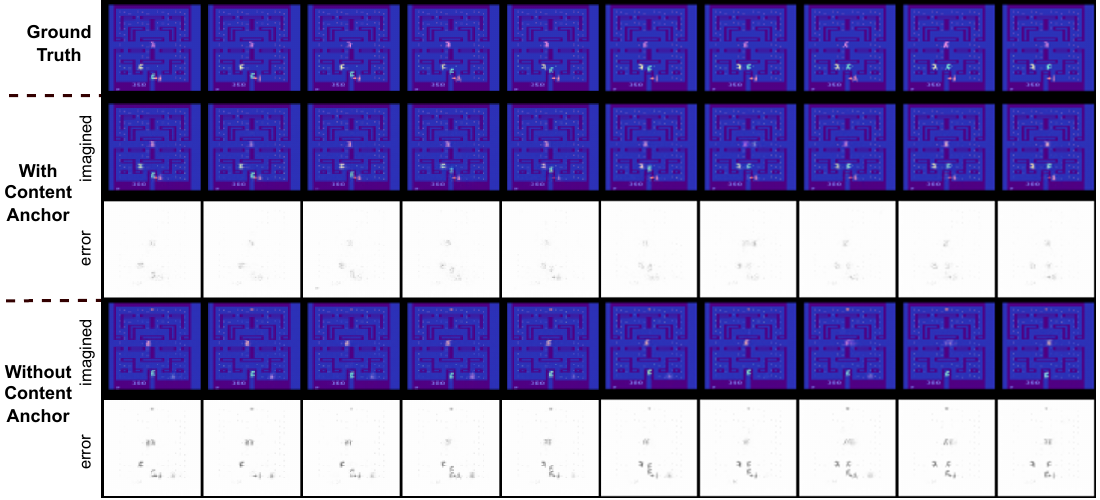}
\captionof{figure}{Evidence of motion-content decomposition. 
We further show qualitative results on Alien. 
With the content anchor, backgrounds remain stable, all small monsters are remained. 
Without the content anchor, predictions degrade rapidly, the unmoving monsters are removed and existing visual artifacts.}

\label{app:content-motion}
\end{minipage}\end{center}\par\medskip

\subsection{Alternative Differencing Strategies}
\label{sec:alternative_differencing}

The motion-centric operator in the World Model Learning section of the main paper extracts dynamics by thresholding latent residuals and compressing the resulting sparse motion signal. Beyond adjacent latent differencing, the same principle can be instantiated with alternative temporal reference operators. These variants are motivated by classical computer vision approaches to motion detection and foreground extraction, where temporally maintained background estimates and multi-frame motion cues are used to separate moving regions from static scene content.

\paragraph{Moving Average Difference.}
Instead of comparing the current latent state only with a single past latent state, we can compare it with a short-term temporal average. This is related to classical background modeling and real-time tracking methods, such as Pfinder \cite{wren1997pfinder} and adaptive mixture-based background models \cite{stauffer1999adaptive}, which maintain and update temporally grounded appearance estimates for foreground extraction.

Let $z_t \in \mathbb{R}^{H_z \times W_z \times C_z}$ denote the latent feature map, and let $u=(h,w)$ index a latent spatial location. For a moving-average window of length $l$, we define the temporal latent reference as
\begin{equation}
    \bar{z}_{t,u}^{(l)}
    =
    \begin{cases}
    \frac{1}{l}\sum_{j=1}^{l} \mathtt{sg}(z_{t-j,u}),
    & t \geq l, \\[6pt]
    \frac{1}{t}\sum_{j=0}^{t-1} \mathtt{sg}(z_{j,u}),
    & 0 < t < l .
    \end{cases}
\end{equation}
The corresponding moving-average latent motion mask is
\begin{equation}
    b_{t,u}^{\mathtt{avg}}
    =
    \mathbbm{1}
    \left(
    \left\|
    \mathtt{sg}(z_{t,u}) - \bar{z}_{t,u}^{(l)}
    \right\|_2
    >
    \epsilon
    \right),
\end{equation}
and the compressed moving-average motion representation is
\begin{equation}
    \mathcal{M}^{\mathtt{avg}}_{l}(z_t)
    =
    g^{\mathtt{MoC}}_{\phi}
    \left(
    b_{t}^{\mathtt{avg}}
    \odot
    \left(
    \mathtt{sg}(z_t) - \bar{z}_{t}^{(l)}
    \right)
    \right).
\end{equation}
Here, $b_{t}^{\mathtt{avg}}$ is broadcast along the latent channel dimension, $\epsilon$ filters out weak encoder fluctuations, and $g^{\mathtt{MoC}}_{\phi}$ projects the sparse latent residual into a compact motion representation. Compared with adjacent latent differencing, this variant uses a temporally smoothed latent reference and is therefore less sensitive to one-step noise, flicker, or small encoder instabilities.

\paragraph{Multi-frame Logical Differencing.}
A second variant stabilizes the latent motion signal by retaining only locations that are consistently marked as dynamic across a short temporal window. This is related to frame-difference motion cues and temporal mask aggregation used in tracking and small-object detection, including motion-cue fusion for tracking through clutter and WAMI detection pipelines based on two-frame and three-frame differencing~\citep{yin2006spatial,lalonde2018clusternet}.

For a differencing interval $k$, we first define a binary latent motion mask at each latent location:
\begin{equation}
    b_{\tau,u}^{(k)}
    =
    \mathbbm{1}
    \left(
    \left\|
    \mathtt{sg}(z_{\tau,u})
    -
    \mathtt{sg}(z_{\tau-k,u})
    \right\|_2
    >
    \epsilon
    \right).
\end{equation}
Given a temporal aggregation window
\begin{equation}
    \Omega_t = \{t-\Delta,\ldots,t\},
\end{equation}
we define the logical latent motion mask as
\begin{equation}
    b_{t,u}^{\mathtt{log}}
    =
    \bigwedge_{\tau \in \Omega_t}
    b_{\tau,u}^{(k)} ,
\end{equation}
where $\Delta$ controls the temporal support of the logical aggregation. The resulting compressed logical motion representation is
\begin{equation}
    \mathcal{M}^{\mathtt{log}}_{k,\Delta}(z_t)
    =
    g^{\mathtt{MoC}}_{\phi}
    \left(
    b_{t}^{\mathtt{log}}
    \odot
    \left(
    \mathtt{sg}(z_t)
    -
    \mathtt{sg}(z_{t-k})
    \right)
    \right).
\end{equation}
The logical AND operation makes the extracted motion representation conservative: a latent location contributes to the compressed motion only if it is repeatedly identified as dynamic over the selected temporal window. This reduces spurious activations from isolated noise or momentary visual artifacts, and is particularly useful in domains where meaningful motion persists over several frames.

Both alternatives can replace the default adjacent-latent differencing operator inside the motion-prediction model:
\begin{equation}
    \Delta m_{t+1}
    =
    f_{\phi}
    \left(
    \left\{
    \mathcal{M}^{\star}(z_{\tau})
    \right\}_{\tau=1}^{t},
    \; a_{1:t}
    \right),
    \qquad
    \mathcal{M}^{\star}
    \in
    \left\{
    \mathcal{M}^{\mathtt{avg}}_{l},
    \mathcal{M}^{\mathtt{log}}_{k,\Delta}
    \right\}.
\end{equation}
The predicted compact motion is then lifted back to the latent space and applied through the same additive transition:
\begin{equation}
    \Delta z_{t+1}
    =
    g^{\mathtt{MoL}}_{\phi}(\Delta m_{t+1}),
    \qquad
    \hat{z}_{t+1}
    =
    g^{D}_{\phi}
    \left(
    z_t + \Delta z_{t+1}
    \right).
\end{equation}

To examine whether these alternative differencing operators provide practical benefits, we evaluate them on two representative Atari environments. Battle Zone benefits from moving-average differencing, where comparing the current latent state against a short-term temporal reference helps suppress background flicker and extract more stable motion residuals. Road Runner benefits from multi-frame logical differencing, where temporally persistent motion cues are more reliable than isolated one-step differences. As shown in Table~\ref{tab:alternative_differencing}, both alternatives improve over their corresponding vanilla baselines under STORM and TWISTER+AMODE.

\par\medskip\begin{center}\begin{minipage}{\linewidth}
\centering
\captionof{table}{Comparison of alternative differencing strategies.}
\label{tab:alternative_differencing}
\setlength{\tabcolsep}{10pt}
\renewcommand{\arraystretch}{1.15}
\begin{tabular}{l|c|c|c}
\hline\hline
\multicolumn{4}{c}{\textbf{STORM+AMODE}} \\
\hline
&
Moving Average Differencing
&
Multi-frame Logical Differencing
&
Vanilla
\\
\hline
Battle Zone & \textbf{16047} & -- & 14780 \\
Road Runner & -- & \textbf{18331} & 18110 \\
\hline\hline
\multicolumn{4}{c}{\textbf{TWISTER+AMODE}} \\
\hline
&
Moving Average Differencing
&
Multi-frame Logical Differencing
&
Vanilla
\\
\hline
Battle Zone & \textbf{15876} & -- & 14400 \\
Road Runner & -- & \textbf{18241} & 17757 \\
\hline\hline
\end{tabular}
\end{minipage}\end{center}\par\medskip

The consistent improvements indicate that the motion-centric formulation is not tied to a single differencing rule. Instead, the latent motion extractor can incorporate task-dependent temporal operators: moving-average differencing is effective when the main challenge is suppressing unstable background variation, while multi-frame logical differencing is effective when reliable motion cues persist across consecutive frames. These results suggest that AMODE can flexibly adapt its motion extraction strategy to the temporal structure of the environment while preserving the same compact motion-prediction architecture.

\subsection{How strict resource constrains AMODE can survive? }
\par\medskip\begin{center}\begin{minipage}{\linewidth}
    \centering
    \begin{minipage}[t]{0.48\linewidth}
        \centering
        \includegraphics[width=\linewidth]{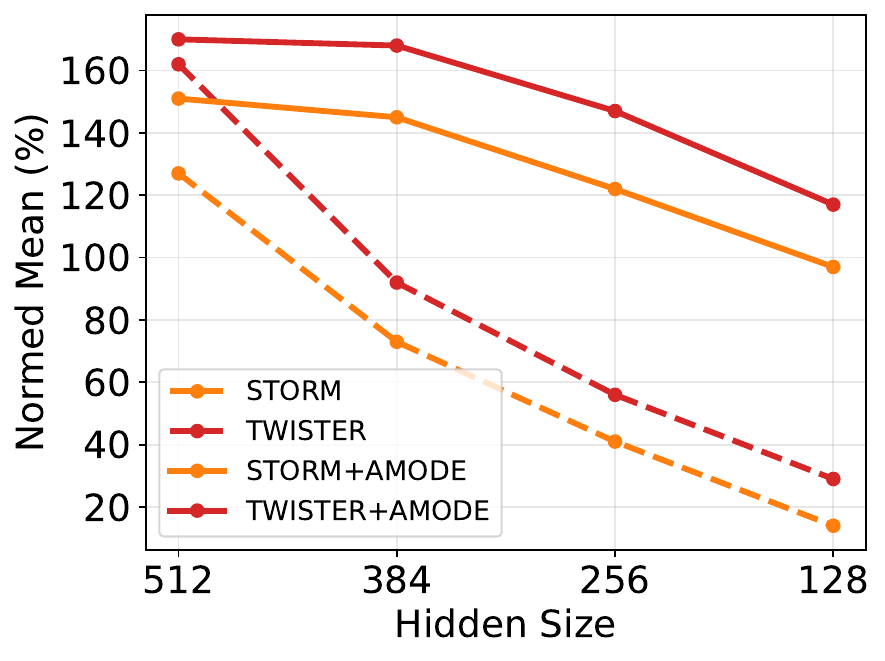}
        \label{fig:hidden_mean}
    \end{minipage}\hfill
    \begin{minipage}[t]{0.48\linewidth}
        \centering
        \includegraphics[width=\linewidth]{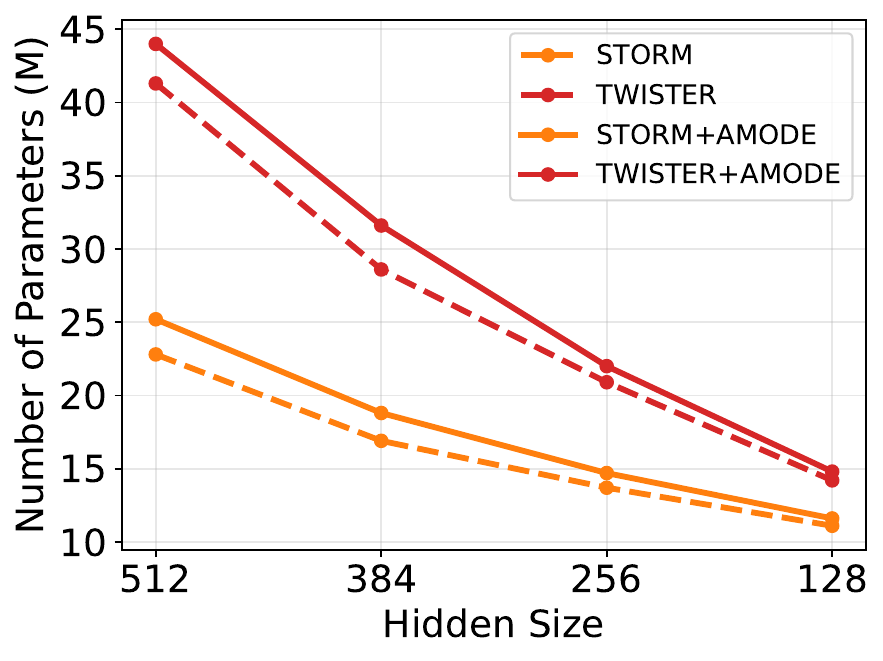}
        \label{fig:hidden:params}
    \end{minipage}
    \captionof{figure}{
    Effect of hidden size on representation entropy and model size. Reported over all 26 games of the Atari100k.
    }
    \label{fig:hidden_size}
\end{minipage}\end{center}\par\medskip

Figure \ref{fig:hidden_size} shows that reducing hidden size affects methods differently, depending on how much representational burden they place on the Transformer backbone. STORM degrades most rapidly as capacity shrinks, reflecting its strong reliance on autoencoder latents to preserve fine-grained visual detail. TWISTER also exhibits a sharp drop despite strong performance at larger scales, as its action-conditioned CPC objective depends on capacity-intensive, multi-step predictive features that become increasingly bottlenecked at smaller hidden sizes.
Notably, AMODE consistently flattens the scaling curves across methods, with negligible performance differences observed between hidden sizes 384 and 512. Given this near-equivalent performance, \textbf{all AMODE results are reported in main text using a hidden size of 384 unless otherwise specified}, demonstrating the high accuracy AMODE can achieve under limited computational resources.
This efficiency substantially broadens access to model-based reinforcement learning, particularly for researchers and practitioners working with limited computational budgets or deploying agents on resource-constrained platforms such as mobile robots and embedded systems.

\section{Proofs of Theorems and Lemmas}
\subsection{Fundamental Lemmas}
\begin{lemma}[Residual is motion-dominated]
\label{lem:residual-dominated}
Under Assumptions~\ref{ass:sd-decomp} and \ref{ass:sd-drift}, $\Delta z_{t+1} = z_{t+1}-z_t = \Delta u_{t+1} + (m_{t+1}-m_t)$, and therefore $\|\Delta z_{t+1}-\Delta u_{t+1}\|\le \rho$.
\end{lemma}

\begin{proof}
By Assumption~\ref{ass:sd-decomp}, the latent admits an additive decomposition
$z_t=m_t+u_t$ where $m_t$ is the (slowly varying) content component and $u_t$ is the motion
component. Thus,
\[
\Delta z_{t+1}
= z_{t+1}-z_t
= (m_{t+1}+u_{t+1})-(m_t+u_t)
= (u_{t+1}-u_t) + (m_{t+1}-m_t)
= \Delta u_{t+1} + (m_{t+1}-m_t).
\]
Rearranging gives
\[
\Delta z_{t+1}-\Delta u_{t+1}=m_{t+1}-m_t.
\]
Taking norms and applying Assumption~\ref{ass:sd-drift}, i.e.,
$\|m_{t+1}-m_t\|\le \rho$, yields
\[
\|\Delta z_{t+1}-\Delta u_{t+1}\|
=\|m_{t+1}-m_t\|
\le \rho.
\]
This proves the lemma.
\end{proof}

\begin{lemma}[Optimal rank-$r$ linear compression error]
\label{lem:pca-opt}
Let $x\in\mathbb{R}^d$ be a zero-mean random vector with covariance eigenvalues
$\lambda_1\ge\cdots\ge\lambda_d$.
Then the optimal rank-$r$ linear compressor achieves reconstruction distortion
\begin{align}
\min_{\mathrm{rank}(A)\le r}\ \mathbb{E}\|x-Ax\|^2
=
\sum_{i=r+1}^d \lambda_i.
\end{align}
\end{lemma}

\begin{proof}
Let $\Sigma=\mathbb{E}[xx^\top]$ denote the covariance of $x$ and let its eigen decomposition be
$\Sigma = U \Lambda U^\top$, where $U$ is orthogonal and
$\Lambda=\mathrm{diag}(\lambda_1,\dots,\lambda_d)$ with
$\lambda_1\ge\cdots\ge\lambda_d\ge 0$.

For any matrix $A$ with $\mathrm{rank}(A)\le r$, define $B=U^\top A U$.
Since $U$ is orthogonal, $\mathrm{rank}(B)=\mathrm{rank}(A)\le r$ and
\[
\mathbb{E}\|x-Ax\|^2
=
\mathbb{E}\|U^\top x - U^\top A U\, U^\top x\|^2
=
\mathbb{E}\|y-By\|^2,
\]
where $y=U^\top x$ has covariance
$\mathbb{E}[yy^\top]=U^\top \Sigma U=\Lambda$.
Hence it suffices to minimize $\mathbb{E}\|y-By\|^2$ over $\mathrm{rank}(B)\le r$.

Expand the objective:
\begin{align*}
\mathbb{E}\|y-By\|^2
&=\mathbb{E}\big[(y-By)^\top (y-By)\big] \\
&=\mathbb{E}[y^\top y] - 2\mathbb{E}[y^\top B y] + \mathbb{E}[y^\top B^\top B y] \\
&=\mathrm{tr}(\Lambda) - 2\,\mathrm{tr}(B\Lambda) + \mathrm{tr}(B^\top B \Lambda),
\end{align*}
where we used $\mathbb{E}[y^\top M y]=\mathrm{tr}(M\mathbb{E}[yy^\top])=\mathrm{tr}(M\Lambda)$.

Consider the specific rank-$r$ projector
\[
P_r = \mathrm{diag}(\underbrace{1,\dots,1}_{r},0,\dots,0),
\]
which has rank $r$. For this choice,
\[
\mathbb{E}\|y-P_r y\|^2
= \mathbb{E}\Big[\sum_{i=r+1}^d y_i^2\Big]
= \sum_{i=r+1}^d \mathbb{E}[y_i^2]
= \sum_{i=r+1}^d \lambda_i.
\]
Thus,
\[
\min_{\mathrm{rank}(B)\le r}\ \mathbb{E}\|y-By\|^2 \le \sum_{i=r+1}^d \lambda_i.
\]

It remains to show no rank-$r$ linear map can do better. Let $S=\mathrm{range}(B)$ denote the
(at most $r$-dimensional) subspace onto which $By$ lies. Since $By\in S$, the best possible
approximation of $y$ by a vector in $S$ is its orthogonal projection $\Pi_S y$, hence
\[
\|y-By\| \ge \|y-\Pi_S y\|,
\qquad\Rightarrow\qquad
\mathbb{E}\|y-By\|^2 \ge \mathbb{E}\|y-\Pi_S y\|^2.
\]
Therefore,
\[
\min_{\mathrm{rank}(B)\le r}\ \mathbb{E}\|y-By\|^2
\ge
\min_{\dim(S)\le r}\ \mathbb{E}\|y-\Pi_S y\|^2.
\]
For diagonal covariance $\Lambda$, the subspace $S$ that minimizes the expected projection
error is the span of the top-$r$ coordinate axes (equivalently, the top-$r$ eigenvectors of
$\Sigma$), which is achieved by $P_r$. The corresponding minimum error equals the discarded
tail energy $\sum_{i=r+1}^d \lambda_i$.

Combining the upper bound achieved by $P_r$ with this lower bound shows
\[
\min_{\mathrm{rank}(B)\le r}\ \mathbb{E}\|y-By\|^2 = \sum_{i=r+1}^d \lambda_i.
\]
Finally, since the change of basis by $U$ preserves the objective value,
\[
\min_{\mathrm{rank}(A)\le r}\ \mathbb{E}\|x-Ax\|^2
=
\min_{\mathrm{rank}(B)\le r}\ \mathbb{E}\|y-By\|^2
=
\sum_{i=r+1}^d \lambda_i.
\]
\end{proof}

\subsection{Proof on Theorem~\ref{thm:motion-less-lossy}}
\begin{proof}
Let $x\in\mathbb{R}^d$ be any zero-mean random vector with covariance matrix
$\Sigma_x=\mathbb{E}[xx^\top]$ and eigenvalues
$\lambda_1(x)\ge \cdots \ge \lambda_d(x)\ge 0$.
Consider the class of rank-$r$ linear compressors represented by matrices
$A\in\mathbb{R}^{d\times d}$ with $\mathrm{rank}(A)\le r$, where the reconstruction of $x$
is $\hat x = Ax$. The mean-squared reconstruction distortion is
\[
\mathcal{D}_r(x)
~=~
\min_{\mathrm{rank}(A)\le r}\ \mathbb{E}\|x-Ax\|_2^2.
\]
By Lemma~\ref{lem:pca-opt}, the minimum distortion equals the discarded tail energy of the covariance spectrum:
\begin{equation}
\label{eq:pca-tail}
\mathcal{D}_r(x)=\sum_{i=r+1}^d \lambda_i(x).
\end{equation}

\smallskip
% \noindent\textbf{Step 1: Apply PCA optimality to $\Delta u_{t+1}$.}
By assumption, $\Delta u_{t+1}$ is zero-mean with covariance eigenvalues
$\lambda_1^{\Delta u}\ge \cdots \ge \lambda_d^{\Delta u}$.
Applying~\eqref{eq:pca-tail} with $x=\Delta u_{t+1}$ gives
\begin{equation}
\label{eq:Du}
\min_{\mathrm{rank}(A)\le r}\ \mathbb{E}\|\Delta u_{t+1}-A\Delta u_{t+1}\|_2^2
=
\sum_{i=r+1}^d \lambda_i^{\Delta u}.
\end{equation}
Let $C_r(\cdot)$ denote an optimal rank-$r$ linear compressor minimizing MSE.
Then, by definition of optimality, the left-hand side of~\eqref{eq:Du} equals
$\mathbb{E}\|\Delta u_{t+1}-C_r(\Delta u_{t+1})\|_2^2$, hence
\begin{equation}
\label{eq:DuCr}
\mathbb{E}\|\Delta u_{t+1}-C_r(\Delta u_{t+1})\|_2^2
=
\sum_{i=r+1}^d \lambda_i^{\Delta u}.
\end{equation}

\smallskip
% \noindent\textbf{Step 2: Apply PCA optimality to $z_t$.}
Similarly, $z_t$ is zero-mean with covariance eigenvalues
$\lambda_1^{z}\ge \cdots \ge \lambda_d^{z}$.
Applying~\eqref{eq:pca-tail} with $x=z_t$ yields
\begin{equation}
\label{eq:DzCr}
\mathbb{E}\|z_t-C_r(z_t)\|_2^2
=
\sum_{i=r+1}^d \lambda_i^{z}.
\end{equation}

\smallskip
% \noindent\textbf{Step 3: Compare tail energies using Assumption~\ref{ass:lowrank}.}
Assumption~\ref{ass:lowrank} states that motion increments exhibit faster spectral decay
than full latents at bottleneck dimension $r$, namely
\[
\sum_{i=r+1}^d \lambda_i^{\Delta u}
\le
\sum_{i=r+1}^d \lambda_i^{z}.
\]
Combining this inequality with~\eqref{eq:DuCr} and~\eqref{eq:DzCr} immediately gives
\[
\mathbb{E}\|\Delta u_{t+1}-C_r(\Delta u_{t+1})\|_2^2
\le
\mathbb{E}\|z_t-C_r(z_t)\|_2^2,
\]
which is the desired claim.

\smallskip
% \noindent\textbf{Strictness.}
If Assumption~\ref{ass:lowrank} holds strictly, i.e.,
$\sum_{i=r+1}^d \lambda_i^{\Delta u} < \sum_{i=r+1}^d \lambda_i^{z}$,
then the above inequality is strict as well by the equalities
in~\eqref{eq:DuCr} and~\eqref{eq:DzCr}.
\end{proof}

\section{Limitations and Future Directions}
\label{sec:limitations}

While AMODE improves the efficiency and controllability of TSSM-based visual world models, it is also a limitation. 
This work focuses on latent motion decomposition within existing Transformer-based world-model backbones, but does not study whether the same principle transfers to substantially different model classes, such as diffusion-based world models, continuous-time dynamics models, or large-scale foundation models for control. 
Although the results on TWM, STORM, and TWISTER suggest that motion-centric modeling is broadly useful for TSSM architectures, further evaluation is needed to establish whether AMODE provides similar gains beyond this family of models.

\section*{Impact Statement}
This work aims to improve the efficiency, scalability, and reliability of visual world models by explicitly decomposing action-driven motion from static scene content. By reducing temporal redundancy and computational overhead, the proposed approach lowers the resource requirements for learning and imagining environment dynamics. This has the potential to broaden access to model-based reinforcement learning, particularly for researchers and practitioners working with limited computational budgets or deploying agents on resource-constrained platforms such as mobile robots and embedded systems.

More efficient and controllable world models can enable safer and more data-efficient learning in real-world settings, where physical interaction is costly or risky. In robotics and embodied AI, improved imagination fidelity may reduce the need for extensive real-world trials, thereby lowering wear on hardware and minimizing unsafe exploration. Beyond robotics, the ideas in this work may contribute to more sustainable machine learning practices by reducing energy consumption associated with training and deploying large sequential models.

At the same time, more capable world models could be misused to simulate environments or behaviors in ways that reinforce harmful objectives if applied irresponsibly. As with other advances in model-based learning, care should be taken to ensure that downstream applications align with ethical guidelines and safety considerations, particularly in real-world decision-making systems. We view this work as a technical contribution that improves the efficiency and robustness of existing methods, and we encourage continued research into safeguards and responsible deployment alongside progress in world modeling.

\section{Notation Table}
\par\medskip\begin{center}\begin{minipage}{\linewidth}
\centering
\captionof{table}{Notation Summary (excluding theoretical analysis)}
\label{tab:notation}
\begin{tabular}{ll}
\toprule
\textbf{Symbol} & \textbf{Description} \\
\midrule
$t$ & Discrete time index \\
$o_t$ & Observation (image frame) at time $t$ \\
$a_t$ & Action taken at time $t$ \\
$r_t$ & Reward at time $t$ \\
$c_t$ & Episode continuation indicator at time $t$ \\

$z_t$ & Stochastic latent state encoded from observation $o_t$ \\
$\hat{z}_t$ & Predicted latent state \\
$q_\phi$ & Encoder mapping observations to latent states \\
$p_\phi$ & Decoder reconstructing observations from latent states \\

$M(z_t, z_{t-1})$ & Motion extracted via latent differencing \\
$m_t$ & Compressed motion representation \\
$\Delta m_{t+1}$ & Predicted motion update in motion space \\
$\Delta z_{t+1}$ & Predicted latent residual lifted from motion space \\

$g^{\text{MoC}}_\phi$ & Motion compressor (latent difference $\rightarrow$ motion space) \\
$g^{\text{MoL}}_\phi$ & Motion lifting projection (motion $\rightarrow$ latent space) \\
$g^{D}_\phi$ & Latent dynamics head with additive transition \\
$g^{R}_\phi$ & Reward prediction head \\
$g^{C}_\phi$ & Continuation prediction head \\

$f_\phi$ & Transformer dynamics model predicting motion updates \\
$\mathtt{sg}(\cdot)$ & Stop-gradient operator \\

$\tilde{a}_t$ & Alternative action sampled for diversity regularization \\
$\Delta \tilde{z}_{t+1}$ & Motion-induced latent update under alternative action \\

$\mathcal{L}_{\mathtt{div}}$ & Action-grounded diversity loss \\
$\mathcal{L}_{\mathtt{adv}}$ & Adversarial temporal consistency loss \\
$\mathcal{L}_{\mathtt{rec}}$ & Observation reconstruction loss \\
$\mathcal{L}_{\mathtt{dyn}}$ & Latent dynamics (KL) loss \\
$\mathcal{L}_{\mathtt{rew}}$ & Reward prediction loss \\
$\mathcal{L}_{\mathtt{con}}$ & Continuation prediction loss \\

$D_{\omega_i}$ & Temporal discriminator at scale $k_i$ \\
$k_i \in \mathcal{K}$ & Temporal window length for discriminator $i$ \\
$T_{k_i}$ & Valid starting indices for window length $k_i$ \\
$m_i$ & Number of subsequences sampled per discriminator update \\

$B$ & Training batch size \\
$T$ & Sequence length in training batches \\
$H$ & Imagination horizon for policy learning \\

$\pi_\theta$ & Actor policy network \\
$V_\psi$ & Critic value network \\

$\beta_{\mathtt{adv}}$ & Weight for adversarial loss \\
$\beta_{\mathtt{div}}$ & Weight for diversity loss \\
$\beta_{\mathtt{dyn}}, \beta_{\mathtt{reg}}$ & Weights for dynamics KL loss terms \\
\bottomrule
\end{tabular}
\end{minipage}\end{center}\par\medskip

\section{Additional Experiments and Clarifications from the Review Process}
\label{app:review-additions}

This section reports additional experiments and clarifications that were prepared in response to reviewer feedback. They complement, and do not replace, the results in the main paper.

\subsection{Hidden-Size-Matched Comparison}
\label{app:matched-width}
The default configurations of the backbones use a hidden size of 512, whereas AMODE variants in the main paper use 384. To separate the effect of motion decomposition from that of reduced capacity, we also train each backbone at hidden size 384 without AMODE, and AMODE at hidden size 512. Table~\ref{tab:matched-width-hns} reports the mean HNS on Atari100K. Both backbones collapse when their hidden size is reduced to 384 without AMODE (STORM: $127\% \rightarrow 73\%$; TWISTER: $162\% \rightarrow 92\%$), while AMODE at hidden size 384 nearly matches AMODE at hidden size 512 ($145\%$ vs.\ $150\%$ for STORM and $178\%$ vs.\ $182\%$ for TWISTER). The gains of AMODE at 384 are therefore not explained by capacity reduction.

\par\medskip\begin{center}\begin{minipage}{\linewidth}
\centering
\footnotesize
\begin{tabular}{lcc}
\toprule
Mean HNS (\%) & Hidden 384 & Hidden 512 \\
\midrule
STORM & 73 & 127 \\
\rowcolor{amodegray} STORM+AMODE & 145 & 150 \\
\midrule
TWISTER & 92 & 162 \\
\rowcolor{amodegray} TWISTER+AMODE & 178 & 182 \\
\bottomrule
\end{tabular}
\captionof{table}{Mean HNS on Atari100K at matched hidden sizes.}
\label{tab:matched-width-hns}
\end{minipage}\end{center}\par\medskip

Table~\ref{tab:matched-width-cost} reports the per-game cost measured with mixed precision and the same batch size for all configurations. The STORM and TWISTER columns use their default hidden size of 512. AMODE at hidden size 384 uses less memory and training time than the corresponding backbone, and AMODE at hidden size 512 remains close to the cost of the backbone.

\par\medskip\begin{center}\begin{minipage}{\linewidth}
\centering
\footnotesize
\setlength{\tabcolsep}{3pt}
\begin{tabular}{lccccccc}
\toprule
 & \multirow{2}{*}{$\Delta$-IRIS} & \multirow{2}{*}{STORM} & \multicolumn{2}{c}{+AMODE} & \multirow{2}{*}{TWISTER} & \multicolumn{2}{c}{+AMODE} \\
\cmidrule(lr){4-5}\cmidrule(lr){7-8}
 &  &  & 384 & 512 &  & 384 & 512 \\
\midrule
Memory (GB) & 61 & 5.7 & 3.6 & 7.8 & 8.4 & 6.1 & 10.6 \\
Time (h) & 16.7 & 5.0 & 4.0 & 5.9 & 8.0 & 6.3 & 9.1 \\
\bottomrule
\end{tabular}
\captionof{table}{Memory and training time per game, with mixed precision and the same batch size.}
\label{tab:matched-width-cost}
\end{minipage}\end{center}\par\medskip

\subsection{Separate Ablation of the Auxiliary Objectives}
\label{app:separate-ablation}
The main ablation applies the diversity regularization and the temporal discriminators together. We additionally evaluate each of them separately on top of STORM. Table~\ref{tab:separate-ablation} reports the mean and median HNS on Atari100K.

\par\medskip\begin{center}\begin{minipage}{\linewidth}
\centering
\footnotesize
\begin{tabular}{lcc}
\toprule
Variant & Mean HNS (\%) & Median HNS (\%) \\
\midrule
STORM + $\mathcal{L}_{\mathtt{div}}$ & 130 & 60 \\
STORM + temporal discriminators & 132 & 61 \\
\bottomrule
\end{tabular}
\captionof{table}{Separate effect of the diversity regularization and the temporal discriminators on STORM.}
\label{tab:separate-ablation}
\end{minipage}\end{center}\par\medskip

\subsection{Counterfactual Action Sensitivity}
\label{app:counterfactual}
The diversity regularization has a small weight ($\beta_{\mathtt{div}}=0.05$) and is constrained by the dynamics and reconstruction losses, which favor accurate transitions. To test whether it separates actions only when their effects differ, we evaluate counterfactual transitions from identical simulator states. We restore 100 Pong states in which the paddle is away from the wall, run both actions of each pair from the same state, and compare the two predicted residuals with cosine similarity (cos). We also report the next-frame MAE. Table~\ref{tab:counterfactual} shows that the diversity loss strongly separates actions with different effects (UP vs.\ DOWN: cos $0.67 \rightarrow 0.12$), while the residuals of actions with identical outcomes stay highly similar (cos $0.93$ and $0.88$) with comparable prediction error.

\par\medskip\begin{center}\begin{minipage}{\linewidth}
\centering
\footnotesize
\setlength{\tabcolsep}{3pt}
\begin{tabular}{llcccc}
\toprule
Action pair & Simulator outcome & \multicolumn{2}{c}{cos} & \multicolumn{2}{c}{MAE} \\
\cmidrule(lr){3-4}\cmidrule(lr){5-6}
 &  & w/o $\mathcal{L}_{\mathtt{div}}$ & full & w/o $\mathcal{L}_{\mathtt{div}}$ & full \\
\midrule
UP vs.\ DOWN & opposite paddle motion & 0.67 & 0.12 & 0.0069 & 0.0060 \\
UP vs.\ UP+FIRE & identical next frame & 0.95 & 0.93 & 0.0049 & 0.0048 \\
NOOP vs.\ FIRE & identical, ball moves & 0.91 & 0.88 & 0.0051 & 0.0051 \\
\bottomrule
\end{tabular}
\captionof{table}{Counterfactual evaluation on 100 restored Pong states. cos compares the two predicted residuals of an action pair; MAE is the next-frame prediction error.}
\label{tab:counterfactual}
\end{minipage}\end{center}\par\medskip

\subsection{Spectral Decay of Latents and Latent Residuals}
\label{app:spectra}
We empirically examine the spectral-decay assumption used in the theoretical analysis. We estimate the covariance spectra of the latents $z_t$ and the latent residuals $\Delta z_t$ ($d=1024$) from trained TWISTER+AMODE models on the 26 Atari100K games, using 50k transitions per game and 5 seeds. Table~\ref{tab:spectra} shows that $\Delta z_t$ concentrates its variance in far fewer dimensions: 71 dimensions explain 90\% of its variance, compared with 212 for $z_t$. At 64 dimensions, $\Delta z_t$ loses 11\% of its variance, compared with 29\% for $z_t$. In absolute terms, $\Delta z_t$ discards on average $0.08\times$ the variance that $z_t$ discards at 64 dimensions, and this ratio is below 1 in all 26 games. The normalized gap shows that this is not a pure scale effect, and supports the spectral-tail ordering of the assumption for the learned residuals.

\par\medskip\begin{center}\begin{minipage}{\linewidth}
\centering
\footnotesize
\begin{tabular}{lcc}
\toprule
 & $z_t$ & $\Delta z_t$ \\
\midrule
Dimensions for 90\% variance & 212 & 71 \\
Share of variance lost at 64 dimensions & 29\% & 11\% \\
\bottomrule
\end{tabular}
\captionof{table}{Covariance spectra of trained TWISTER+AMODE latents ($d=1024$).}
\label{tab:spectra}
\end{minipage}\end{center}\par\medskip

\subsection{Variability Across Seeds}
\label{app:stderr}
Table~\ref{tab:stderr} reports the standard error over 5 seeds of the mean Atari100K HNS and the DeepMind Visual Control Suite mean score for two representative backbones.

\par\medskip\begin{center}\begin{minipage}{\linewidth}
\centering
\footnotesize
\begin{tabular}{lcccc}
\toprule
Standard error & STORM & +AMODE & TWISTER & +AMODE \\
\midrule
Atari HNS mean & 11\% & 6\% & 9\% & 5\% \\
DMC mean & 32.4 & 17.4 & 30.6 & 14.3 \\
\bottomrule
\end{tabular}
\captionof{table}{Standard error over 5 seeds for two representative backbones.}
\label{tab:stderr}
\end{minipage}\end{center}\par\medskip

\subsection{Preliminary Results on Crafter}
\label{app:crafter}
Most Atari100K and DeepMind Visual Control Suite tasks are not egocentric. We therefore ran a preliminary experiment on Crafter~\cite{hafner2022benchmarking} with a limited budget of 1M frames. In Crafter the agent is approximately centered on the screen and the map scrolls as it moves, so the visual changes induced by translation are grounded in the agent's actions. Table~\ref{tab:crafter} compares STORM and STORM+AMODE on three tasks. These results are preliminary and are not a full evaluation of egocentric settings.

\par\medskip\begin{center}\begin{minipage}{\linewidth}
\centering
\footnotesize
\begin{tabular}{lcc}
\toprule
Task & STORM & STORM+AMODE \\
\midrule
Collect Stone & 36.70 & 48.79 \\
Collect Coal & 7.38 & 12.97 \\
Defeat Skeleton & 4.27 & 8.98 \\
\bottomrule
\end{tabular}
\captionof{table}{Preliminary Crafter results with a budget of 1M frames.}
\label{tab:crafter}
\end{minipage}\end{center}\par\medskip

\subsection{Clarifications}
\label{app:clarifications}

\paragraph{Scope of the claims.}
AMODE is residual latent prediction with a content anchor. We use the term decomposition only for this structure and do not claim strict disentanglement of content and motion. ``Action-grounded'' refers to the diversity regularization and is supported by the counterfactual evaluation above.

\paragraph{Motion lifter.}
The motion compressor $g^{\text{MoC}}_\phi$ and the motion lifter $g^{\text{MoL}}_\phi$ form a small autoencoder. $g^{\text{MoC}}_\phi$ compresses the latent residual into a small motion vector, the Transformer predicts the next motion in this small space, and $g^{\text{MoL}}_\phi$ lifts the prediction back to a full-size residual that is added to the content anchor $z_t$.

\paragraph{Relation to $\Delta$-IRIS.}
$\Delta$-IRIS~\cite{micheli2024efficient} feeds $\Delta$-tokens together with full-frame I-tokens and leaves their use implicit, and its decoder and policy still process full frames at each imagined step. AMODE instead changes the dynamics: $z_t$ carries the content forward untouched and the Transformer models only the compact motion residual, which makes rollouts cheaper.

\paragraph{Reinforcement learning algorithm and exploration.}
AMODE only modifies the world model and uses the actor-critic of DreamerV3~\cite{hafner2023mastering} unchanged. The world model and the actor generate imagined trajectories in latent space, the critic learns to predict the return of each imagined state, and the actor learns to select actions that maximize this return. Exploration comes from random actions at the start of training and from sampling the policy with an entropy bonus. AMODE does not depend on a specific exploration strategy: standard methods such as Random Network Distillation~\cite{burda2019exploration} or Plan2Explore~\cite{sekar2020planning} can be added as an intrinsic reward without changing the world model.

\paragraph{Diffusion-based world models.}
Our work focuses on TSSM world models, so diffusion-based world models are outside its scope. EDELINE~\cite{lee2025edeline} is a related diffusion-based world model that enhances memory through linear-time sequence modeling.

\end{document}